\documentclass[10pt,twocolumn,letterpaper]{article}

\usepackage[pagenumbers]{cvpr}      

\usepackage{cuted} 

\usepackage{currfile} 

\usepackage{caption} 

\usepackage[table,dvipsnames]{xcolor}

\newcommand{\benchmark}{MOCA-Benchmark}
\newcommand{\method}{MOCA}

\newlength{\pgap}
\newcommand{\ptitle}[1]{{\footnotesize #1}}
\newcommand{\plabel}[1]{{\footnotesize (#1)}}
\newenvironment{panelgrid}[1]{%
  \setlength{\tabcolsep}{0.5\pgap}%
  \begin{tabular}{#1}%
}{%
  \end{tabular}%
}

\definecolor{oursrow}{HTML}{EEF3FA}
\definecolor{oursstrong}{HTML}{D6EAF8}

\definecolor{cvprblue}{rgb}{0.21,0.49,0.74}
\usepackage[pagebackref,breaklinks,colorlinks,allcolors=cvprblue]{hyperref}

\def\confName{CVPR}
\def\confYear{2027}

\title{MOCA: Multi-Object Clustering and Assembly with Rectified Point Flow}

\author{
  Nicolas Dickenmann\textsuperscript{1,\textdagger}\quad
  Tao Sun\textsuperscript{2}\quad
  Martin JJ. Bucher\textsuperscript{2}\\
  Jing Zhang\textsuperscript{3}\quad
  Iro Armeni\textsuperscript{2}\\[0.5em]
  \textsuperscript{1}ETH Zurich\quad
  \textsuperscript{2}Stanford University\quad
  \textsuperscript{3}New York University
}

\begin{document}
\maketitle

\begingroup
  \renewcommand{\thefootnote}{\textdagger}
  \footnotetext{Work done while at Stanford.}
\endgroup

\begin{strip}
  \vspace{-30pt}
  \centering
  \includegraphics[width=\linewidth]{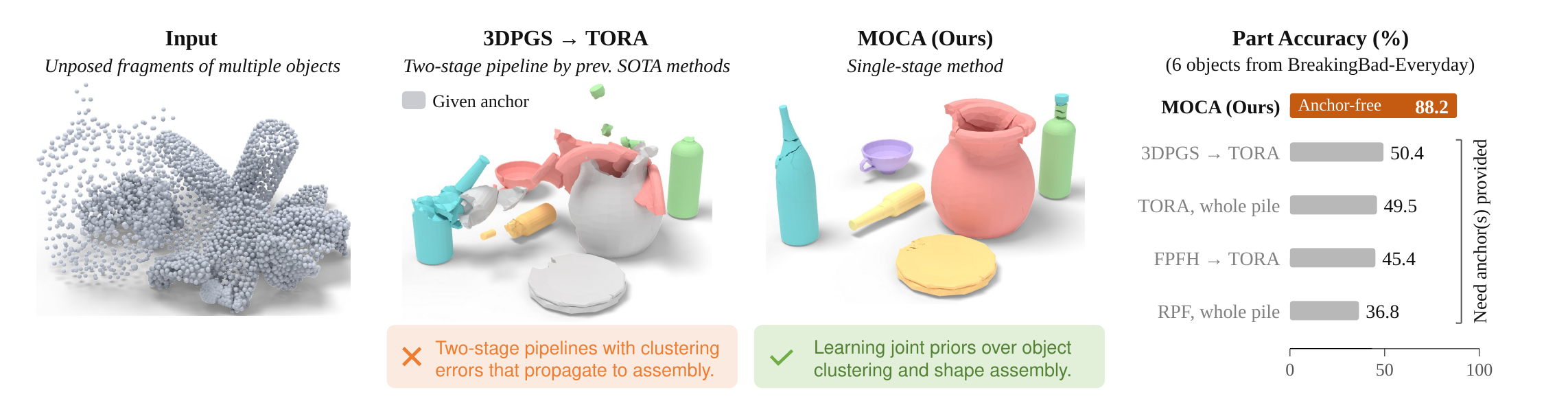}
  \captionsetup{hypcap=false}
  \captionof{figure}{\textbf{\method{}} assembles a pile of mixed fragments from an unknown number of objects, jointly grouping the fragments into objects and estimating their poses in a single stage.
\emph{Left:} The input is the fragments alone, each centered and randomly rotated, with no object count, no anchors, and no reference poses; the output is a pose for every fragment and a grouping into objects.
\emph{Right:} On 1,000 six-object Everyday collections, \method{} places 88.2\% of fragments correctly from the fragments alone.
Two-stage pipelines reach at most 50.4\% even with object count and one provided anchor per object, and single-object assemblers applied on the whole pile with a provided anchor reach at most 49.5\%.}
  \label{fig:teaser}
  \captionsetup{hypcap=true}
  \vspace{-10pt}
\end{strip}

\begin{abstract}
Fragments from multiple broken objects are often found mixed together with unknown object membership and count. Yet, existing learning-based shape assembly methods assume that fragments belong to a single object. We introduce \method, a model that jointly clusters and assembles fragments from an unknown number of objects into the final shapes. 
\method~couples rectified point flow with object-membership prediction, learning a shared fracture-surface geometry prior for both clustering and assembly within a single model.
To train and evaluate our approach, we also introduce \benchmark, a set of metric-scale collections of up to ten objects built from four fracture datasets. On six-object collections, \method~reaches 88.2\% part accuracy and 0.92 adjusted Rand index (ARI),  approaching existing single-object assembly methods given ground-truth groups and anchors, while two-stage pipelines built on existing methods reach at most 50.4\%. Our code and models are available at \href{https://moca-assembly.github.io/}{https://moca-assembly.github.io/}.
\end{abstract}

\section{Introduction}

Fragments of several broken objects are often recovered mixed together.
In archaeology, e.g., a single excavation context can contain sherds from many different vessels, which are later grouped by refitting and appearance-based matching~\cite{blanco-gonzalez_new_2014,blanco-gonzalez_matching_2014}.
Reassembling such a collection of fragments requires determining (\textit{i) which fragments belong together} and \textit{(ii) how they fit to form each object}.

Learned fracture assembly has so far focused on the second question.
Methods range from direct pose regression and fracture surface matching~\cite{huang_generative_2020,harish_rgl-net_2021,wu_leveraging_2023,lu_jigsaw_2023} to generative models that denoise or transport fragments into the assembled shape~\cite{scarpellini_diffassemble_2024,wang_puzzlefusion_2025,sun_rectified_2025,li_garf_2025,jia_sare_2026,lee_tora_2026}, with the latter achieving the best accuracy.
All of them assume that the input contains the fragments of a single object, and most also provide one fragment in its target pose as an anchor.
Both assumptions are rarely met in practice, such as the archaeological scenario above, where the grouping is unknown and no fragment has a known pose.
In addition, method representations are allocated per object with a fixed budget, which limits the number of fragments that can be processed and does not extend naturally to collections of many objects.

The first question has been studied separately as part grouping.
Methods like G-FARS~\cite{cheng_g-fars_2024} and
3DPGS~\cite{cheng_3dpgs_2025} partition a mixed collection of
fragments into per-object groups, but do not recover their assembled poses, so a separate model must assemble each group afterwards, inheriting any grouping error.
This two-stage approach discards useful evidence. Fragments that fit along a fracture surface typically belong to the same object, i.e., the cues that determine pose also inform membership, but treating them separately prevents this evidence from being shared.
Related problems in 3D registration and 2D puzzle solving do not address this gap, since they either localize copies of a known template~\cite{yuan_pointclm_2022,yu_learning_2024} or rely on the regularity of square tiles~\cite{paikin_solving_2015}.
To our knowledge, no method infers object membership and full 3D assembly jointly for general object categories.

We study \emph{anchor-free multi-object assembly}, where a mixed collection of independently and randomly posed fragments is given, and the number of objects, the object membership of each fragment, and any anchor fragments are all unknown.
The task is to recover the grouping and the pose of every fragment within its assembled object.
This setting is different than single-object assembly in three regards.
First, compatible fracture surfaces provide evidence for both relative pose and shared membership, so the two unknowns must be inferred jointly rather than in separate stages.
Second, without an anchor the global pose of each assembled object is not determined by the input, and any physically plausible placement is a valid solution.
Third, the input scale grows large, since a collection of ten objects can contain 100 fragments, whereas even very complex single-object cases contain fewer than half as many.

We introduce \textbf{\method,} a unified grouping and assembly method that builds on rectified point
flow~\cite{sun_rectified_2025} and on structural supervision for
assembly~\cite{jia_sare_2026}. A frozen variational auto-encoder (VAE) encodes each
fragment into a set of latent tokens. The number of tokens grows with a fragment's surface area and is independent of the object or collection size. \method~denoises the coordinates of the tokens of all fragments simultaneously and attends across fragments. 
Structural heads on the backbone supervise fracture surface contact, fragment adjacency, and object membership. At inference, the membership head yields an
explicit grouping of fragments into a variable number of objects. 
Since no anchor fixes the pose of an assembled object, several placements are valid.
We train with an anchor-free flow objective that allows multiple stable resting poses and arbitrary yaw orientations, so that the model is penalized for incorrect assembly but not for choosing a different valid placement.

To evaluate this setting, we introduce the \textbf{\benchmark}, which composes
fractured objects from four assembly and shape
datasets~\cite{sellan_breaking_2022,stojanov_using_2021,downs_google_2022,wu_omniobject3d_2023}
into metric-scale collections of up to ten objects and 100 fragments. 
Existing benchmarks normalize every object to a common scale~\cite{sun_rectified_2025}, which removes size as a cue and does not reflect real collections.
We instead take object sizes from measurements where available and from category-based size priors otherwise.
We further test out-of-distribution generalization on large collections of
up to 100 objects and zero-shot transfer to the real-world
Fractura dataset~\cite{li_garf_2025}.
On six-object collections, \method{} reaches 88.2\% part accuracy and 0.92 adjusted Rand index (ARI), within 2.5 points of RPF~\cite{sun_rectified_2025} given ground-truth groups and anchors, while two-stage pipelines built on existing methods reach at most 50.4\%.
\noindent Our contributions are:
\begin{itemize}\itemsep2pt \parskip0pt
  \item An \textbf{anchor-free generative assembly model} that
        assembles multi-object collections at metric-scale in a single pass, using $4.4\times$ fewer tokens per object.
  \item A \textbf{joint formulation of grouping and assembly}, consisting of an anchor-free flow objective that handles multiple stable resting poses and arbitrary yaw, and an object membership head that recovers the grouping from the same representations as the poses.
  \item A \textbf{multi-object fracture assembly benchmark} that spans 
        four source datasets at metric scale, and evaluates both grouping and
        assembly from the fragments alone.
\end{itemize}
\section{Related Work}

\paragraph{Multi-fragment and fracture reassembly.}
Learned shape assembly infers the 3D pose of each fragment of a segmented or fractured object
into a complete shape. Early methods regress per-fragment poses directly,
using graph networks over the fragment set~\cite{huang_generative_2020,harish_rgl-net_2021} or
SE(3)-equivariant representations~\cite{wu_leveraging_2023}. Jigsaw~\cite{lu_jigsaw_2023} explicitly matches fracture surfaces
and recovers fragment poses from the resulting correspondences. Recent methods are generative.
They denoise per-fragment poses with diffusion~\cite{scarpellini_diffassemble_2024,wang_puzzlefusion_2025}
or generate them with flow matching~\cite{liu_flow_2022,lipman_flow_2023}:
GARF~\cite{li_garf_2025} pretrains its encoder to identify fracture surfaces
and then predicts a rigid transformation for every fragment.
RPF~\cite{sun_rectified_2025} instead transports the points of every
fragment toward the assembled shape and infers poses directly from the
transported points, a formulation adopted by SARe~\cite{jia_sare_2026}
and TORA~\cite{lee_tora_2026}.
SARe encodes fragments with a frozen shape
VAE~\cite{zhao_hunyuan3d_2025} and supervises the flow backbone with
fracture-surface and contact heads, which help shape the generative representations using auxiliary structural supervision~\cite{yu_representation_2025}. All of these methods
take the fragments of one object and most fix one fragment as an
anchor. The point-based methods transport 5,000 points per object with a
cap of 64 fragments~\cite{sun_rectified_2025,lee_tora_2026}, while SARe
spends a fixed 5,120 latent queries per object. We build on SARe's
frozen ShapeVAE encoding architecture, but
allocate tokens per fragment rather than per object. We extend auxiliary supervision  \cite{jia_sare_2026, sun_rectified_2025} to multi-object relations, enabling grouping and assembly without anchors of collections consisting of metric-scale objects (Sec.~\ref{sec:method}).

\paragraph{Registration with unknown grouping.}
Point cloud registration aligns overlapping scans
pairwise~\cite{wang_deep_2019,huang_predator_2021,qin_geometric_2022}
or jointly over a collection with a global pose
graph~\cite{gojcic_learning_2020}. Closest to our setting is
multi-instance registration~\cite{yuan_pointclm_2022,yu_learning_2024},
which simultaneously clusters correspondences into instances and
estimates one pose per instance. However, these methods localize copies
of a \emph{known} template shape where each group's geometry is given. In our setting no assembled shape is available and each group requires as many
poses as it has fragments.

\paragraph{Assembly from mixed fragment sets.}
The setting in which fragments of several objects arrive mixed has been
studied in 2D. Square-jigsaw solvers reconstruct multiple puzzles from
a single unordered bag of pieces, with unknown puzzle count and missing
pieces~\cite{paikin_solving_2015}, relying on the strong regularity
of square tiles. Meanwhile in archaeology, excavated fresco and pottery fragments come commingled such as in
the RePAIR benchmark~\cite{tsesmelis_re-assembling_2024}. Existing
pipelines either assume fragments have already been sorted by object or
group them in a separate stage. Grouping happens either by descriptor
clustering~\cite{rusu_fast_2009} or, in 3DPGS~\cite{cheng_3dpgs_2025},
with learned pairwise same-object affinities, without assembling the
resulting groups. To our knowledge, no prior learned method jointly
infers object membership and full 3D fragment assembly across general
object categories.

\section{Method}
\label{sec:method}

\subsection{Problem Formulation}
\label{sec:problem}
A collection contains $P$ fragments that originate from $M$ objects, where $M$ is unknown.
Fragment $i\in\{1,\ldots,P\}$ belongs to object $o_i\in\{1,\ldots,M\}$ and is represented by $K_i$ tokens, that is, surface points $\mathbf{X}_i\in\mathbb{R}^{K_i\times3}$ that each carry a latent feature from the encoder (Sec.~\ref{sec:prelim}), expressed in its own centered and randomly rotated source frame.
An unknown rigid transform $(\mathbf{R}_i,\mathbf{t}_i)\in SE(3)$ maps the fragment into its assembled pose in the object,
\begin{equation}
\mathbf{Y}_i=\mathbf{X}_i\mathbf{R}_i^\top+\mathbf{t}_i .
\end{equation}
We write $N=\sum_i K_i$, denote the concatenated assembled tokens by $\mathbf{x}_0\in\mathbb{R}^{N\times3}$, and let $G_m=\{i: o_i=m\}$ be the fragments of object $m$.
Given only $\{\mathbf{X}_i\}_{i=1}^{P}$, the task is to predict a grouping $\hat o:\{1,\ldots,P\}\to\{1,\ldots,\hat M\}$ and one transform $(\hat{\mathbf{R}}_i,\hat{\mathbf{t}}_i)$ per fragment.
The labels $o_i$, the count $M$, and any reference fragment are unavailable at inference.
The labels are used only for supervision and evaluation.

\subsection{Preliminaries: Single-Object Base Model}
\label{sec:prelim}

Our model modifies a single-object, anchor-provided assembler that combines the point flow of RPF~\cite{sun_rectified_2025} with the latent tokens and structural heads of SARe~\cite{jia_sare_2026}.

\paragraph{Tokens.}
Each fragment is encoded by a frozen Hunyuan3D-2 ShapeVAE~\cite{zhao_hunyuan3d_2025}.
Tokens are surface points selected by farthest-point sampling that query the encoder, so that each carries a 64-dimensional latent feature $\mathbf{f}_{i,k}$ tied to its position (query-aligned latents, Supp. Sec.~\ref{sup:implementation}).
SARe distributes a fixed budget of 5{,}120 tokens per object over its fragments in proportion to their surface area, and coordinates are normalized by a global factor derived from the assembled object.

\paragraph{Point flow.}
With the assembled tokens $\mathbf{x}_0$ at $t=0$ and Gaussian noise $\mathbf{x}_1$ at $t=1$, a network $\mathbf{v}_\theta(\mathbf{x}_t,t,\mathcal{C})$ is trained on $\mathbf{x}_t=(1-t)\mathbf{x}_0+t\mathbf{x}_1$ to regress the velocity $\mathbf{x}_1-\mathbf{x}_0$, with $t$ drawn from a U-shaped distribution ($a=4$, clamped to $[0.01,1]$).
One fragment, the anchor, is held at its target pose, which fixes the frame of the assembly and makes $\mathbf{x}_0$ a unique target.
At inference, $\mathbf{v}_\theta$ is integrated from $t=1$ to $t=0$ with Euler steps, and each fragment's transform follows a Procrustes alignment of its source tokens $\mathbf{X}_i$ to its transported tokens $\hat{\mathbf{x}}_{0,i}$.
The network is a transformer whose blocks apply self-attention within each fragment and across all fragments, with timestep-adaptive layer normalization.
Each token is conditioned on a set of inputs $\mathcal{C}$: its source position, current position, input normal, and feature $\mathbf{f}_{i,k}$.

\paragraph{Structural supervision.}
Two auxiliary heads on intermediate token states shape the shared representation.
A token-level contact-region head marks fracture-surface tokens that touch another fragment, and a fragment-level adjacency head predicts which pairs of fragments are in contact.
Both use binary cross-entropy loss (weight $\lambda=0.01$).

This base model assumes (i)~a token budget and an input scale defined per assembled object, (ii)~a provided anchor, and (iii)~structural targets within one object, which do not hold for a mixed collection.

\begin{figure*}[t]
  \centering
  \includegraphics[width=\textwidth]{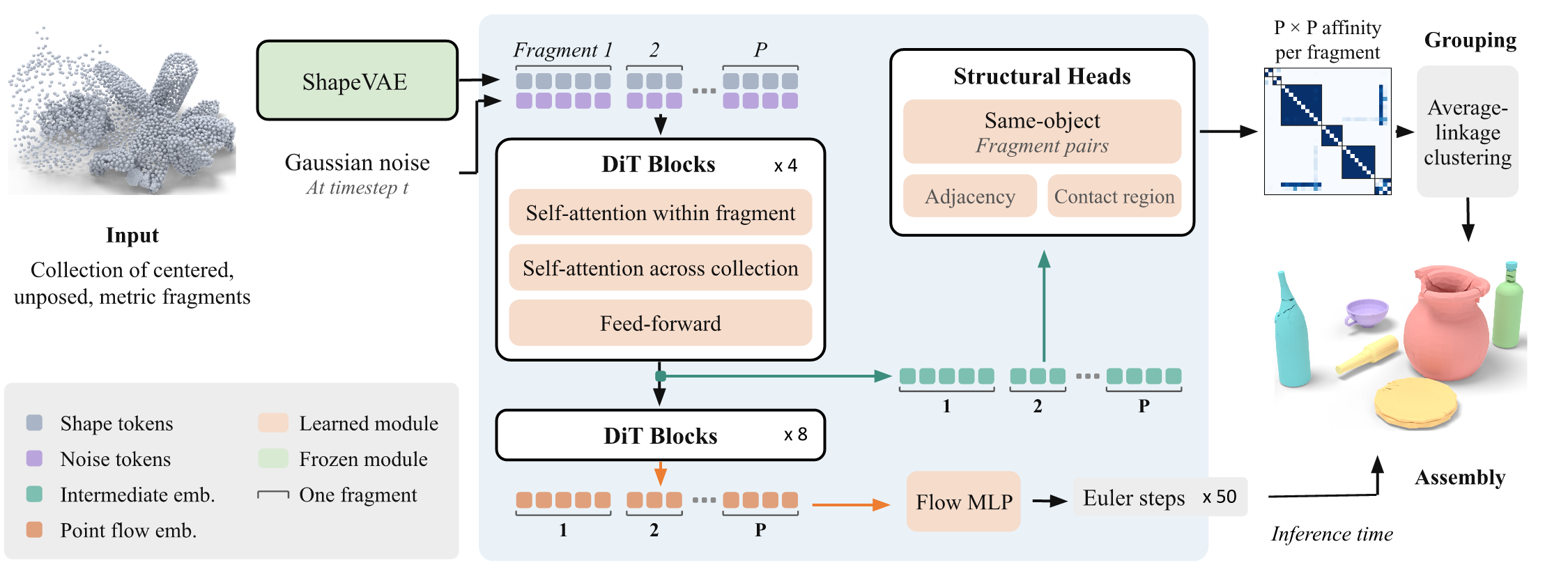}
  \vspace{-20pt}
  \caption{\textbf{Framework overview.} Each fragment of the mixed
  collection is encoded by a frozen ShapeVAE into $K_i\in[192,512]$
  query-aligned tokens, set by its surface area and independent of the
  unknown grouping. The tokens of all fragments are noised and
  transported jointly by the flow model.
  No anchor or clustering is provided.}
  \label{fig:overview}
\end{figure*}

\subsection{Grouping-Independent Tokens at Metric Scale}
\label{sec:encoder}

Existing methods give each object a fixed token budget and divide it among that object's fragments~\cite{jia_sare_2026}, which requires prior knowledge of the grouping that we aim to infer.
We instead assign tokens to each fragment independently, at a fixed density per unit of surface area,

\begin{equation}
K_i=
\operatorname{clamp}
\bigl(\operatorname{round}_8(\rho A_i),192,512\bigr),
\label{eq:budget}
\end{equation}
where $A_i$ is the fragment's surface area, $\rho=10^4$ tokens/m$^2$, and $\operatorname{round}_8$ rounds to a multiple of eight.
The budget depends on the fragment alone and is therefore independent of the (unknown) object grouping.
Its bounds are chosen by frozen-VAE reconstruction experiments (Supp. Sec.~\ref{sup:token_budget}).

\paragraph{Metric scale.}
Before processing a collection, we divide its metric coordinates by a scale $s$ given by the longest dimension of the bounding box containing the unposed collection of centered, randomly rotated fragments.
This normalization uses neither the assembled geometry nor the object count.
For encoding, each fragment is normalized individually to the VAE's bounding-box convention, which removes its absolute size from the latent feature.
We therefore add the collection scale $s$ and the log fragment extent $\log\sqrt{A_i}$ to the conditioning $\mathcal{C}$ of every token.

\subsection{Anchor-Free Flow Objective}
\label{sec:flow}

We transport all fragment tokens of a collection jointly, with one timestep per collection, and clamp none of them.

\paragraph{Ambiguity without an anchor.}
Without an anchor, the input determines each object only up to a rigid motion.
For any $g_m\in SE(3)$, the transforms $\{g_m\circ(\mathbf{R}_i,\mathbf{t}_i)\}_{i\in G_m}$ assemble the same shape in a different pose, so a model has no unique target unless the pose of the assembled object is fixed by a convention or the loss is invariant to it.
We fix the pose with a physical convention and make the loss invariant to what the convention leaves open.

\paragraph{Resting-pose targets.}
A convention based on a canonical up axis would depend on the source dataset and is unavailable for mixed collections.
We therefore define the target pose of an object through physics alone, using a stable resting pose on a common floor $y=0$.
Let $\mathbf{Y}^{(m)}=\{\mathbf{Y}_i\}_{i\in G_m}$ be the assembled object $m$ in its ground-truth frame.
Every object has support faces on its convex hull, and each face $f$ has a tipping angle $\theta_f$ that measures how far the object can be tilted before it falls (Supp. Sec.~\ref{sec:supp_benchmark}).
We reject faces with $\theta_f<5^\circ$ and define the primary support face $f^\star_m$ as the remaining face with the largest tipping angle.
Many objects have several nearly equally stable faces, such as a bowl resting on its base or on its rim.
We therefore define the accepted set $\mathcal{A}_m$ as $f^\star_m$ together with up to 11 further faces whose tipping angle is within $5^\circ$ of $\theta_{f^\star_m}$.
For a face $f$ and a yaw $\psi\in[0,2\pi)$, let $\tau_{f,\psi}$ be the rigid transform that rotates the face onto the floor, rotates the object by $\psi$ about the vertical axis, and translates it to the origin with its lowest point on $y=0$.
The set of admissible poses of object $m$ is
\begin{equation}
\mathcal{Y}_m=\bigl\{\tau_{f,\psi}\bigl(\mathbf{Y}^{(m)}\bigr)\;:\; f\in\mathcal{A}_m,\ \psi\in[0,2\pi)\bigr\}.
\label{eq:admissible}
\end{equation}
Rim-down vessels and lying figures are therefore valid targets, and the convention is purely physical and not semantic.
Every object of a collection is placed at the origin in this way, so the targets of different objects overlap.
Training samples use the primary face $f^\star_m$ with a uniformly random yaw, so that $\mathbf{x}_0$ is one member of $\mathcal{Y}_m$ per object.

\paragraph{Pose-aware flow supervision.}
The sampled $\mathbf{x}_0$ is only one admissible pose per object, so regressing it alone would penalize a correct assembly that rests on a tied face or has a different heading.
We instead supervise each object against the closest member of $\mathcal{Y}_m$.
Let $\mathcal{S}_m$ index the tokens of object $m$.
With the predicted clean coordinates
$\hat{\mathbf{x}}_0=\mathbf{x}_t-t\,\mathbf{v}_\theta(\mathbf{x}_t,t,\mathcal{C})$,
we select for each object
\begin{equation}
\mathbf{x}_{0,\mathcal{S}_m}^{\star}
=
\arg\min_{\mathbf{Y}\in\mathcal{Y}_m}
\left\|
\operatorname{sg}
\bigl(\hat{\mathbf{x}}_{0,\mathcal{S}_m}\bigr)
-\mathbf{Y}
\right\|_F^2,
\label{eq:pose_target}
\end{equation}
where $\operatorname{sg}$ denotes stop-gradient.
For each accepted face, the best yaw is obtained by closed-form alignment of corresponding tokens in the horizontal plane.
We retain the candidate with the smallest residual and concatenate the selected targets into $\mathbf{x}_0^\star$.
Because $\mathbf{x}_t$ was constructed from the original target $\mathbf{x}_0$, the adjusted velocity target is
\[
\mathbf{v}^{\star}
=
(\mathbf{x}_1-\mathbf{x}_0)
+\frac{\mathbf{x}_0-\mathbf{x}_0^\star}{t},
\]
which reduces to the base target when $\mathbf{x}_0^\star=\mathbf{x}_0$.
We minimize
\begin{equation}
\mathcal{L}_{\mathrm{flow}}
=
\mathbb{E}_{t,\mathbf{x}_1}
\left\|
\mathbf{v}_\theta(\mathbf{x}_t,t,\mathcal{C})
-\mathbf{v}^{\star}
\right\|_F^2.
\label{eq:flow}
\end{equation}
The loss accommodates yaw and accepted alternatives, supervising assembly geometry, floor height, and placement.

\subsection{Membership and Multi-Object Supervision}
\label{sec:heads}

All objects are assembled at the origin (Sec.~\ref{sec:flow}), so spatial separation carries no information about membership, and the model must infer it from the fragment geometry.
The structural heads of the base model see a single object and yield no grouping.
We add a head that predicts membership and redefine the two existing targets for collections.

We define contact at token resolution, with a radius $r$ set by token spacing (Supp. Eq.~\ref{eq:radius}).
A token is a contact token if it lies within $r$ of another fragment's token from the same object, and two fragments are adjacent if they comprise the same object and at least one pair of their tokens is within $r$.

\noindent \textbf{Same-object head.} A pairwise head predicts whether two fragments belong to the same object. It is the only head used at inference.
\textbf{Cross-object negatives.} Cross-object pairs are negatives, including when their target geometries overlap spatially.
\textbf{Floor node.} A learned floor embedding provides an additional adjacency node, adjacent to a fragment when its lowest point lies within $r$ of the floor in the object's most stable resting pose (Supp. Sec.~\ref{sup:implementation}).

Same-object and adjacency heads are separate pooled bilinear heads (Supp. Sec.~\ref{sup:implementation}).
The total objective is
\begin{equation}
\mathcal{L}
=
\mathcal{L}_{\mathrm{flow}}
+
\lambda\bigl(
\mathcal{L}_{\mathrm{contact}}
+\mathcal{L}_{\mathrm{adj}}
+\mathcal{L}_{\mathrm{obj}}
\bigr).
\label{eq:total}
\end{equation}

\paragraph{Grouping extraction.}
The heads do not modify the flow trajectory.
We read the same-object logits from the final step of the single sampling run, apply a sigmoid, and symmetrize to obtain a pairwise affinity matrix.
Fragments are grouped by average-linkage agglomerative clustering on these affinities with a cut at $\tau=0.7$, and the number of resulting groups gives $\hat M$ (Supp. Sec.~\ref{sup:readout}).

\section{\benchmark\ Dataset}
\label{sec:benchmark}

Recent methods such as RPF~\cite{sun_rectified_2025}, SARe~\cite{jia_sare_2026}, and TORA~\cite{lee_tora_2026} reach part accuracies of up to $97\%$ on the Breaking Bad everyday subset~\cite{sellan_breaking_2022}. At this level the differences between methods are small, and the benchmark has limited power to rank new ones. Its coverage also restricts what can be measured. This benchmark covers only 20 object categories, so generalization across shape distributions is tested on a small set, and contains exclusively single-object collections, so grouping cannot be evaluated at all. A further limitation is that objects are normalized to a common size, which discards absolute dimensions. For mixed object collections this matters in two ways.
First, absolute size is informative about membership. A fragment cannot belong to an object smaller than itself, i.e., the fragments of one object lie within a size range set by that object. Under per-object normalization, the fragments of different objects are rescaled by different factors, so their sizes cannot be compared across objects.
Second, the normalization factor used by assembly methods such as the above is computed from the assembled object. This is undefined particularly for a collection of several objects, thus evaluating with it gives a model information that is unavailable in practice.
Real collections, such as excavated fragments, are measured in metric units, and a benchmark should preserve that scale.

\begin{figure*}[t]\centering
\begin{panelgrid}{@{}c@{\hskip 2\pgap}c@{}}
\ptitle{Everyday} & \ptitle{GSO} \\[1pt]
\raisebox{-0.5\height}{\includegraphics[width=0.485\textwidth,height=0.190\textwidth,keepaspectratio]{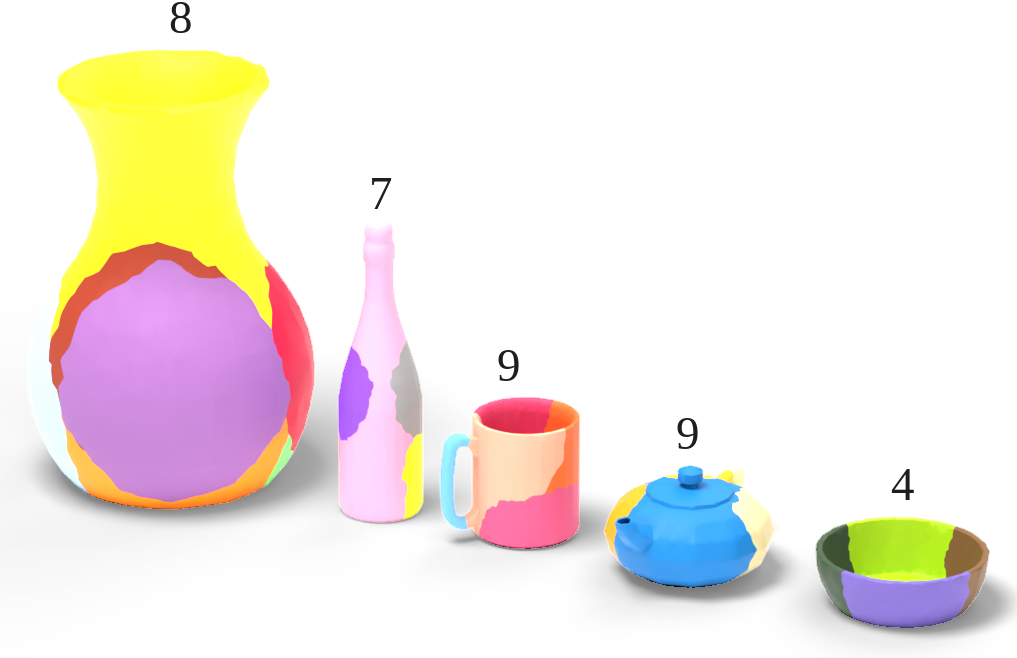}} & \raisebox{-0.5\height}{\includegraphics[width=0.485\textwidth,height=0.190\textwidth,keepaspectratio]{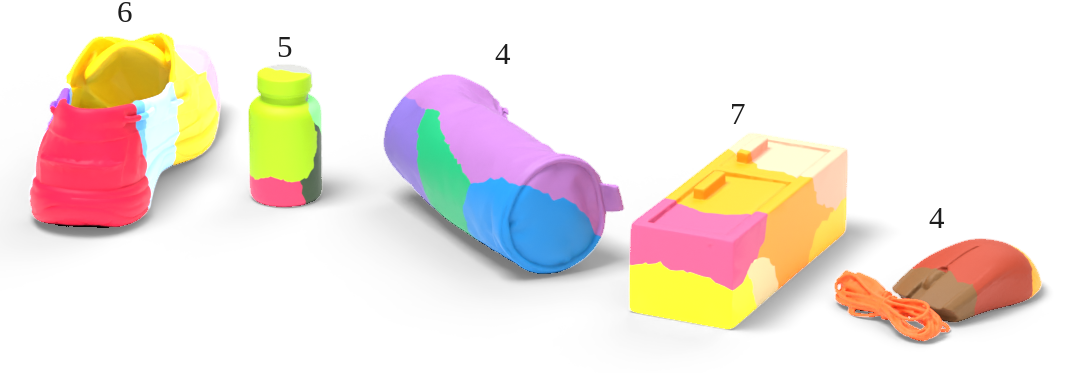}} \\[\pgap]
\ptitle{Toys4K} & \ptitle{OmniObject3D} \\[1pt]
\raisebox{-0.5\height}{\includegraphics[width=0.485\textwidth,height=0.190\textwidth,keepaspectratio]{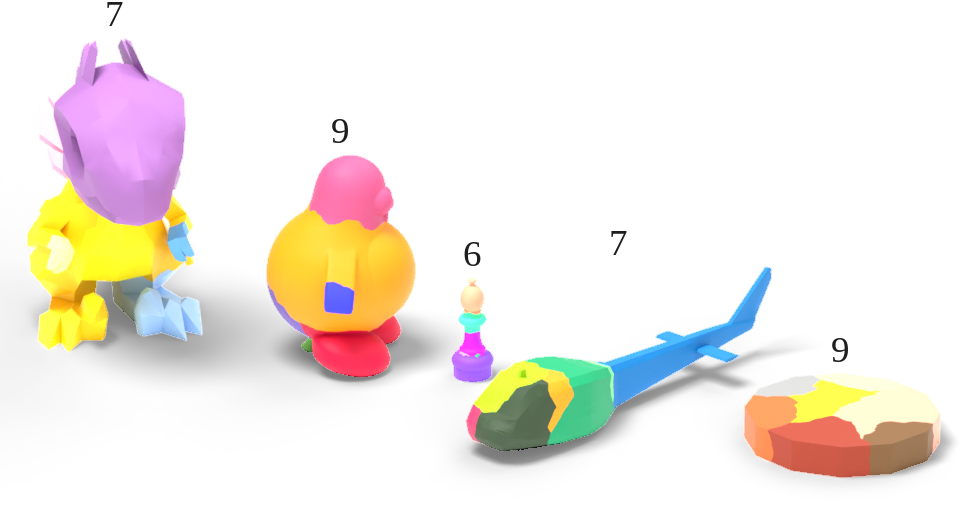}} & \raisebox{-0.5\height}{\includegraphics[width=0.485\textwidth,height=0.190\textwidth,keepaspectratio]{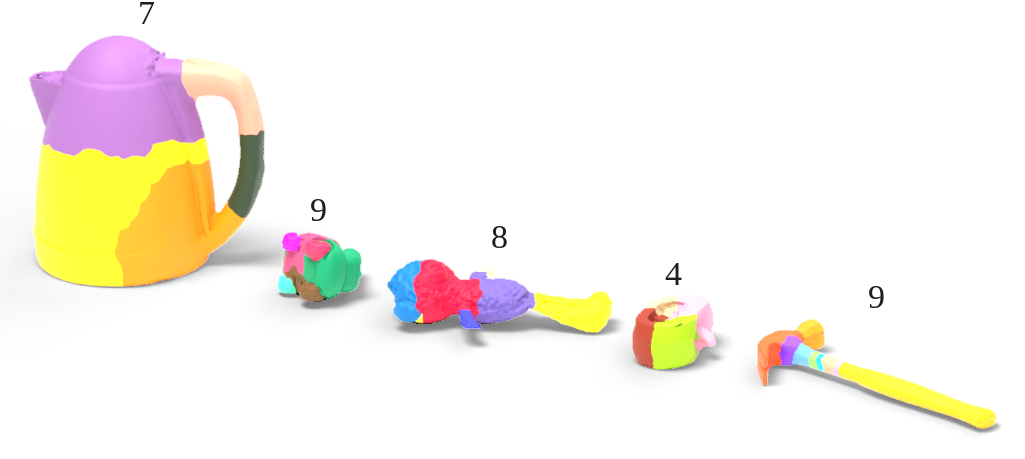}} \\[2\pgap]
\end{panelgrid}

\begin{panelgrid}{@{}c@{\hskip 2\pgap}c@{\hskip 2\pgap}c@{}}
\ptitle{Input} & \ptitle{Fragments, spread out} & \ptitle{Target objects} \\[1pt]
\raisebox{-0.5\height}{\includegraphics[width=0.214\textwidth,height=0.200\textwidth,keepaspectratio]{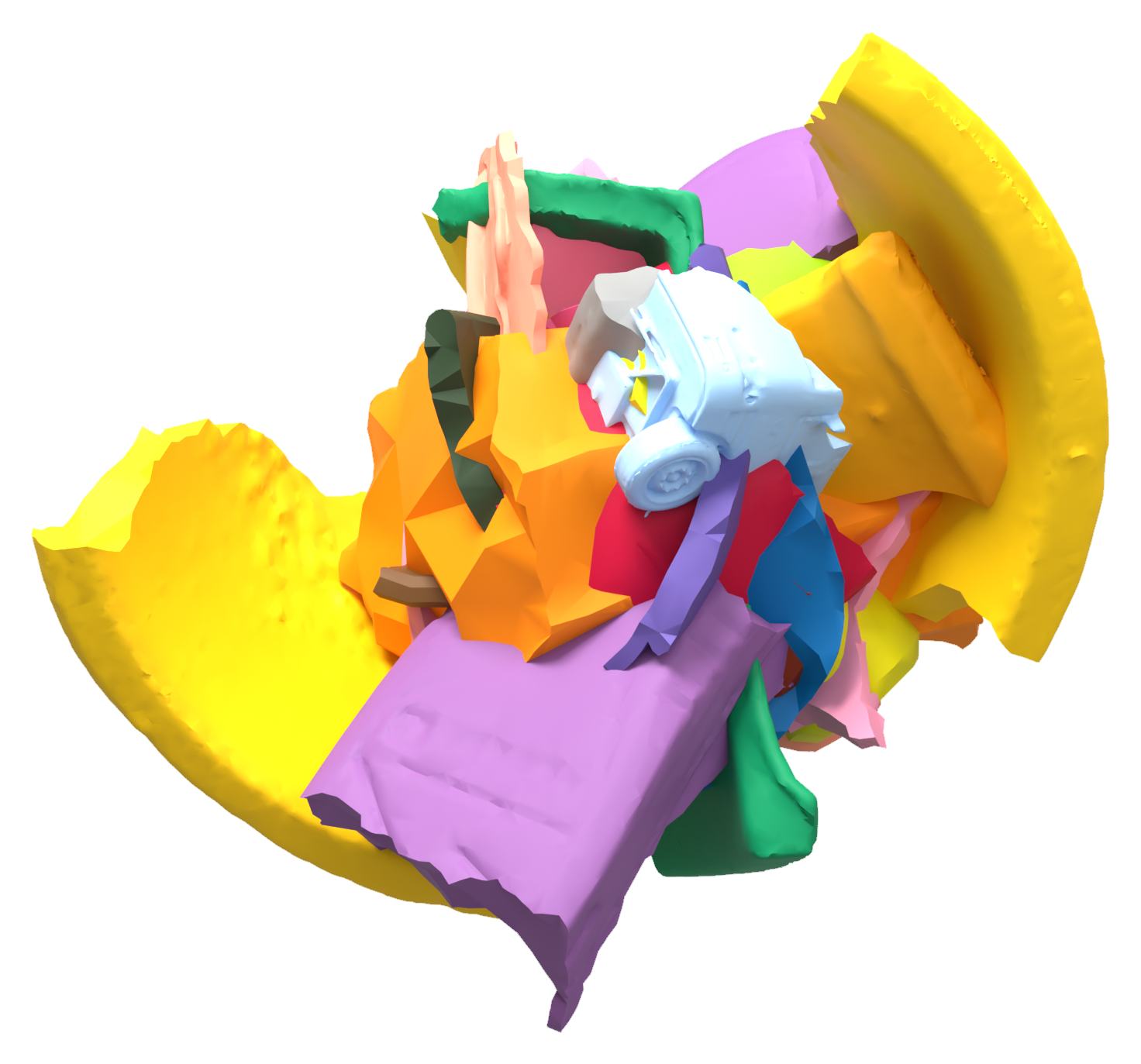}} & \raisebox{-0.5\height}{\includegraphics[width=0.404\textwidth,height=0.200\textwidth,keepaspectratio]{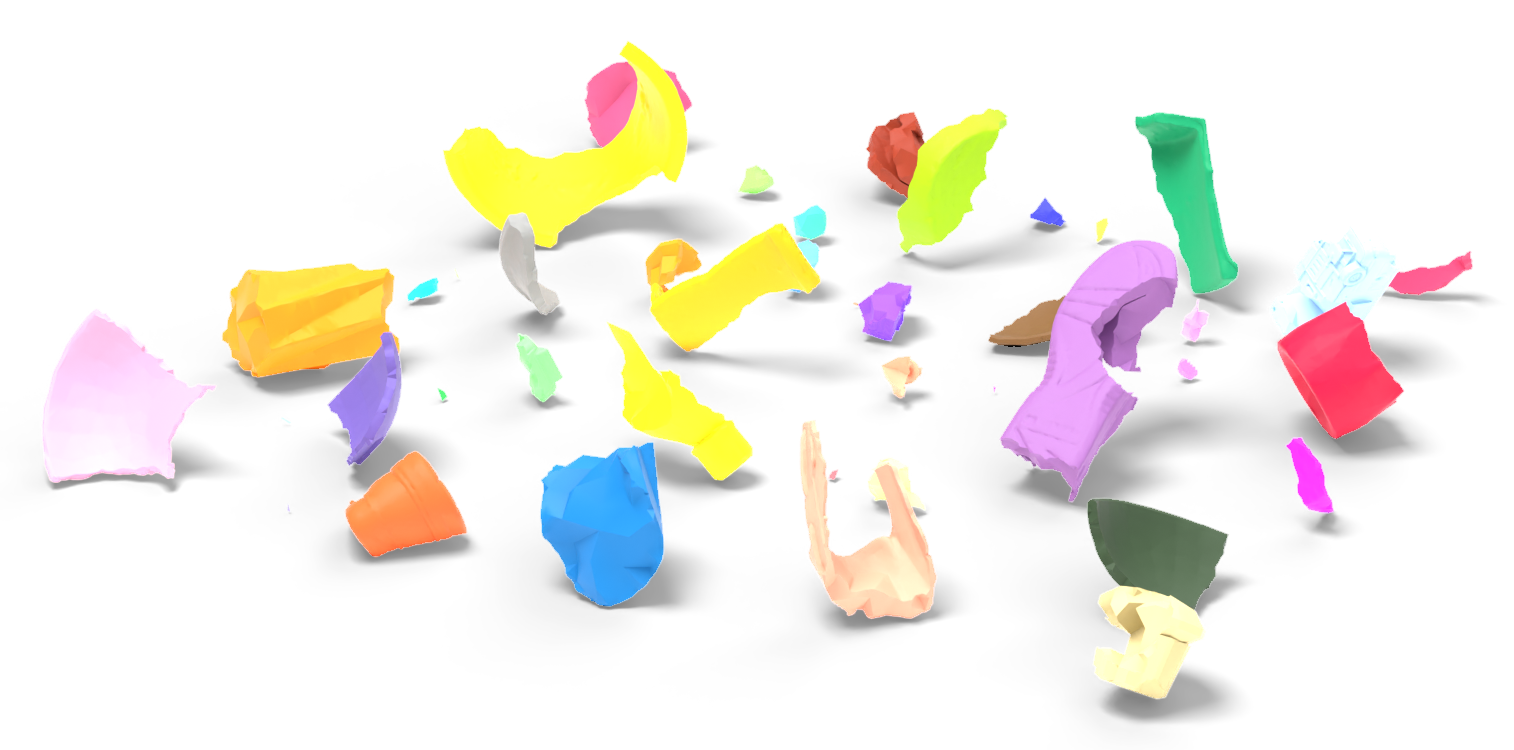}} & \raisebox{-0.5\height}{\includegraphics[width=0.245\textwidth,height=0.200\textwidth,keepaspectratio]{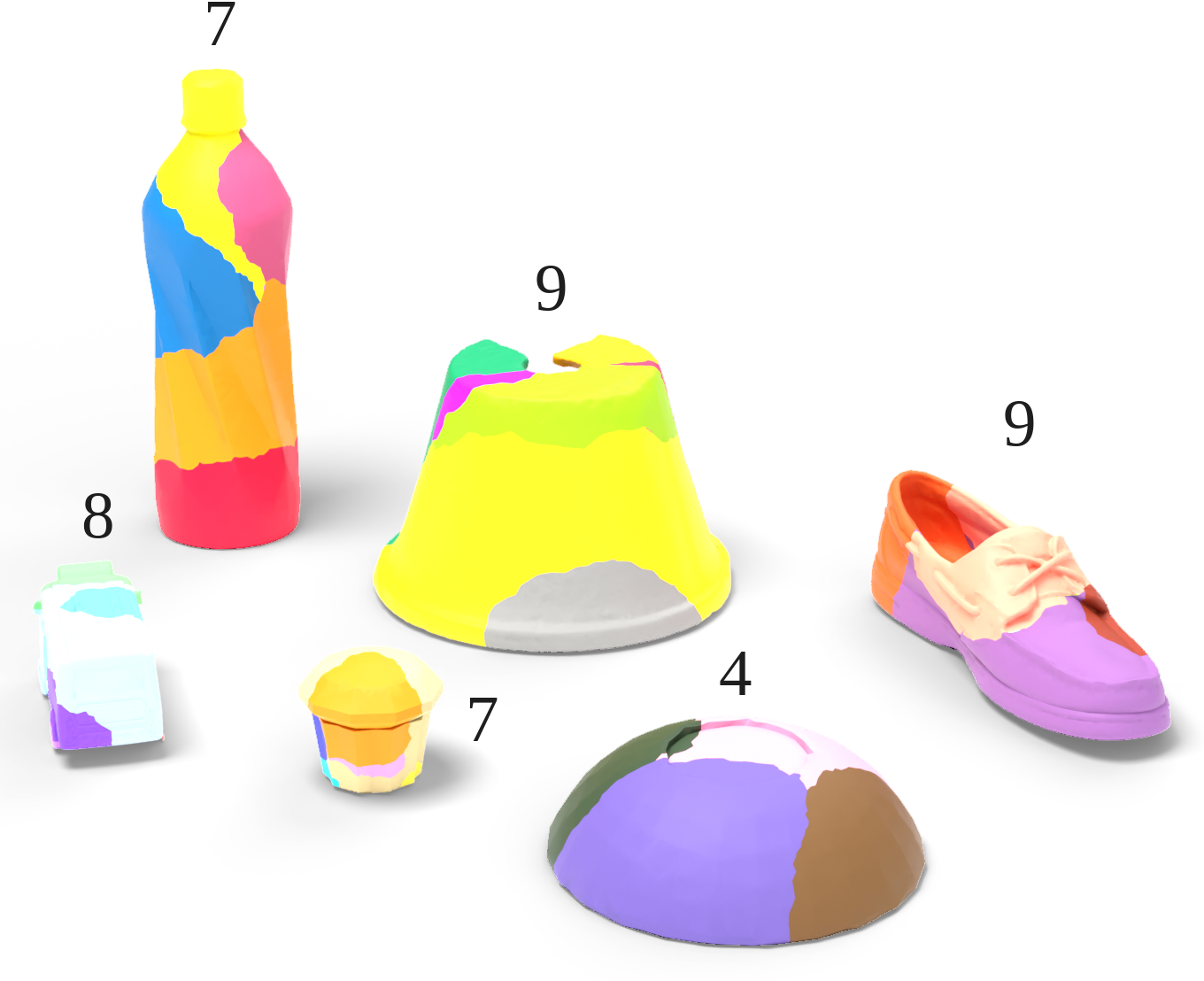}} \\
\end{panelgrid}
\caption{\textbf{\benchmark{} at a glance.} \emph{Top:} five validation objects from each of the four sources, in their most stable resting poses with one color per fragment. The number above or beside each object is its number of fragments. Each strip is scaled to fit, so sizes are comparable within a strip only. \emph{Bottom:} one six-object collection drawn from all four sources (two Everyday, one GSO, one Toys4K and two OmniObject3D objects, 44 fragments) at metric scale. Left, the input as the model receives it: every fragment centered at the origin in a random orientation. Middle, the same fragments spread on the floor for visibility. Right, the target: the assembled objects in their most stable resting poses (Supp. Sec.~\ref{sup:repro}), which places the bowl and the flower pot rim-down, and moved apart for display, since the target superimposes all objects at the origin.}
\label{fig:benchmark}
\end{figure*}

Our \benchmark{} addresses these limitations with metric-scale collections of up to 10 objects and 100 fragments, composed of $669{,}080$ fractures. It comprises $8{,}705$ objects from the Breaking Bad everyday subset, Toys4K~\cite{stojanov_using_2021}, Google Scanned Objects (GSO)~\cite{downs_google_2022}, and OmniObject3D (OO3D)~\cite{wu_omniobject3d_2023}, covering 307 distinct object categories. All objects are fractured with the Breaking Bad pipeline, and the benchmark contains $17.6\times$ as many distinct objects and $15.4\times$ as many fractures as the Breaking Bad everyday subset (Table~\ref{tab:processed_datasets}). Sample objects and a collection are shown in Supp. Fig.~\ref{fig:benchmark}.
\begin{table}[t]
\centering
\footnotesize
\caption{\textbf{\benchmark{} details}. Four diverse object datasets comprise the benchmark. Fractura is evaluation-only and not listed. In parentheses, the categories not already present in the datasets listed above; the total counts distinct categories. \vspace{-5pt}
}
\newcommand{\cat}[2]{\makebox[1.6em][r]{#1}\;\makebox[2.6em][l]{\scriptsize #2}}

\begin{tabular}{@{}lcccc@{}}
\toprule
\textbf{Dataset} & \textbf{\# Objects} & \textbf{\# Categories} & \textbf{\# Fractures} & \textbf{Scale} \\
\midrule
Everyday &   494 & \cat{20}{(+20)}   &  43,545 & Synthetic \\
GSO      &   996 & \cat{17}{(+17)}   &  82,842 & Measured  \\
Toys4K   & 1,713 & \cat{101}{(+91)}  & 135,447 & Synthetic \\
OO3D     & 5,502 & \cat{213}{(+179)} & 407,246 & Measured  \\ \midrule
\rowcolor{oursrow}
\textbf{Total}   & 8,705 & \cat{307}{} & 669,080 & Both\\
\bottomrule 
\end{tabular}

\label{tab:processed_datasets}
\end{table}
GSO and OmniObject3D objects are 3D scans and carry measured metric scale. Breaking Bad and Toys4K meshes are normalized, so we draw from a per-category prior to assign a metric size to each object (Supp. Sec.~\ref{sec:supp_benchmark}). 
\section{Experiments}

\subsection{Experimental Setting}
\label{sec:evaluation_protocol}

A provided anchor is a fragment supplied at its ground-truth position and orientation and held fixed during the flow process. We refer to settings that provide such fragments as anchor-provided and specify whether one anchor is supplied per collection or per object.

\paragraph{Inference Collections.}
We compose collections from held-out objects with a fixed random seed and evaluate all methods on the same collections. To allow for comparison with existing methods, we compose collections of objects from individual datasets in the \benchmark{}, such as Everyday.
Every set contains 1,000 collections, except where the held-out split is too small (e.g., Fractura in Sec.~\ref{sec:fractura}).
The main comparison uses six objects per collection, as this is the largest collection that can accommodate the 64-fragment input limit of our baseline assemblers (TORA and RPF). We additionally evaluate scalability on collections of 10–100 objects, single-object assembly, and zero-shot transfer to real fractures.

\paragraph{Baselines.}
\label{sec:baselines}
(i) \textit{Single-stage} baselines apply the single-object assemblers RPF~\cite{sun_rectified_2025} and TORA~\cite{lee_tora_2026} to all fragments of a collection at once. We evaluate against anchor-provided RPF since it performs better than anchor-free RPF on single objects. TORA and RPF are not retrained, since both methods use object level normalization and token count, which would not allow for fair comparison without major architectural changes.
Following their protocol, they only receive as additional input the largest fragment of the collection as a provided anchor.
We use their released models, without retraining on the multi-object objective, to showcase that models trained on single objects do not carry over to mixed collections; 
(ii) \textit{Two-stage} baselines first group the fragments and then assemble each group separately.
For grouping, we use FPFH descriptor clustering~\cite{rusu_fast_2009} or a retrained 3DPGS~\cite{cheng_3dpgs_2025}.
Both are given the object count and one provided anchor per object, which seed the groups.
TORA, the leading model on Everyday, then assembles each group around its provided anchor;
(iii) \textit{Controlled baselines} separate the performance of grouping from that of assembly.
We provide as input to TORA, RPF, or \method{} the groups predicted by our same-object head (``Ours $\rightarrow$'') or the ground-truth groups (``GT $\rightarrow$''), and each group is assembled independently. 
Baselines that require a provided anchor (RPF and TORA) receive an anchor per object. ``Ours $\rightarrow$TORA'' receives only the largest (unposed) fragment as reference to enable a fair comparison to \method. 
In baselines that do not require one (\method{} and anchor-free RPF (RPF-AF)), every fragment of a group is provided centered and randomly rotated.
Implementation details are in Supp. Sec.~\ref{sup:baselines}, and results for two further baselines, CMNet~\cite{lee_combinative_2025} and the released 3DPGS checkpoint, in Supp. Sec.~\ref{sup:full_table}.

\paragraph{Metrics.}
We evaluate the predicted \textit{grouping} against the ground-truth object labels with ARI.
For \method{}, the grouping is the average-linkage clustering of the same-object affinities with a cut at $0.7$ (Sec.~\ref{sec:heads}). 
\textit{Assembly} is evaluated per object and averaged over objects, following Breaking Bad and RPF.
Part accuracy (PA) is the fraction of an object's fragments that lie within a Chamfer distance (CD) of $0.01$ of their true placement.
A method without provided anchors may place an assembled object anywhere, so its output cannot be compared with the ground truth directly.
Before evaluating, we therefore move each predicted object rigidly so that one \emph{reference fragment}, its largest, coincides with the ground-truth pose of that fragment, as in the anchor-free evaluation of RPF.
The single-stage baselines are aligned in the same way, with each object's anchor as the reference. Baselines with one provided anchor per object need no alignment.
Since evaluation is always aligned to the anchor or the largest fragment, in every method at least one fragment is always scored to the correct pose, which alone yields 35.2\% PA.
Since a collection may contain several copies of the same object (interchangeable fragments), all metrics are copy-aware and accept a fragment at the pose of its counterpart in any copy (Supp. Sec.~\ref{sup:protocol}).

However, PA is computed with ground-truth object membership, so it ignores the predicted groups and does not show whether an object was recovered as a whole.
We thus introduce the joint part accuracy (JPA), which counts a fragment \textit{only} if it is placed correctly \emph{and} its predicted group is matched to its object.
As in panoptic segmentation~\cite{kirillov_panoptic_2019,dahnert_panoptic_2022}, a group is matched to an object when the intersection over union of their fragment sets exceeds $0.5$.
With ground-truth groups, every group matches its object, so JPA equals PA.
The object recovery quality (ORQ), used in Sec.~\ref{sec:scaling}, is the panoptic quality with JPA as its quality term: the summed JPA of matched objects divided by $\mathrm{TP}+\tfrac12\mathrm{FP}+\tfrac12\mathrm{FN}$, where unmatched groups are false positives and unmatched objects are false negatives. JPA measures how many fragments are placed correctly within matched groups, whereas ORQ additionally accounts for the number of correct, extra, and missing groups, and the two coincide when the number of predicted groups equals the ground truth.

\subsection{Multi-Object Assembly}
\label{sec:multiobj}
    \begin{table}[t]
    \newcommand{\blocktitle}[1]{\multicolumn{8}{@{}c@{}}{{\textit{#1}}}}
    \centering
    \footnotesize
    \setlength{\tabcolsep}{3.5pt}
\caption{\textbf{Multi-object assembly on \benchmark{}.} 
Tested on $1,000$ collections with six BreakingBad-Everyday objects.
Two-stage methods ``$A \rightarrow B$'': cluster fragments into objects with $A$, then assemble each cluster with $B$.
\emph{Provided anchor} marks methods given fragments fixed at their ground-truth pose: the largest fragment of the collection (\emph{Per coll.}) or one fragment of each object (\emph{Per obj.}) (Sec.~\ref{sec:baselines}).
Bold marks the best result without oracle clustering, and blue shaded rows use our model.
CD is the median over objects.}
    \vspace{-7pt}
    \resizebox{\linewidth}{!}{
    \begin{tabular}{@{}lccccccc@{}}
    \toprule
   \textbf{Method} & \textbf{Clustering} & \textbf{Provided} & \textbf{ARI} $\,\uparrow$ & \textbf{JPA}$\,\uparrow$ & \textbf{PA}$\,\uparrow$ & \textbf{CD}$\,\downarrow$ & \textbf{RE}$\,\downarrow$ \\[-1pt]
 & \textbf{approach} & \textbf{anchor} & & {\scriptsize (\%)} & {\scriptsize (\%)} & {\scriptsize ($\times10^{-3}$)} & {\scriptsize (deg.)} \\
    \midrule
    \rowcolor{gray!12}
    \blocktitle{Single-stage} \\
    \midrule 
    \rowcolor{oursstrong}
    \textbf{MOCA} (\textit{ours}) & -- & -- & \textbf{0.92} & 85.4 & 88.2 & 0.04 & 19.3 \\
    RPF  & -- & Per coll. & -- & -- & 36.8 & 14.06 & 60.2 \\
    TORA  & -- & Per coll. & -- & -- & 49.5 & 9.65 & 51.4 \\
    \midrule
    \rowcolor{gray!12}
    \blocktitle{Two-stage with predicted object clustering} \\
    \midrule
    FPFH $\rightarrow$ TORA & FPFH & Per obj. & 0.20 & 11.0 & 45.4 & 66.68 & 57.8 \\
    3DPGS $\rightarrow$ TORA & 3DPGS & Per obj. & 0.32 & 19.0 & 50.4 & 36.39 & 52.7 \\
    \rowcolor{oursrow}
    Ours $\rightarrow$ TORA & Ours & -- & \textbf{0.92} & 36.1 & 37.7 & 6.67 & 56.2 \\
    \rowcolor{oursrow}
    Ours $\rightarrow$ RPF-AF & Ours & -- & \textbf{0.92} & 85.2 & 87.1 & \textbf{0.02} & 20.0 \\
    \rowcolor{oursrow}
    Ours $\rightarrow$ Ours & Ours & -- & \textbf{0.92} & \textbf{85.9} & \textbf{88.3} & 0.04 & \textbf{19.2} \\
    \midrule
    \rowcolor{gray!12}
    \blocktitle{Two-stage with oracle object clustering} \\
    \midrule
    GT $\rightarrow$ TORA & Oracle & Per obj. & 1.00 & 94.7 & 94.7 & $<$0.01 & 9.6 \\
    GT $\rightarrow$ RPF & Oracle & Per obj. & 1.00 & 90.7 & 90.7 & 0.02 & 17.8 \\
    GT $\rightarrow$ RPF-AF & Oracle & -- & 1.00 & 89.7 & 89.7 & 0.02 & 18.1 \\
    \rowcolor{oursrow}
    GT $\rightarrow$ Ours & Oracle & -- & 1.00 & 90.4 & 90.4 & 0.03 & 17.6 \\
    \bottomrule
    \end{tabular}
    }
    \label{tab:multiobj}
    \end{table}

\begin{figure*}[t]\centering
\resizebox{0.88\linewidth}{!}{
\begin{panelgrid}{@{}c@{\hskip\pgap}c@{\hskip\pgap}c@{\hskip\pgap}c@{}}
\ptitle{Input} & \ptitle{3DPGS $\rightarrow$ TORA} & \ptitle{Ours} & \ptitle{Ground truth} \\[1pt]

\raisebox{-0.5\height}{\includegraphics[width=0.115\textwidth,height=0.228\textwidth,keepaspectratio]{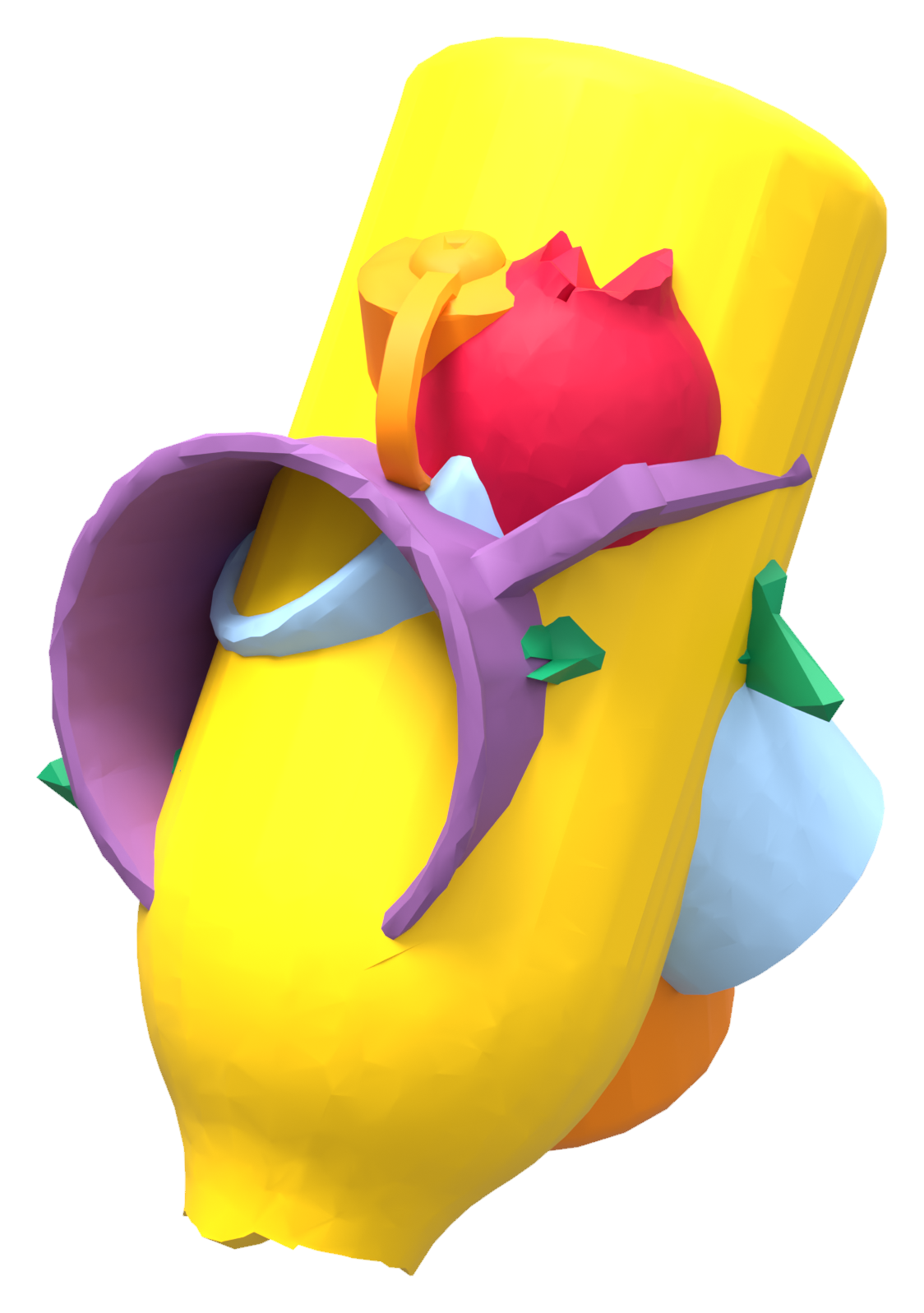}} & \raisebox{-0.5\height}{\includegraphics[width=0.283\textwidth]{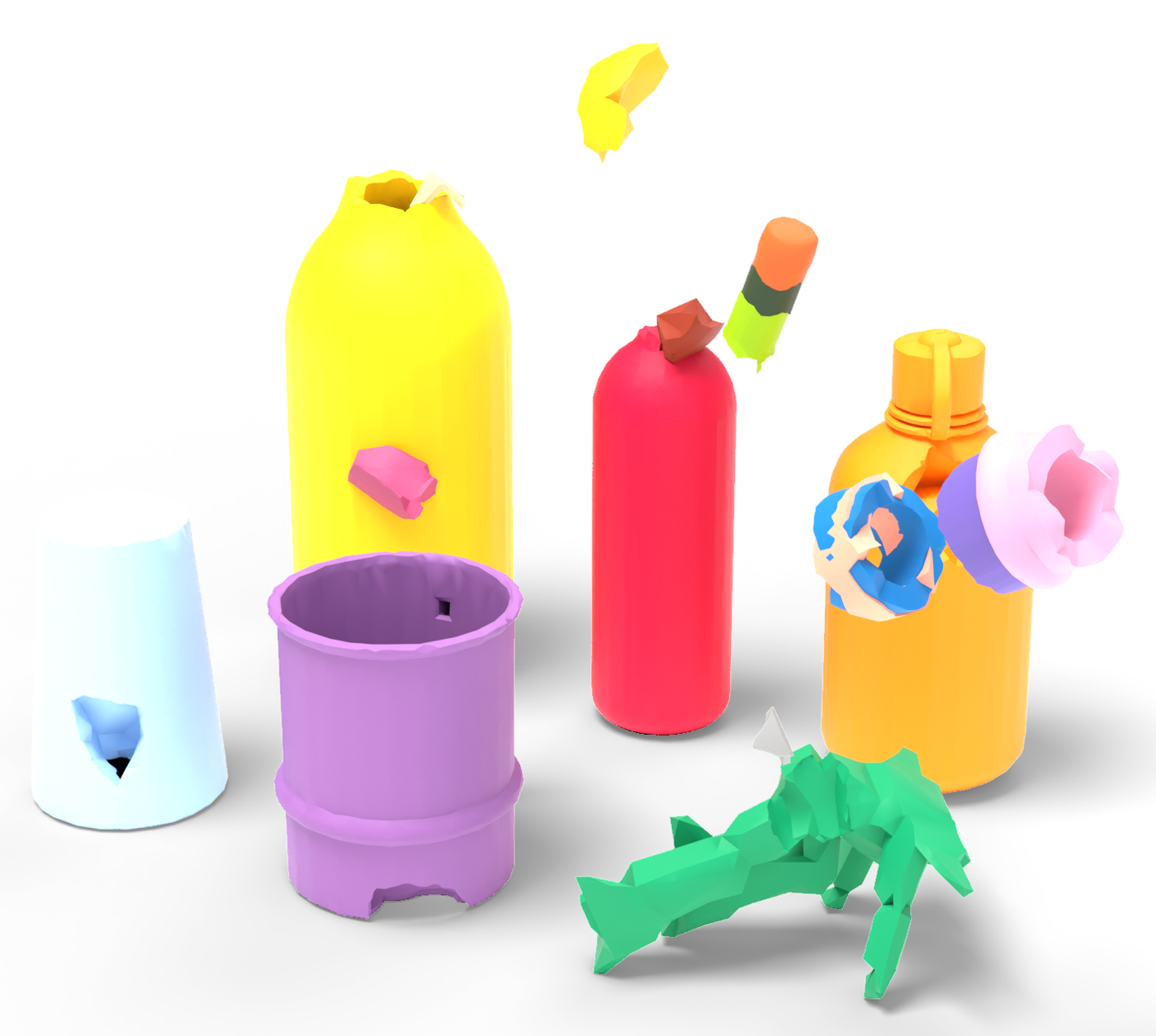}} & \raisebox{-0.5\height}{\includegraphics[width=0.283\textwidth]{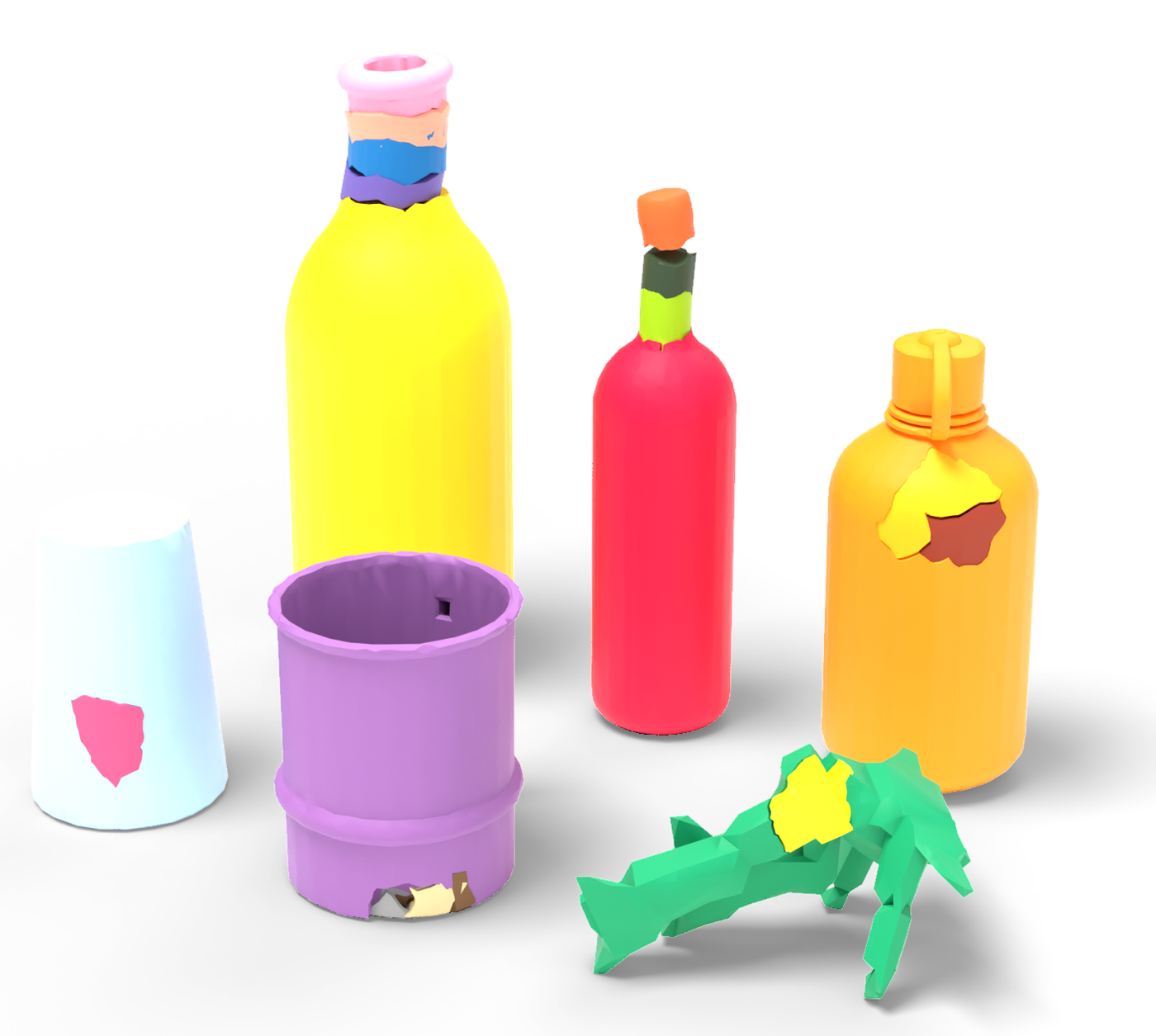}} & \raisebox{-0.5\height}{\includegraphics[width=0.283\textwidth]{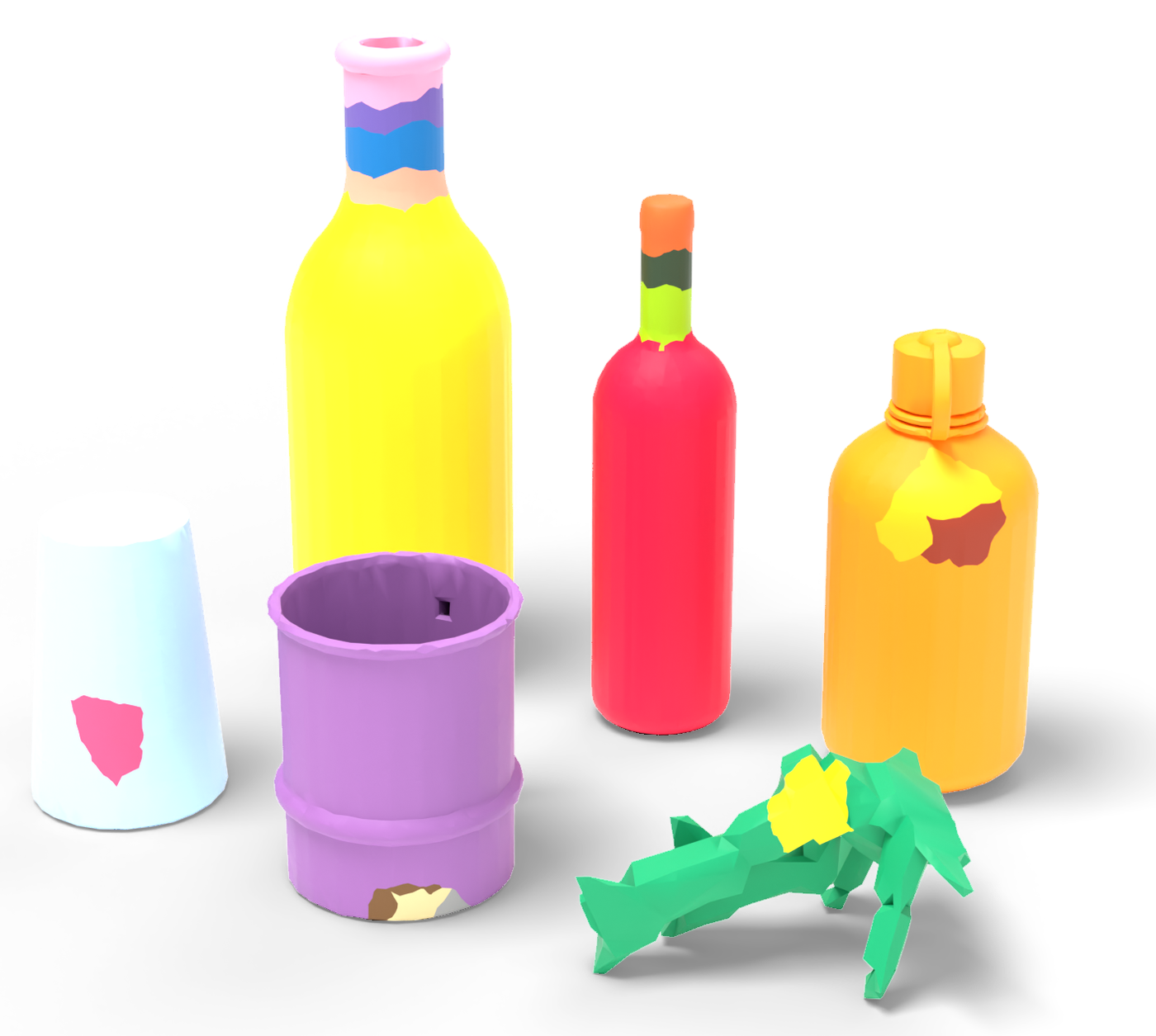}} \\[\pgap]
\raisebox{-0.5\height}{\includegraphics[width=0.115\textwidth,height=0.157\textwidth,keepaspectratio]{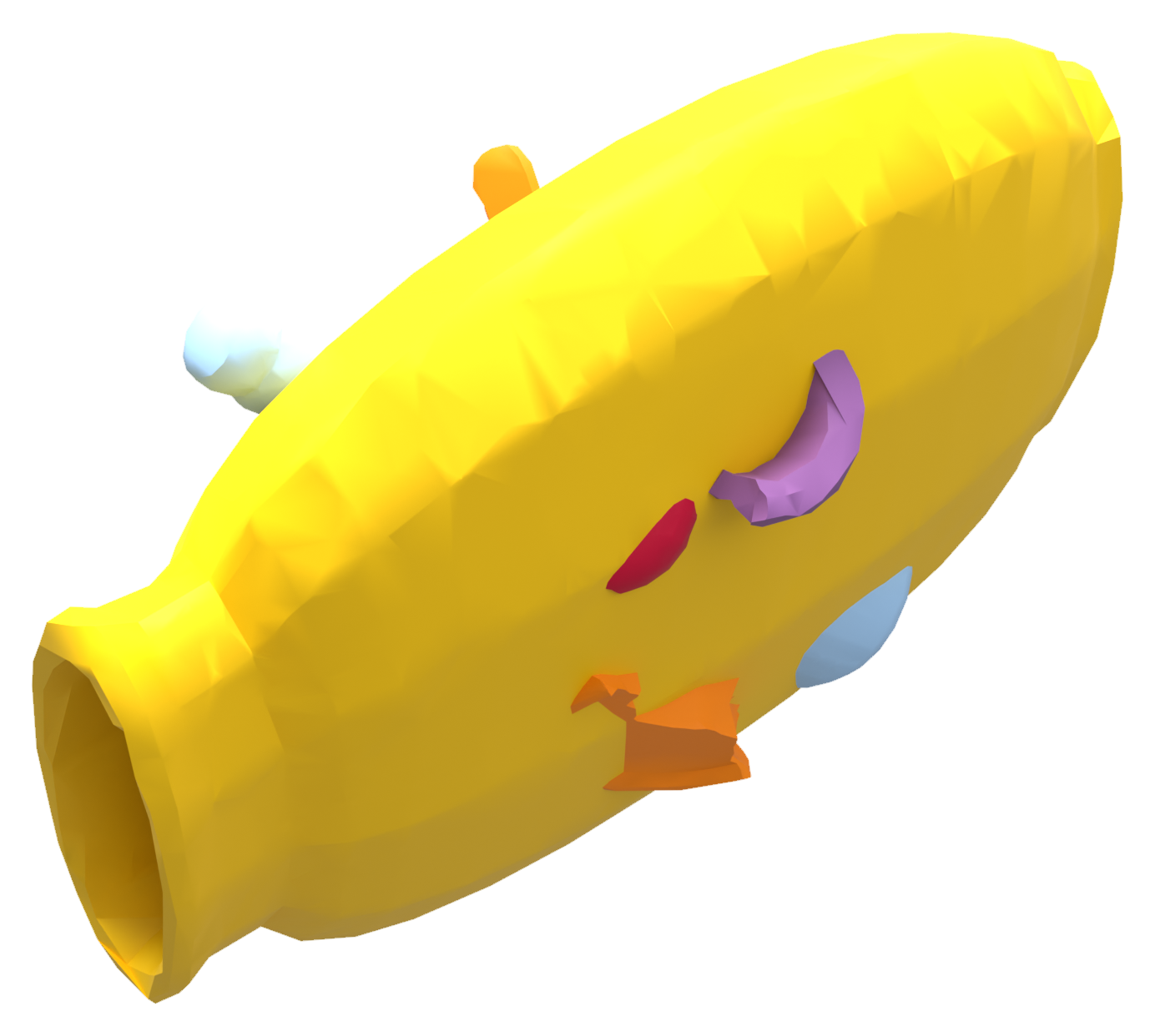}} & \raisebox{-0.5\height}{\includegraphics[width=0.283\textwidth]{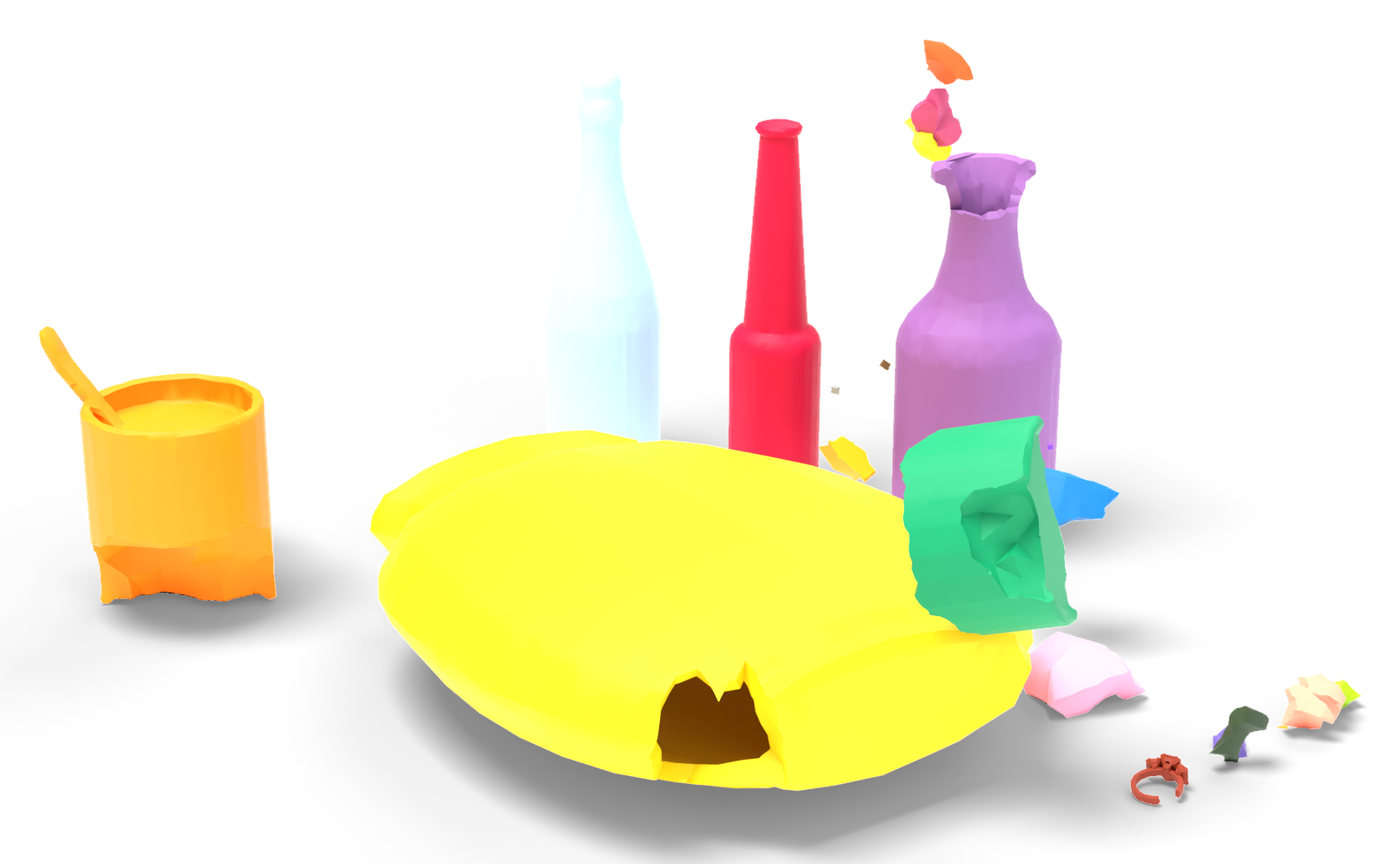}} & \raisebox{-0.5\height}{\includegraphics[width=0.283\textwidth]{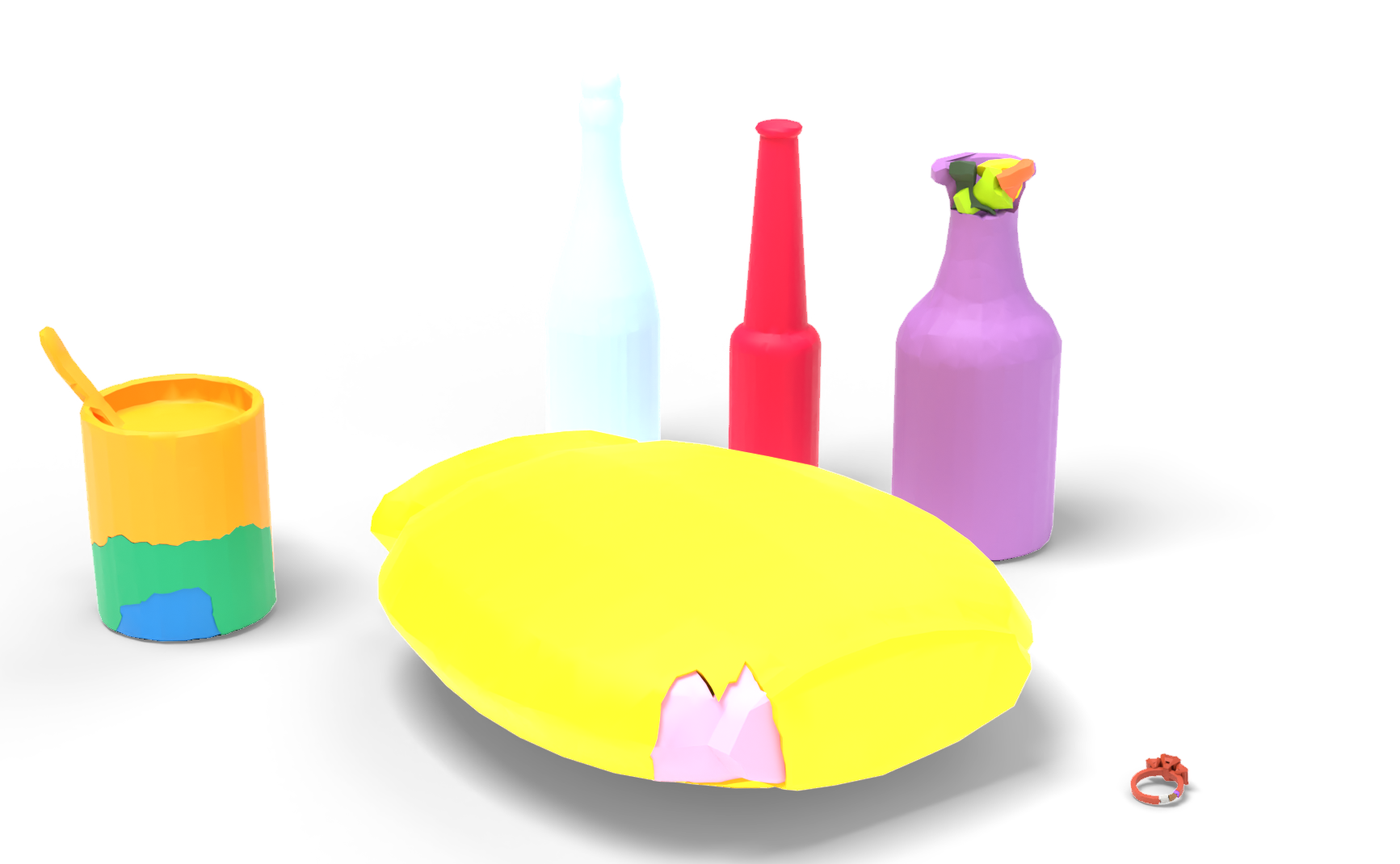}} & \raisebox{-0.5\height}{\includegraphics[width=0.283\textwidth]{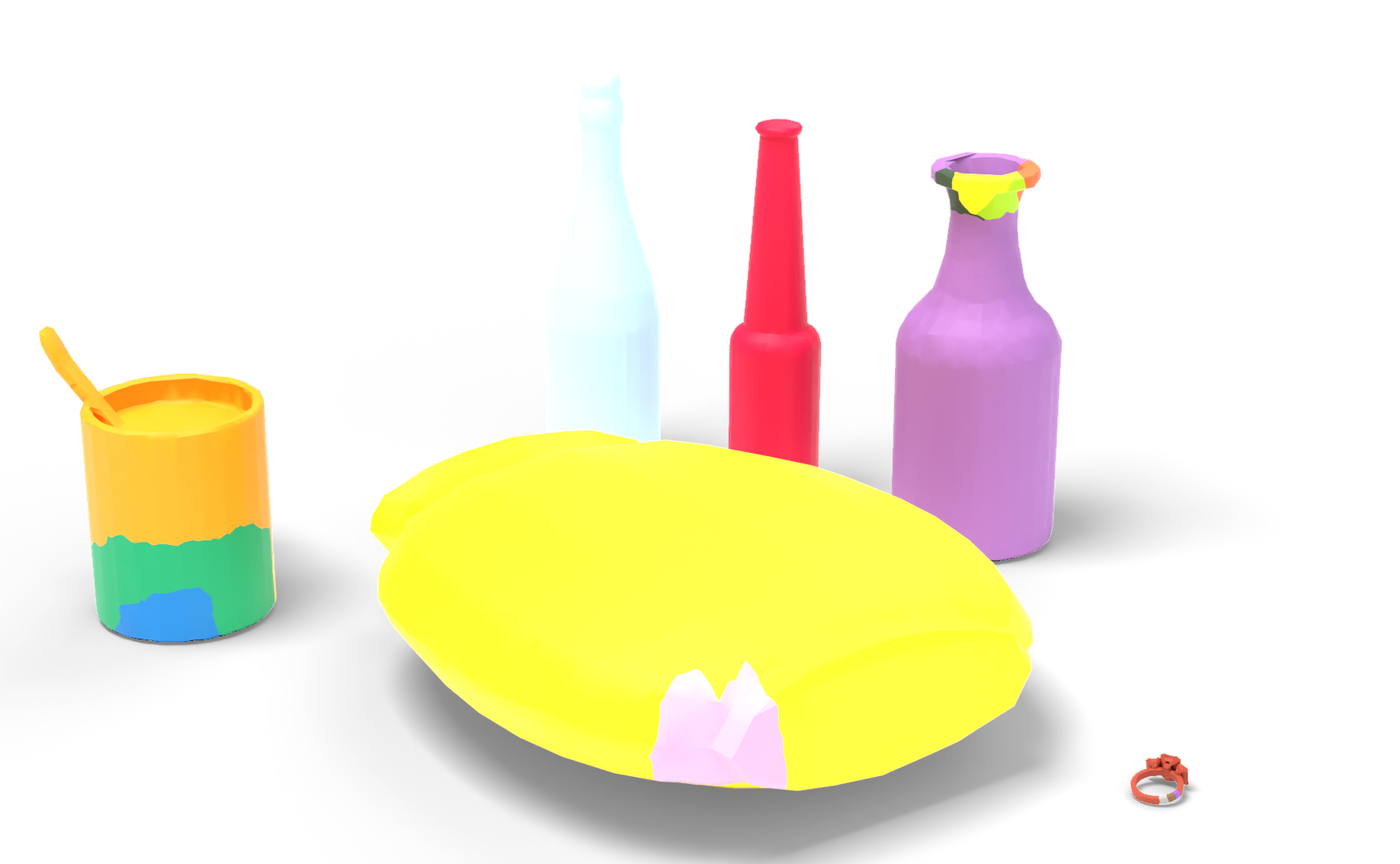}} \\[\pgap]
\raisebox{-0.5\height}{\includegraphics[width=0.115\textwidth,height=0.230\textwidth,keepaspectratio]{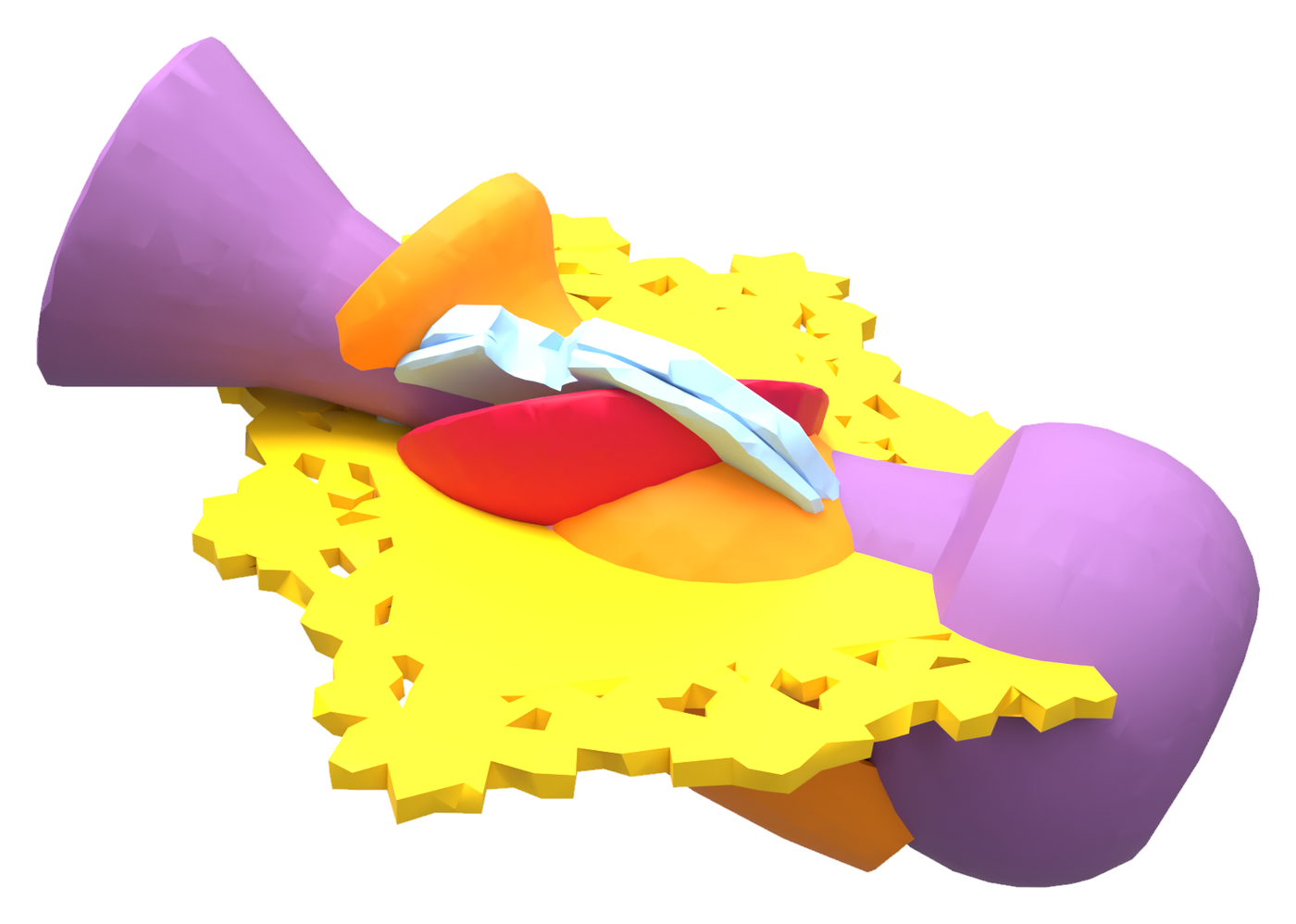}} & \raisebox{-0.5\height}{\includegraphics[width=0.283\textwidth]{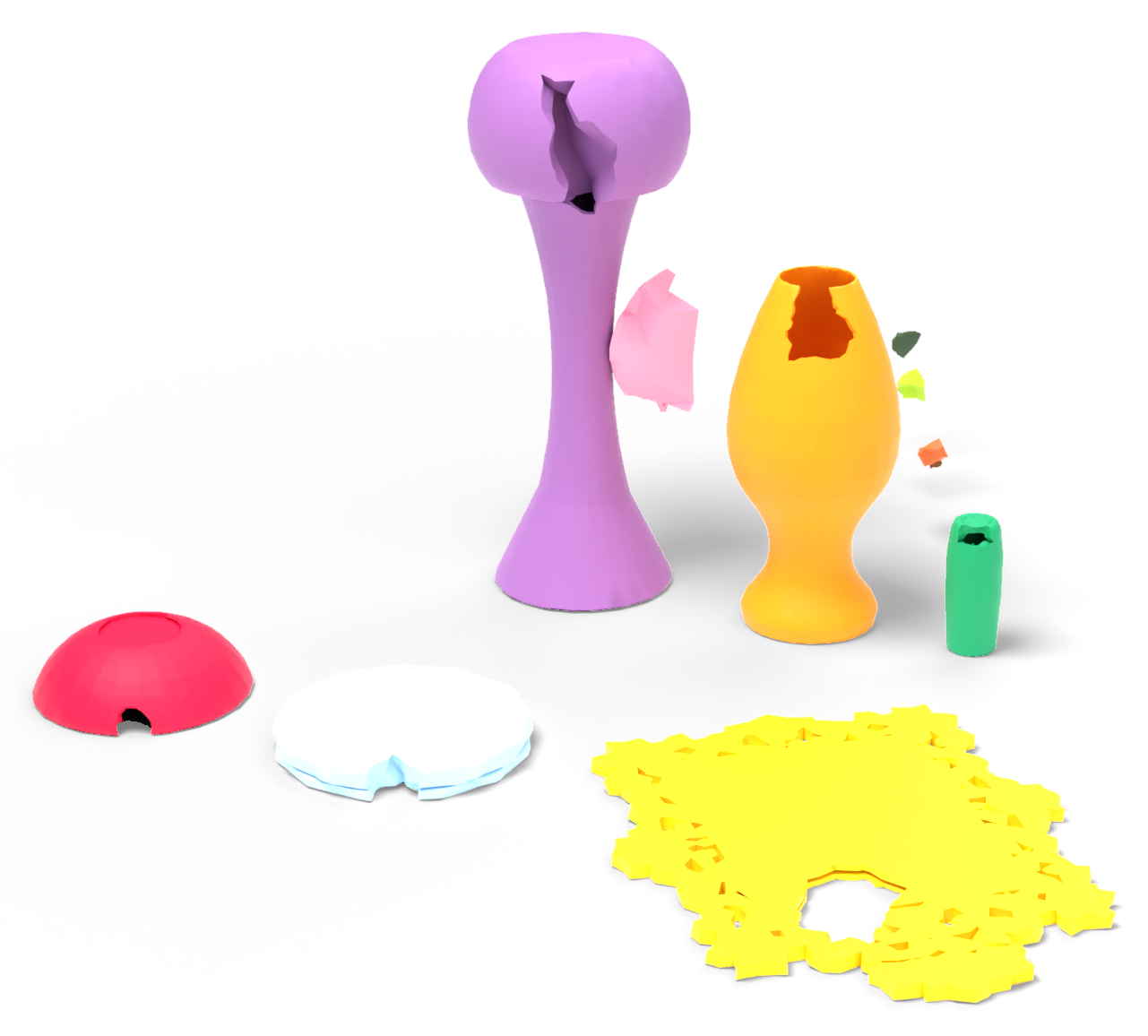}} & \raisebox{-0.5\height}{\includegraphics[width=0.283\textwidth]{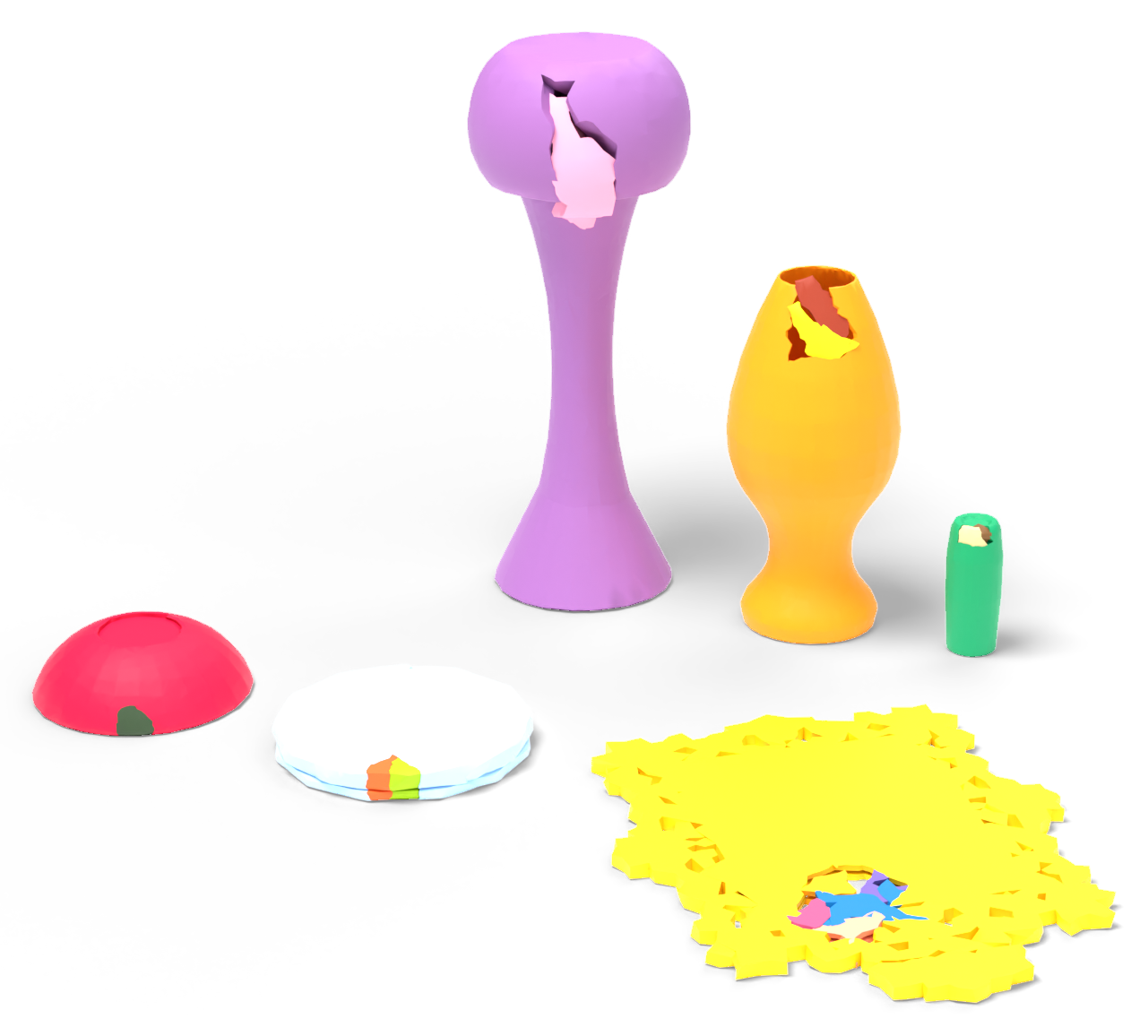}} & \raisebox{-0.5\height}{\includegraphics[width=0.283\textwidth]{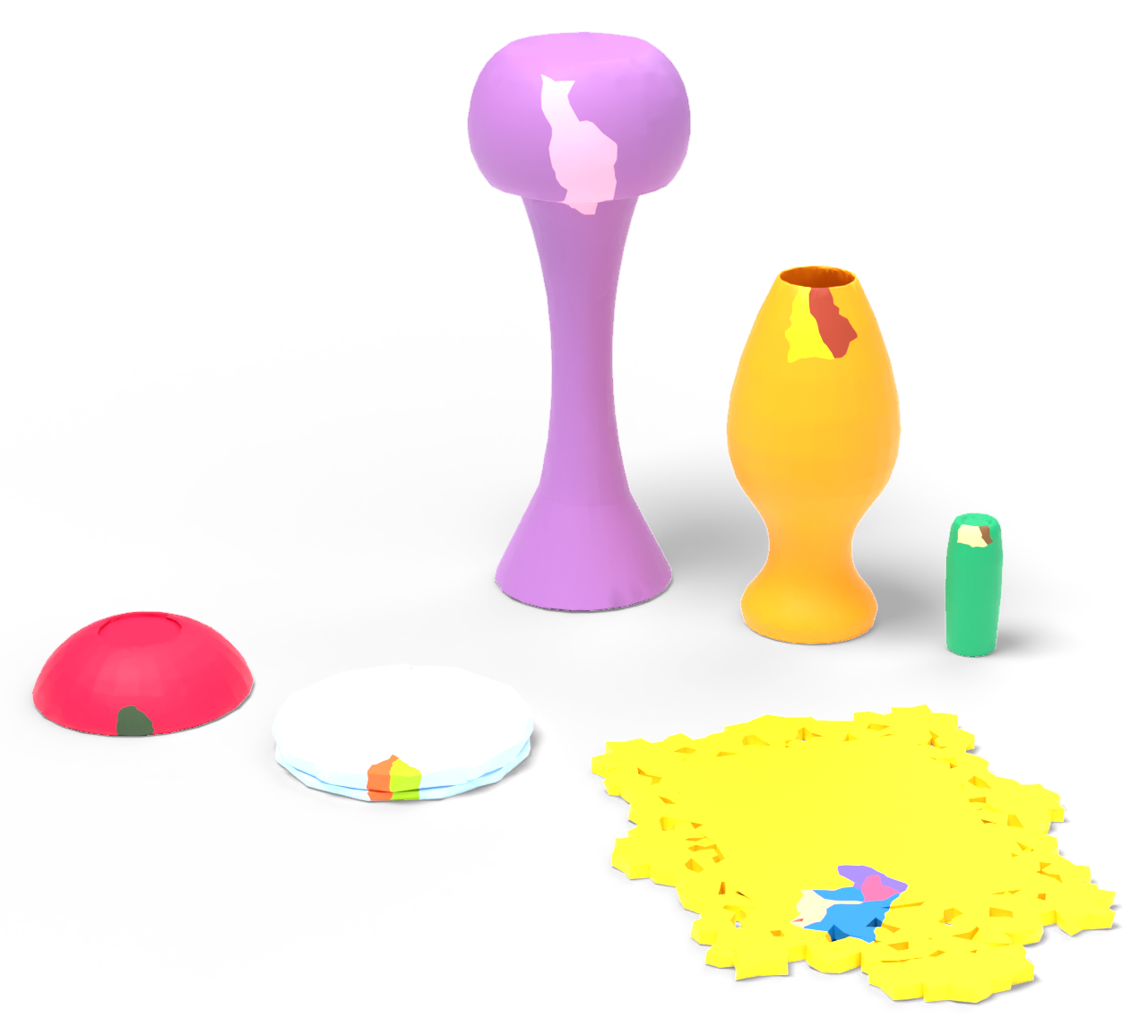}} \\[\pgap]
\end{panelgrid}
}
\caption{\textbf{Qualitative results on six-object Everyday collections.} Left
  to right: the input, every fragment centred at the origin in a random
  orientation and overlaid; the strongest grouping-and-assembly pipeline
  (3DPGS (retrained) $\rightarrow$ TORA), given the object count and one
  provided anchor per object; \method{} (Ours) from the mixed fragments alone; and
  the ground truth. Each fragment keeps one color across the columns.
For visualization only, each predicted group is rotated and translated as a whole so that one fragment matches its pose in the displayed ground truth. Relative fragment poses within each group are unchanged.
  Poses within a group are the model's output.}
\label{fig:qualitative}
\end{figure*}

Given only the mixed fragments, \method{} places 88.2\% of fragments correctly, recovers the grouping at 0.92 ARI, and reaches 85.4\% JPA (Table~\ref{tab:multiobj}, Fig.~\ref{fig:qualitative}; per dataset in Supp. Sec.~\ref{sup:datasets}), 2.2 PA points below the same objects assembled alone with oracle groups.
It predicts the exact object count in 83\% of collections (mean error 0.20), and 83\% of the objects rest on an accepted stable face (Supp. Sec.~\ref{sup:poses}).

\paragraph{Anchors do not replace grouping.}
The reference fragments alone score 35.2\% PA since evaluation already aligns them to the ground truth. Thus, only the remaining 64.8 points measure assembly.
The single-object assemblers applied end-to-end recover at most 22\% of that range (49.5\% PA).
The two-stage baselines, given the object count and one provided anchor per object, recover at most 23\% (50.4\% PA). They perform poorly on grouping collections (ARI at most 0.32), and TORA then assembles groups that mix several objects (JPA at most 19.0\%).
We also tested GPT Astra acting in a 3D environment with the same inputs, which reaches 47.8\% on 20 of these collections (Supp. Sec.~\ref{sup:agent}).
\method{} achieves 88.2\% PA without anchors, exceeding the 35.2\% reference-only score decisively.

\paragraph{What the anchor-free architecture costs.}
\method{} reaches 85.4\% JPA, 9.3 points below GT $\rightarrow$ TORA (94.7\%), which receives oracle groups and provided anchors.
Not knowing the groups accounts for 5.0 of these points: given oracle groups, our assembler reaches 90.4\% (GT $\rightarrow$ Ours).
Of the 5.0 points, 2.2 are lost in placement (88.2\% PA against 90.4\%), and 2.8 are fragments placed correctly but in a group that is not matched to their object.
Assembling each predicted group separately (Ours $\rightarrow$ Ours, 85.9\%) recovers only 0.5 points and takes longer ($0.34$\,s against $0.19$\,s per object, Supp. Sec.~\ref{sup:cost}).
The other 4.3 points separate our assembler without an anchor from TORA with one. \method{} trained with a provided anchor closes most of the gap to TORA on single objects (Sec.~\ref{sec:singleobj}).
Without provided anchors and on the same oracle groups, RPF-AF reaches 89.7\% against 90.4\% for our assembler.

\subsection{Single-Object Assembly}
\label{sec:singleobj}

\begin{table}[t]
\newcommand{\blocktitle}[1]{\multicolumn{7}{@{}c@{}}{{\textit{#1}}}}
\centering
\footnotesize
\setlength{\tabcolsep}{7pt}
\caption{\textbf{Single-object assembly.}
\emph{Provided anchor} marks methods given one fragment fixed at its ground-truth pose; \method{} receives none.
\emph{Tokens} is the mean number of points or tokens transported per object, and \emph{Time} is the sampling time per object.
Bold marks the best result in each block.
CD is the mean over objects.}
\vspace{-5pt}
\resizebox{\linewidth}{!}{
\begin{tabular}{@{}lcccccc@{}}
\toprule
\textbf{Method} & \textbf{Provided} & \textbf{Tokens}$\,\downarrow$ & \textbf{Time}$\,\downarrow$ & \textbf{PA}$\,\uparrow$ & \textbf{CD}$\,\downarrow$ & \textbf{RE}$\,\downarrow$ \\[-1pt]
 & \textbf{anchor} & {\scriptsize (per obj.)} & {\scriptsize (s / obj.)} & {\scriptsize (\%)} & {\scriptsize ($\times10^{-3}$)} & {\scriptsize (deg.)} \\
\midrule
\rowcolor{gray!12}
\blocktitle{Everyday, 1,000 objects} \\
\midrule
\rowcolor{oursstrong}
\textbf{MOCA} (\textit{ours}) & -- & \textbf{1,130} & \textbf{0.15} & 90.4 & 1.06 & 17.9 \\
RPF  & Yes & 5,000 & 0.67 & 91.3 & 0.81 & 17.7 \\
TORA & Yes & 5,000 & 0.67 & \textbf{95.0} & \textbf{0.26} & \textbf{9.3} \\
\midrule
\rowcolor{gray!12}
\blocktitle{Fractura, zero-shot, 139 objects (46 real scans)} \\
\midrule
\rowcolor{oursstrong}
\textbf{MOCA} (\textit{ours}) & -- & \textbf{1,425} & \textbf{0.21} & 56.6 & 26.7 & 42.0 \\
RPF  & Yes & 5,000 & 0.66 & 64.4 & 6.8 & 46.4 \\
TORA & Yes & 5,000 & 0.64 & \textbf{74.6} & \textbf{3.8} & \textbf{35.4} \\
\bottomrule
\end{tabular}
}
\label{tab:singleobj}
\vspace{-5pt}
\end{table}
Without an anchor, \method{} places 90.4\% (PA) of the fragments of a single Everyday object (Table~\ref{tab:singleobj}), 0.9 points below RPF and 4.6 below TORA, which both receive a provided anchor.
The missing anchor explains most of the gap to TORA: trained with a provided anchor, the \method{} architecture scores 93.3\%, 2.9 points above \method{} and 1.7 below TORA (Supp. Sec.~\ref{sup:anchored}).
It does so with the same 1,130 tokens per object, 4.4 times fewer than the 5,000 points of TORA.

\subsection{Robustness and Limitations}
\label{sec:fractura}
\label{sec:scaling}

\begin{figure}[t]
\centering
\includegraphics[width=\linewidth]{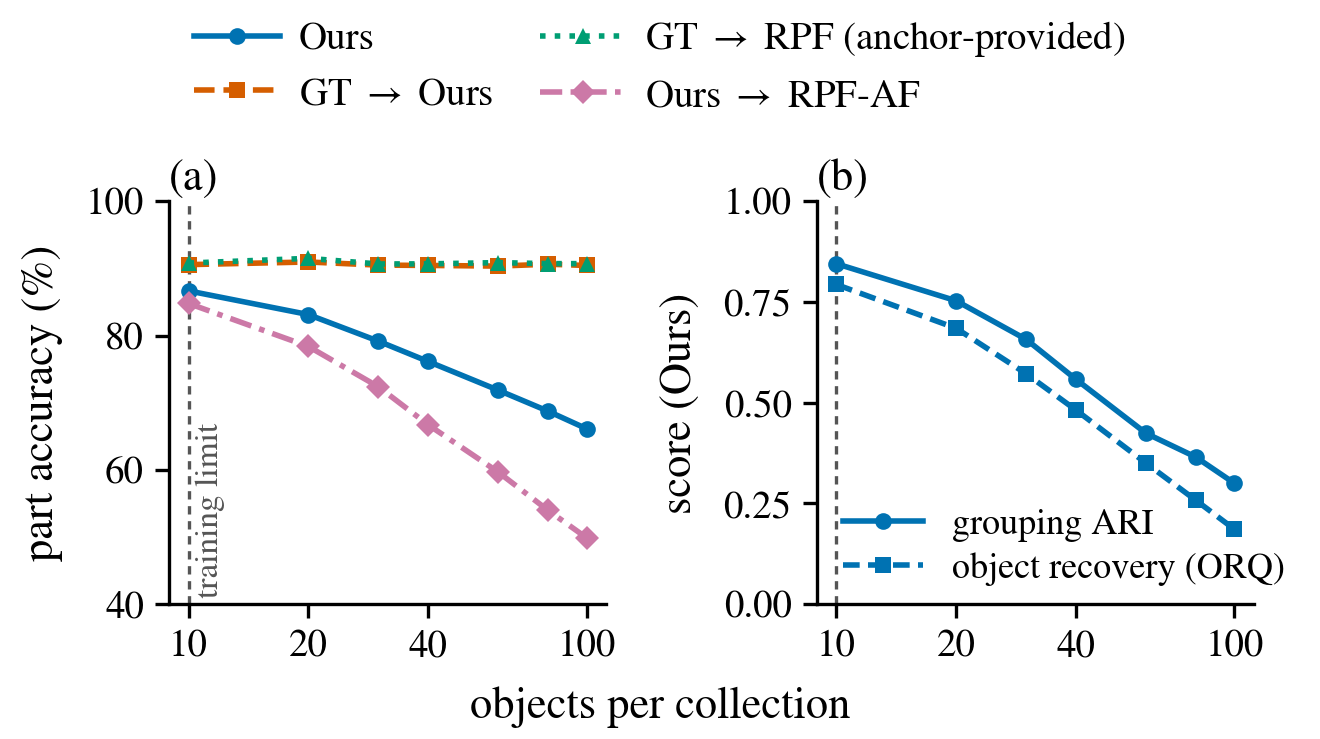}
\caption{\textbf{Scaling on Everyday beyond the training range, 10 to 100
  objects per collection (evaluation on 100 collections each up to 40 objects, 50
  beyond, 45 at 100)}. (a) Part accuracy of \method{} and of two-stage baselines. 
  (b) Our grouping ARI and object recovery quality
  (ORQ, as a fraction): grouping and object recovery
  degrade as the collection increases. 
  The vertical dashed line marks the training limit of ten objects and 100 fragments.
  }
\label{fig:collection-size}
\end{figure}

\textit{Larger collections.}
Figure~\ref{fig:collection-size} evaluates collections of 10 to 100 objects, beyond the training range of ten.
Assembly degrades gradually (PA from 86.7\% to 66.1\%), whereas grouping does not hold (ARI from 0.85 to 0.30), and object recovery follows the grouping (ORQ from 79.4\% to 18.6\%).
Grouping is the limiting factor on scaling, as the number of cross-object pairs grows quadratically with the collection (Supp. Sec.~\ref{sup:readout}).

\noindent \textit{Real fractures.}
Zero-shot transfer to Fractura~\cite{li_garf_2025}, a dataset of simulated and real bone fractures, is hard for every method. Relative to performance on Everyday, TORA, RPF, and \method{} lose 20, 27, and 34 points (Table~\ref{tab:singleobj}). \method{} ends below both baselines, which receive a provided anchor.
It places 60.2\% on simulated and 49.4\% on real fractures, whose contact surfaces are a median $0.45$\,mm apart. This indicates that part of its larger loss comes from degraded fracture surfaces. Eroding Everyday fragments by $0.5$\,mm costs \method{} 13.1 points against 1.2 for RPF and 1.1 for TORA (Supp. Sec.~\ref{sup:erosion}).
Fine-tuning for one epoch on eroded fragments recovers most of that loss on Everyday but only 2.3 points on Fractura.
On ten-object Fractura collections, \method{} (42.5\%) still exceeds the single-stage TORA and FPFH two-stage baselines with provided anchors (34.7\% and 38.0\%, Supp. Sec.~\ref{sup:fractura_piles}).

\textit{Incomplete and ambiguous fragments.}
Three extraneous fragments added to an Everyday single-object collection cost \method{} 6.4 PA points against 16.4 for TORA. \method's same-object head rejects 50\% of the extraneous ones while keeping 97\% of the true fragments.
Missing fragments are harder and three removed ones cost 8.1 points against 6.5 for TORA (Supp. Sec.~\ref{sup:missing}).
Repeated shapes make grouping inherently ambiguous. Pairs of objects that share a base mesh are only 1.1\% of all object pairs in the six-object \benchmark, yet make up $1/3$ of merged pairs (Supp. Sec.~\ref{sup:failures}).

\section{Conclusion}
We introduced \method, an anchor-free method that
groups and assembles a mixed collection of fragments in a single pass, without anchor fragments or a known object count. 
Because each fragment receives a number of latent tokens that grows with its surface area, an object costs 1,130 tokens, 4.4
times fewer than RPF and TORA, which allows collections of 100 fragments to be processed jointly.
Auxiliary supervision supports assembly and provides an explicit grouping, 
and training against the stable resting poses of each object removes the dependence on a reference fragment or a canonical up axis.
To evaluate this setting, we introduced \benchmark{}, which contains multi-object collections at metric scale and measures grouping and assembly from the fragments alone.
On six-object collections, \method{} places 88.2\% of fragments correctly, within 2.5 points of RPF given ground-truth groups and anchors, and matches it when both receive the same groups.
However, grouping beyond ten objects and transfer to real fractures remain open problems.
These results show that grouping and assembly can be predicted jointly from a mixed collection by a
single model, at a fraction of the per-object cost of current assemblers.

\section{Acknowledgements}
Nicolas Dickenmann is supported by the Swiss Study Foundation and the Traugott and Josefine Niederberger-Kobold Foundation. Tao Sun is supported by the Stanford Graduate Fellowship (SGF) and the Stanford Robotics Center Scholar Fellowship. The authors also acknowledge the computing resources provided by the NSF ACCESS Allocation \#CIS261420. Jing Zhang is supported by Schmidt Sciences through its Humanities and Artificial Intelligence Virtual Institute (HAVI).

{
    \small
    \bibliographystyle{ieeenat_fullname}
    \bibliography{references}

\begin{thebibliography}{36}
\providecommand{\natexlab}[1]{#1}
\providecommand{\url}[1]{\texttt{#1}}
\expandafter\ifx\csname urlstyle\endcsname\relax
  \providecommand{\doi}[1]{doi: #1}\else
  \providecommand{\doi}{doi: \begingroup \urlstyle{rm}\Url}\fi

\bibitem[Besl and McKay(1992)]{besl_method_1992}
Paul~J. Besl and Neil~D. McKay.
\newblock A {Method} for {Registration} of 3-{D} {Shapes}.
\newblock \emph{IEEE Transactions on Pattern Analysis and Machine Intelligence}, 14\penalty0 (2):\penalty0 239--256, 1992.

\bibitem[Blanco-González and Chapman(2014)]{blanco-gonzalez_new_2014}
Antonio Blanco-González and John Chapman.
\newblock A {New} {Method} for {Identifying} {Sherd} {Refits}: {A} {Case} {Study} from the {Neolithic} of {Northumbria}, {UK}.
\newblock \emph{Journal of Field Archaeology}, 39\penalty0 (3):\penalty0 248--255, 2014.

\bibitem[Blanco-González et~al.(2014)Blanco-González, Kreiter, Badreshany, Chapman, and Pánczel]{blanco-gonzalez_matching_2014}
Antonio Blanco-González, Attila Kreiter, Kamal Badreshany, John Chapman, and Péter Pánczel.
\newblock Matching {Sherds} to {Vessels} through {Ceramic} {Petrography}: {An} {Early} {Neolithic} {Iberian} {Case} {Study}.
\newblock \emph{Journal of Archaeological Science}, 50:\penalty0 139--152, 2014.

\bibitem[Cheng and Stathaki(2024)]{cheng_g-fars_2024}
Junfeng Cheng and Tania Stathaki.
\newblock G-{FARS}: {Gradient}-{Field}-based {Auto}-{Regressive} {Sampling} for {3D} {Part} {Grouping}, 2024.

\bibitem[Cheng et~al.(2025)Cheng, Yang, and Stathaki]{cheng_3dpgs_2025}
Junfeng Cheng, Yingkai Yang, and Tania Stathaki.
\newblock {3DPGS}: {3D} {Probabilistic} {Graph} {Search} for {Archaeological} {Piece} {Grouping}.
\newblock \emph{Proceedings of the AAAI Conference on Artificial Intelligence}, 39\penalty0 (3):\penalty0 2447--2454, 2025.

\bibitem[Dahnert et~al.(2022)Dahnert, Hou, Nießner, and Dai]{dahnert_panoptic_2022}
Manuel Dahnert, Ji Hou, Matthias Nießner, and Angela Dai.
\newblock Panoptic {3D} {Scene} {Reconstruction} {From} a {Single} {RGB} {Image}, 2022.
\newblock arXiv:2111.02444 [cs.CV].

\bibitem[Downs et~al.(2022)Downs, Francis, Koenig, Kinman, Hickman, Reymann, McHugh, and Vanhoucke]{downs_google_2022}
Laura Downs, Anthony Francis, Nate Koenig, Brandon Kinman, Ryan Hickman, Krista Reymann, Thomas~B. McHugh, and Vincent Vanhoucke.
\newblock Google {Scanned} {Objects}: {A} {High}-{Quality} {Dataset} of {3D} {Scanned} {Household} {Items}, 2022.
\newblock arXiv:2204.11918 [cs.RO].

\bibitem[Gojcic et~al.(2020)Gojcic, Zhou, Wegner, Guibas, and Birdal]{gojcic_learning_2020}
Zan Gojcic, Caifa Zhou, Jan~D. Wegner, Leonidas~J. Guibas, and Tolga Birdal.
\newblock Learning multiview {3D} point cloud registration, 2020.
\newblock arXiv:2001.05119 [cs.CV].

\bibitem[Harish et~al.(2021)Harish, Nagar, and Raman]{harish_rgl-net_2021}
Abhinav~Narayan Harish, Rajendra Nagar, and Shanmuganathan Raman.
\newblock {RGL}-{NET}: {A} {Recurrent} {Graph} {Learning} framework for {Progressive} {Part} {Assembly}, 2021.
\newblock arXiv:2107.12859 [cs.CV].

\bibitem[Huang et~al.(2020)Huang, Zhan, Fan, Mo, Shao, Chen, Guibas, and Dong]{huang_generative_2020}
Jialei Huang, Guanqi Zhan, Qingnan Fan, Kaichun Mo, Lin Shao, Baoquan Chen, Leonidas Guibas, and Hao Dong.
\newblock Generative {3D} {Part} {Assembly} via {Dynamic} {Graph} {Learning}, 2020.
\newblock arXiv:2006.07793 [cs.CV].

\bibitem[Huang et~al.(2021)Huang, Gojcic, Usvyatsov, Wieser, and Schindler]{huang_predator_2021}
Shengyu Huang, Zan Gojcic, Mikhail Usvyatsov, Andreas Wieser, and Konrad Schindler.
\newblock {PREDATOR}: {Registration} of {3D} {Point} {Clouds} with {Low} {Overlap}, 2021.
\newblock arXiv:2011.13005 [cs.CV].

\bibitem[Jia et~al.(2026)Jia, Wang, Yang, Jiang, Luo, Ye, and Tang]{jia_sare_2026}
Hanze Jia, Chunshi Wang, Yuxiao Yang, Zhonghua Jiang, Yawei Luo, Shuainan Ye, and Tan Tang.
\newblock {SARe}: {Structure}-{Aware} {Generative} {3D} {Fragment} {Reassembly}, 2026.
\newblock arXiv:2603.21611 [cs.CV].

\bibitem[Kirillov et~al.(2019)Kirillov, He, Girshick, Rother, and Dollár]{kirillov_panoptic_2019}
Alexander Kirillov, Kaiming He, Ross Girshick, Carsten Rother, and Piotr Dollár.
\newblock Panoptic {Segmentation}, 2019.
\newblock arXiv:1801.00868 [cs.CV].

\bibitem[Lee et~al.(2025)Lee, Min, Lee, Park, and Cho]{lee_combinative_2025}
Nahyuk Lee, Juhong Min, Junhong Lee, Chunghyun Park, and Minsu Cho.
\newblock Combinative {Matching} for {Geometric} {Shape} {Assembly}, 2025.

\bibitem[Lee et~al.(2026)Lee, Chen, Pollefeys, and Hong]{lee_tora_2026}
Nahyuk Lee, Zhiang Chen, Marc Pollefeys, and Sunghwan Hong.
\newblock {TORA}: {Topological} {Representation} {Alignment} for {3D} {Shape} {Assembly}, 2026.
\newblock arXiv:2604.04050 [cs.CV].

\bibitem[Li et~al.(2025)Li, Jiang, Chen, Xu, Tan, Wang, Fang, Zyskowski, McPherron, Iovita, Feng, and Zhang]{li_garf_2025}
Sihang Li, Zeyu Jiang, Grace Chen, Chenyang Xu, Siqi Tan, Xue Wang, Irving Fang, Kristof Zyskowski, Shannon~P. McPherron, Radu Iovita, Chen Feng, and Jing Zhang.
\newblock {GARF}: {Learning} {Generalizable} {3D} {Reassembly} for {Real}-{World} {Fractures}, 2025.
\newblock arXiv:2504.05400 [cs.CV].

\bibitem[Lipman et~al.(2023)Lipman, Chen, Ben-Hamu, Nickel, and Le]{lipman_flow_2023}
Yaron Lipman, Ricky T.~Q. Chen, Heli Ben-Hamu, Maximilian Nickel, and Matt Le.
\newblock Flow {Matching} for {Generative} {Modeling}, 2023.
\newblock arXiv:2210.02747 [cs.LG].

\bibitem[Liu et~al.(2022)Liu, Gong, and Liu]{liu_flow_2022}
Xingchao Liu, Chengyue Gong, and Qiang Liu.
\newblock Flow {Straight} and {Fast}: {Learning} to {Generate} and {Transfer} {Data} with {Rectified} {Flow}, 2022.
\newblock arXiv:2209.03003 [cs.LG].

\bibitem[Lu et~al.(2023)Lu, Sun, and Huang]{lu_jigsaw_2023}
Jiaxin Lu, Yifan Sun, and Qixing Huang.
\newblock Jigsaw: {Learning} to {Assemble} {Multiple} {Fractured} {Objects}, 2023.
\newblock arXiv:2305.17975 [cs.CV].

\bibitem[Paikin and Tal(2015)]{paikin_solving_2015}
Genady Paikin and Ayellet Tal.
\newblock Solving {Multiple} {Square} {Jigsaw} {Puzzles} {With} {Missing} {Pieces}.
\newblock pages 4832--4839, 2015.

\bibitem[Qin et~al.(2022)Qin, Yu, Wang, Guo, Peng, and Xu]{qin_geometric_2022}
Zheng Qin, Hao Yu, Changjian Wang, Yulan Guo, Yuxing Peng, and Kai Xu.
\newblock Geometric {Transformer} for {Fast} and {Robust} {Point} {Cloud} {Registration}, 2022.
\newblock arXiv:2202.06688 [cs.CV].

\bibitem[Rusu et~al.(2009)Rusu, Blodow, and Beetz]{rusu_fast_2009}
Radu~Bogdan Rusu, Nico Blodow, and Michael Beetz.
\newblock Fast {Point} {Feature} {Histograms} ({FPFH}) for {3D} registration.
\newblock In \emph{2009 {IEEE} {International} {Conference} on {Robotics} and {Automation}}, pages 3212--3217, 2009.

\bibitem[Scarpellini et~al.(2024)Scarpellini, Fiorini, Giuliari, Morerio, and Bue]{scarpellini_diffassemble_2024}
Gianluca Scarpellini, Stefano Fiorini, Francesco Giuliari, Pietro Morerio, and Alessio~Del Bue.
\newblock {DiffAssemble}: {A} {Unified} {Graph}-{Diffusion} {Model} for {2D} and {3D} {Reassembly}, 2024.
\newblock arXiv:2402.19302 [cs.CV].

\bibitem[Sellán et~al.(2022)Sellán, Chen, Wu, Garg, and Jacobson]{sellan_breaking_2022}
Silvia Sellán, Yun-Chun Chen, Ziyi Wu, Animesh Garg, and Alec Jacobson.
\newblock Breaking {Bad}: {A} {Dataset} for {Geometric} {Fracture} and {Reassembly}, 2022.
\newblock arXiv:2210.11463 [cs.CV].

\bibitem[Stojanov et~al.(2021)Stojanov, Thai, and Rehg]{stojanov_using_2021}
Stefan Stojanov, Anh Thai, and James~M. Rehg.
\newblock Using {Shape} to {Categorize}: {Low}-{Shot} {Learning} with an {Explicit} {Shape} {Bias}, 2021.
\newblock arXiv:2101.07296 [cs.CV].

\bibitem[Sun et~al.(2025)Sun, Zhu, Huang, Song, and Armeni]{sun_rectified_2025}
Tao Sun, Liyuan Zhu, Shengyu Huang, Shuran Song, and Iro Armeni.
\newblock Rectified {Point} {Flow}: {Generic} {Point} {Cloud} {Pose} {Estimation}, 2025.
\newblock arXiv:2506.05282 [cs.CV].

\bibitem[Tsesmelis et~al.(2024)Tsesmelis, Palmieri, Khoroshiltseva, Islam, Elkin, Shahar, Scarpellini, Fiorini, Ohayon, Alali, Aslan, Morerio, Vascon, Gravina, Napolitano, Scarpati, Zuchtriegel, Spühler, Fuchs, James, Ben-Shahar, Pelillo, and Bue]{tsesmelis_re-assembling_2024}
Theodore Tsesmelis, Luca Palmieri, Marina Khoroshiltseva, Adeela Islam, Gur Elkin, Ofir~Itzhak Shahar, Gianluca Scarpellini, Stefano Fiorini, Yaniv Ohayon, Nadav Alali, Sinem Aslan, Pietro Morerio, Sebastiano Vascon, Elena Gravina, Maria~Cristina Napolitano, Giuseppe Scarpati, Gabriel Zuchtriegel, Alexandra Spühler, Michel~E. Fuchs, Stuart James, Ohad Ben-Shahar, Marcello Pelillo, and Alessio~Del Bue.
\newblock Re-assembling the past: {The} {RePAIR} dataset and benchmark for real world {2D} and {3D} puzzle solving, 2024.
\newblock arXiv:2410.24010 [cs.CV].

\bibitem[Wang and Solomon(2019)]{wang_deep_2019}
Yue Wang and Justin~M. Solomon.
\newblock Deep {Closest} {Point}: {Learning} {Representations} for {Point} {Cloud} {Registration}, 2019.
\newblock arXiv:1905.03304 [cs.CV].

\bibitem[Wang et~al.(2025)Wang, Chen, and Furukawa]{wang_puzzlefusion_2025}
Zhengqing Wang, Jiacheng Chen, and Yasutaka Furukawa.
\newblock {PuzzleFusion}++: {Auto}-agglomerative {3D} {Fracture} {Assembly} by {Denoise} and {Verify}, 2025.
\newblock arXiv:2406.00259 [cs.CV].

\bibitem[Wu et~al.(2023{\natexlab{a}})Wu, Tie, Du, Zhao, and Dong]{wu_leveraging_2023}
Ruihai Wu, Chenrui Tie, Yushi Du, Yan Zhao, and Hao Dong.
\newblock Leveraging {SE}(3) {Equivariance} for {Learning} {3D} {Geometric} {Shape} {Assembly}, 2023{\natexlab{a}}.
\newblock arXiv:2309.06810 [cs.CV].

\bibitem[Wu et~al.(2023{\natexlab{b}})Wu, Zhang, Fu, Wang, Ren, Pan, Wu, Yang, Wang, Qian, Lin, and Liu]{wu_omniobject3d_2023}
Tong Wu, Jiarui Zhang, Xiao Fu, Yuxin Wang, Jiawei Ren, Liang Pan, Wayne Wu, Lei Yang, Jiaqi Wang, Chen Qian, Dahua Lin, and Ziwei Liu.
\newblock {OmniObject3D}: {Large}-{Vocabulary} {3D} {Object} {Dataset} for {Realistic} {Perception}, {Reconstruction} and {Generation}, 2023{\natexlab{b}}.

\bibitem[Yu et~al.(2025)Yu, Kwak, Jang, Jeong, Huang, Shin, and Xie]{yu_representation_2025}
Sihyun Yu, Sangkyung Kwak, Huiwon Jang, Jongheon Jeong, Jonathan Huang, Jinwoo Shin, and Saining Xie.
\newblock Representation {Alignment} for {Generation}: {Training} {Diffusion} {Transformers} {Is} {Easier} {Than} {You} {Think}, 2025.
\newblock arXiv:2410.06940 [cs.CV].

\bibitem[Yu et~al.(2024)Yu, Qin, Zheng, and Xu]{yu_learning_2024}
Zhiyuan Yu, Zheng Qin, Lintao Zheng, and Kai Xu.
\newblock Learning {Instance}-{Aware} {Correspondences} for {Robust} {Multi}-{Instance} {Point} {Cloud} {Registration} in {Cluttered} {Scenes}, 2024.
\newblock arXiv:2404.04557 [cs.CV].

\bibitem[Yuan et~al.(2022)Yuan, Li, Jin, Chen, and Wang]{yuan_pointclm_2022}
Mingzhi Yuan, Zhihao Li, Qiuye Jin, Xinrong Chen, and Manning Wang.
\newblock {PointCLM}: {A} {Contrastive} {Learning}-based {Framework} for {Multi}-instance {Point} {Cloud} {Registration}, 2022.
\newblock arXiv:2209.00219 [cs.CV].

\bibitem[Zhang et~al.(2026)Zhang, Fan, Chatterjee, Lohit, Egger, Marks, Cherian, and Gould]{zhang_assemblyworld_2026}
Jiahao Zhang, Yeying Fan, Moitreya Chatterjee, Suhas Lohit, Bernhard Egger, Tim~K. Marks, Anoop Cherian, and Stephen Gould.
\newblock {AssemblyWorld}: {Rethinking} {3D} {Assembly} with {General}-{Purpose} {Agents}, 2026.
\newblock arXiv:2609.40353 [cs.CV].

\bibitem[Zhao et~al.(2025)Zhao, Lai, Lin, Zhao, Liu, Yang, Feng, Yang, Zhang, Yang, Shi, Liu, Wu, Lian, Yang, Tang, He, Wang, Liu, Zuo, Chen, Lei, Weng, Xu, Zhu, Liu, Xu, Hu, Huang, Wang, Zhang, Chen, Dong, Jia, Cai, Yu, Tang, Zhang, Ye, He, Wu, Zhang, Tan, Xiao, Tao, Zhu, Xue, Liu, Zhao, Wu, Hu, Qin, Peng, Li, Chen, Zhang, Niu, Wang, Wang, Kuang, Fan, Zheng, Zhuang, He, Liu, Yang, Wang, Liu, Jiang, Huang, and Guo]{zhao_hunyuan3d_2025}
Zibo Zhao, Zeqiang Lai, Qingxiang Lin, Yunfei Zhao, Haolin Liu, Shuhui Yang, Yifei Feng, Mingxin Yang, Sheng Zhang, Xianghui Yang, Huiwen Shi, Sicong Liu, Junta Wu, Yihang Lian, Fan Yang, Ruining Tang, Zebin He, Xinzhou Wang, Jian Liu, Xuhui Zuo, Zhuo Chen, Biwen Lei, Haohan Weng, Jing Xu, Yiling Zhu, Xinhai Liu, Lixin Xu, Changrong Hu, Tianyu Huang, Lifu Wang, Jihong Zhang, Meng Chen, Liang Dong, Yiwen Jia, Yulin Cai, Jiaao Yu, Yixuan Tang, Hao Zhang, Zheng Ye, Peng He, Runzhou Wu, Chao Zhang, Yonghao Tan, Jie Xiao, Yangyu Tao, Jianchen Zhu, Jinbao Xue, Kai Liu, Chongqing Zhao, Xinming Wu, Zhichao Hu, Lei Qin, Jianbing Peng, Zhan Li, Minghui Chen, Xipeng Zhang, Lin Niu, Paige Wang, Yingkai Wang, Haozhao Kuang, Zhongyi Fan, Xu Zheng, Weihao Zhuang, YingPing He, Tian Liu, Yong Yang, Di Wang, Yuhong Liu, Jie Jiang, Jingwei Huang, and Chunchao Guo.
\newblock {Hunyuan3D} 2.0: {Scaling} {Diffusion} {Models} for {High} {Resolution} {Textured} {3D} {Assets} {Generation}, 2025.
\newblock arXiv:2501.12202 [cs.CV] version: 1.

\end{thebibliography}
}

\clearpage
\setcounter{page}{1}
\maketitlesupplementary
\renewcommand{\dblfloatpagefraction}{0.9}

\noindent\textbf{Supplementary overview.}
We first document benchmark construction, model implementation, and the
common evaluation and baseline protocols (Supp. Sec.~\ref{sup:repro}). We then
examine the design choices behind the fragment representation, the
grouping readout, \method{} (anchor-provided) and the anchor-free pose
convention (Supp. Sec.~\ref{sup:ablations}). Next, we provide additional
experimental comparisons, including the full main comparison, per-dataset results, results by number of objects,
transfer to Fractura, inference cost, a general-purpose agent
baseline, and additional qualitative results (Supp. Sec.~\ref{sup:extended}). Finally, we study the robustness to
eroded surfaces and incomplete or contaminated inputs, and catalog
the failure modes (Supp. Sec.~\ref{sup:robustness}).

\vspace{4pt}
\noindent\textbf{Contents.}
\begingroup
\small
\setlength{\parindent}{0pt}
\newcommand{\supptocsec}[2]{\par\vspace{3pt}\textbf{\ref{#1}\quad #2}\dotfill\textbf{\pageref{#1}}}
\newcommand{\supptocsub}[2]{\par\hspace*{1.5em}\ref{#1}\quad #2\dotfill\pageref{#1}}
\supptocsec{sup:repro}{Reproducibility and Evaluation Protocols}
\supptocsub{sec:supp_benchmark}{Benchmark Construction}
\supptocsub{sup:implementation}{Model and Inference Details}
\supptocsub{sup:protocol}{Evaluation Metrics and Alignment}
\supptocsub{sup:baselines}{Baseline Protocols and Implementations}
\supptocsec{sup:ablations}{Additional Analysis and Design Choices}
\supptocsub{sup:token_budget}{Fragment Encoder Token and Context Budget}
\supptocsub{sup:readout}{Grouping Readout}
\supptocsub{sup:anchored}{Effect of Anchor Supervision}
\supptocsub{sup:poses}{Resting Pose of the Output}
\supptocsec{sup:extended}{Additional Experimental Results}
\supptocsub{sup:full_table}{Full Main Comparison}
\supptocsub{sup:datasets}{Results Across Datasets}
\supptocsub{sup:counts}{Results by Number of Objects}
\supptocsub{sup:fractura_piles}{Multi-Object Transfer to Fractura}
\supptocsub{sup:cost}{Inference Cost}
\supptocsub{sup:agent}{Comparison with a General-Purpose Agent (GPT Astra)}
\supptocsub{sup:qualitative}{Additional Qualitative Results}
\supptocsec{sup:robustness}{Robustness and Failure Analysis}
\supptocsub{sup:erosion}{Eroded Fracture Surfaces}
\supptocsub{sup:missing}{Missing and Extraneous Fragments}
\supptocsub{sup:failures}{Failure Modes}
\par
\endgroup
\vspace{4pt}

\section{Reproducibility and Evaluation Protocols}
\label{sup:repro}

\subsection{Benchmark Construction}
\label{sec:supp_benchmark}

\begin{figure}[t]
\centering
\includegraphics[width=\linewidth]{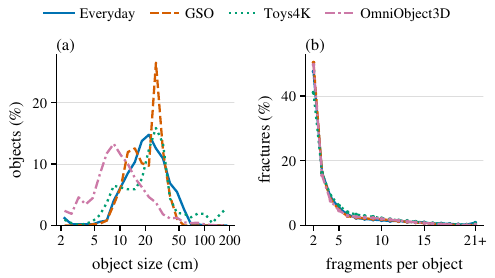}
\caption{\textbf{Object size and fragment count by source.} (a) Longest dimension of the base objects, on a logarithmic axis. (b) Number of fragments per fracture. All sources are fractured with the same pipeline and follow the same distribution.}
\label{fig:benchmark_distributions}
\end{figure}

\paragraph{Per-source statistics.}
Table~\ref{tab:benchmark_stats} summarizes the four dataset sources and
Fig.~\ref{fig:benchmark_distributions} shows the distributions of object
size and fragment count. The sources differ mainly in scale and in
solidity. OmniObject3D objects are the smallest (median 9\,cm against
21 to 24\,cm) and the most solid, with a wall thickness of 25\% of the
object's size against 5\% for the thin-walled vessels of Everyday.

\begin{table*}[t]
\centering
\footnotesize
\setlength{\tabcolsep}{6pt}
\caption{\textbf{Dataset statistics of \benchmark{} by source.} \emph{Objects} are the base objects, split into training and validation at the object level; every object is fractured many times, and a \emph{fracture} is one such set of fragments.
\emph{Size} is the longest dimension of the objects (median, 5th--95th percentile in parentheses).
The three geometry columns are measured on a sample of 300 validation fractures per source: \emph{Small fragments} is the share of fragments whose longest dimension is below 2\,cm, \emph{Fracture surface} is the share of the fragment surface that lies on a fracture, and \emph{Wall thickness} is the median distance through the object between opposite outer surfaces, in millimetres and, in parentheses, in percent of the object's size.}
\vspace{-5pt}
\resizebox{\ifdim\width>\textwidth\textwidth\else\width\fi}{!}{%
\begin{tabular}{@{}lccccccccc@{}}
\toprule
 & & & \multicolumn{3}{c}{\textbf{Fragments per fracture}} & & \multicolumn{3}{c}{\textbf{Geometry} {\scriptsize (300 validation fractures)}} \\
\cmidrule(lr){4-6}\cmidrule(l){8-10}
\textbf{Dataset} & \textbf{Objects} & \textbf{Fractures} & \textbf{Median} & \textbf{Mean} & \textbf{Max} & \textbf{Size} & \textbf{Small} & \textbf{Fracture} & \textbf{Wall} \\[-1pt]
 & {\scriptsize (train / val)} & & & & & {\scriptsize (cm)} & \textbf{fragments} {\scriptsize (\%)} & \textbf{surface} {\scriptsize (\%)} & \textbf{thickness} {\scriptsize (mm (\%))} \\
\midrule
Everyday & 404 / 90 & 43,545 & 3 & 4.4 & 49 & 21 (8--48) & 17 & 4.6 & 9 (5) \\
GSO & 808 / 188 & 82,842 & 2 & 4.0 & 32 & 22 (9--37) & 11 & 6.1 & 24 (12) \\
Toys4K & 1,354 / 359 & 135,447 & 3 & 4.7 & 84 & 24 (7--108) & 22 & 7.5 & 17 (8) \\
OmniObject3D & 4,402 / 1,100 & 407,246 & 2 & 4.2 & 44 & 9 (3--33) & 37 & 9.0 & 24 (25) \\
\midrule
\rowcolor{oursrow}
\textbf{Total} & 6,968 / 1,737 & 669,080 & 3 & 4.3 & 84 & 12 (3--44) & 29 & 8.2 & 21 (19) \\
\bottomrule
\end{tabular}}
\label{tab:benchmark_stats}
\end{table*}

\paragraph{Metric scale.}
Breaking Bad and Toys4K meshes have normalized coordinates. We assign
each base object a metric size drawn from a per-category truncated
normal prior (Table~\ref{tab:size_priors}), with the random draw seeded by object identity. Thus,
all fractures of a given object inherit the same size, and collection
composition is reproducible. GSO and OmniObject3D retain their
measured scales.

\begin{table*}[t]
\centering
\footnotesize
\setlength{\tabcolsep}{5pt}
\caption{\textbf{Per-category size priors.} Everyday and Toys4K meshes have no metric scale, so the longest dimension of every object is drawn once from a truncated normal distribution of its category, given here in centimetres.
\emph{Top:} the 20 Everyday categories with mean, standard deviation and truncation range.
\emph{Bottom:} the mean of the 101 Toys4K categories; for all of them the standard deviation is 15\% of the mean and the range is 0.6 to 1.5 times the mean, rounded to the millimetre.}
\vspace{-5pt}
\resizebox{\ifdim\width>\textwidth\textwidth\else\width\fi}{!}{%
\begin{tabular}{@{}lccc@{\hskip 24pt}lccc@{}}
\toprule
\textbf{Category} & \textbf{Mean} & \textbf{Std.} & \textbf{Range} & \textbf{Category} & \textbf{Mean} & \textbf{Std.} & \textbf{Range} \\
\midrule
\rowcolor{gray!12}
\multicolumn{8}{@{}c@{}}{\textit{Everyday}} \\
\midrule
Beer bottle & 24 & 3 & 18--32 & Plate & 25 & 4 & 16--34 \\
Bottle & 22 & 5 & 10--35 & Ring & 2.3 & 0.4 & 1.5--3.5 \\
Bowl & 18 & 4 & 10--30 & Spoon & 18 & 3.5 & 10--25 \\
Cookie & 7.5 & 1.5 & 4--12 & Statue & 25 & 10 & 8--60 \\
Cup & 12 & 2.5 & 7--18 & Teacup & 10 & 2 & 6--15 \\
Drink bottle & 23 & 4 & 14--33 & Teapot & 22 & 5 & 12--35 \\
Drinking utensil & 19 & 4 & 10--28 & Toy figure & 14 & 6 & 4--35 \\
Mirror & 45 & 15 & 18--90 & Vase & 30 & 12 & 10--75 \\
Mug & 11.5 & 2.5 & 7--17 & Wine bottle & 30 & 3.5 & 24--38 \\
Pill bottle & 9.5 & 2.5 & 5--16 & Wine glass & 20 & 3.5 & 12--28 \\
\bottomrule
\end{tabular}}

\vspace{6pt}
\resizebox{\ifdim\width>\textwidth\textwidth\else\width\fi}{!}{%
\begin{tabular}{@{}lc@{\hskip 14pt}lc@{\hskip 14pt}lc@{\hskip 14pt}lc@{\hskip 14pt}lc@{\hskip 14pt}lc@{}}
\toprule
\textbf{Category} & \textbf{Mean} & \textbf{Category} & \textbf{Mean} & \textbf{Category} & \textbf{Mean} & \textbf{Category} & \textbf{Mean} & \textbf{Category} & \textbf{Mean} & \textbf{Category} & \textbf{Mean} \\
\midrule
\rowcolor{gray!12}
\multicolumn{12}{@{}c@{}}{\textit{Toys4K}} \\
\midrule
Airplane & 35 & Chair & 90 & Elephant & 30 & Horse & 30 & Mushroom & 10 & Saw & 50 \\
Apple & 8 & Chess piece & 8 & Fan & 40 & Ice cream & 15 & Octopus & 25 & Screwdriver & 25 \\
Ball & 20 & Chicken & 18 & Fish & 20 & Key & 7 & Orange & 8 & Shark & 35 \\
Banana & 19 & Closet & 200 & Flower & 30 & Keyboard & 45 & Panda & 25 & Sheep & 22 \\
Bicycle & 30 & Coin & 2.5 & Fox & 22 & Knife & 30 & PC mouse & 11 & Shoe & 28 \\
Boat & 30 & Cookie & 8 & Fridge & 170 & Ladder & 180 & Pear & 10 & Snake & 40 \\
Bottle & 25 & Cow & 25 & Fries & 15 & Laptop & 35 & Pen & 14.5 & Sofa & 200 \\
Bowl & 18 & Crab & 15 & Frog & 12 & Light bulb & 11 & Pencil & 19 & Spade & 100 \\
Bread & 25 & Cup & 10 & Giraffe & 35 & Lion & 28 & Penguin & 20 & Submarine & 30 \\
Bunny & 25 & Cupcake & 7 & Glass & 15 & Lizard & 20 & Phone & 15 & Toaster & 30 \\
Bus & 30 & Deer, moose & 28 & Grapes & 15 & Marker & 14 & Piano & 40 & Tractor & 30 \\
Butterfly & 12 & Dinosaur & 30 & Guitar & 100 & Microwave & 50 & Pig & 22 & Train & 30 \\
Cake & 24 & Dog & 25 & Hamburger & 12 & Monitor & 60 & Pizza & 32 & Trashcan & 40 \\
Candy & 8 & Dolphin & 30 & Hammer & 30 & Monkey & 25 & Plate & 26 & TV & 100 \\
Car & 15 & Donut & 10 & Hat & 30 & Motorcycle & 25 & Radio & 30 & Violin & 60 \\
Cat & 25 & Dragon & 35 & Helicopter & 35 & Mouse & 10 & Robot & 25 & Whale & 40 \\
Battery cells & 5 & Drum & 25 & Helmet & 30 & Mug & 12 & Sandwich & 15 &  &  \\
\bottomrule
\end{tabular}}
\label{tab:size_priors}
\end{table*}

\paragraph{Collection composition.}
For each collection, objects are drawn from a shuffled pool until its
sampled target count is reached or the next object would exceed the
100-fragment limit. The realized object count can therefore be lower
than the sampled count. The fragments are independently centered and
randomly rotated before they are pooled. No object label, count, or
reference fragment is provided to \method{}.

\paragraph{Resting-pose construction.}
We construct the convex hull of each assembled object's surface
samples. The center of mass $\mathbf{c}$ is approximated by the
area-weighted centroid of uniform surface points. For a hull face
$f$, the contact polygon $P_f$ is the convex hull of all hull vertices
that lie within $0.5\%$ of the object's bounding-box diagonal of the
plane of $f$. Let $h_f$ be the height of $\mathbf{c}$ above this plane
and $d_f$ the distance from the projection of $\mathbf{c}$ onto the
plane to the nearest edge of $P_f$. The face is a support face if the
projection lies inside $P_f$, and its tipping angle is
\[
\theta_f = \arctan\left(d_f / h_f\right),
\]
the angle by which the object must be tilted about the nearest edge of
$P_f$ before its center of mass passes over that edge. Support faces
whose normals differ by less than $5^\circ$ are merged, and the
remaining ones are ranked by $\theta_f$ (Sec.~\ref{sec:flow}). We
discard candidate support faces corresponding to rounded bodies that
rest on a line rather than a facet.

\subsection{Model and Inference Details}
\label{sup:implementation}

\paragraph{Fragment surface sampling.}
For each fragment, we sample separate uniform and sharp-edge pools
at $60{,}000$ points per m$^2$ per pool, with a minimum of 1,024
and a maximum of 2,560 points in each pool. Samples include
positions, normals, and an indicator for sharp edges.

\paragraph{Query-aligned latents.}
The selected tokens serve as queries in the encoder's cross-attention
over the fragment's surface samples (the uniform and sharp-edge pools
above), and the result passes through the encoder's self-attention stack. We read the 64-dimensional posterior mean as the
feature $\mathbf{f}_{i,k}$ of each token.

\paragraph{Network architecture.}
3D points are mapped through Fourier features with ten
frequencies. The combined token embedding has width 512. The flow
backbone contains 12 transformer blocks with eight attention heads,
QK normalization, and variable-length flash attention. Both attention
sublayers use timestep-adaptive layer normalization. A three-layer
MLP predicts token velocities from the final features. The anchor indicator of the base
model is set to zero for every token, and so no token carries any anchor indicator. The structural heads read the
hidden token states after the fourth block.
The contact-region head is a two-layer MLP that predicts one logit per
token. The adjacency and same-object heads are separate. Each projects
hidden token states to 128 dimensions, mean-pools them per fragment,
and scores fragment pairs with a learned bilinear form, which is
symmetric for adjacency. Each structural head uses binary cross-entropy
with a positive-class weight given by the negative-to-positive target
ratio of the batch.

\paragraph{Contact-target radius.}
Let $A^{(m)}$ and $K^{(m)}$ denote the total fragment surface area and
token count of ground-truth object $m$. Tiling the surface by $K^{(m)}$
regular hexagonal cells of area $A^{(m)}/K^{(m)}$, we set the contact
radius to the mean circumradius of a cell,
\begin{equation}
r = \frac{1}{M}\sum_{m=1}^{M}
\sqrt{\frac{2A^{(m)}}{3\sqrt{3}\,K^{(m)}}},
\label{eq:radius}
\end{equation}
the smallest radius at which every surface point lies within $r$ of a
token center. It equals $1/\sqrt{3}$ of the nearest-neighbor token
spacing $\sqrt{2A^{(m)}/(\sqrt{3}K^{(m)})}$. Object membership is used
to construct this supervised training target.

\paragraph{Floor node.}
We add one additional node to the adjacency head. The floor is represented as a learned
128-dimensional vector that is appended to the pooled fragment
features and scored against every fragment by the same bilinear form.
A fragment is labeled adjacent to the floor when its lowest token lies
within $r$ (Eq.~\ref{eq:radius}) of the lowest token of its object in
the target resting pose.
Since the same-object head is the only head read at inference, the
floor node is a training signal and plays no role at inference.

\paragraph{Structural labels with ambiguous resting poses.}
Contact and adjacency targets are intrinsic to the assembled object
and do not depend on which resting pose Eq.~\eqref{eq:pose_target}
selects.
Floor-contact labels refer to the most stable support face, even if
the pose-aware objective selects a near-tied alternative in
Eq.~\eqref{eq:pose_target}. Both faces are accepted under the
resting-pose criterion, but the contact-label definition stays fixed.
During training, the selected target was a tied alternative rather
than the most stable face for 10\% of all objects. Because the sampled
target $\mathbf{x}_0$ is itself a member of $\mathcal{Y}_m$, the
pose-aware loss of Eq.~\eqref{eq:flow} never exceeds the plain flow
loss against $\mathbf{x}_0$.

\paragraph{Training.}
We optimize with AdamW at a constant learning rate of
$2.5\times10^{-4}$, $\beta=(0.95,0.999)$, weight decay $10^{-6}$,
$\epsilon=10^{-8}$, FP16 mixed precision, and gradient clipping at
0.5.
Collections of one to ten objects are composed online
(Sec.~\ref{sec:benchmark}), and batches are packed by token count to
$10^5$ tokens per GPU rather than by a fixed number of collections.
Training runs for 276 epochs ($3.7\times10^{5}$ steps). This takes 96 hours on four H200 GPUs. The model is trained from scratch, and the frozen ShapeVAE encoder is its only pretrained component. Every table reports the final checkpoint of this run (epoch 275).
The source noise is $\mathbf{x}_1\sim\mathcal{N}(\mathbf{0},\sigma^2\mathbf{I})$ with $\sigma=0.5$ in normalized coordinates.
Following RPF~\cite{sun_rectified_2025}, we draw one timestep per
collection from the U-shaped distribution
\[
t=\frac{1}{2}\left(1+
\frac{\operatorname{asinh}(u\sinh a)}{a}\right),\qquad
u\sim\mathcal{U}(-1,1),\quad a=4,
\]
and clamp the result to $[0.01,1]$.

\paragraph{Inference.}
Starting from the same noise, 50 Euler steps integrate the learned velocity,
$\mathbf{x}_{t-\Delta t}=\mathbf{x}_t-\Delta t\,
\mathbf{v}_{\theta}(\mathbf{x}_t,t,\mathcal{C})$. For each fragment,
the rigid transform is fitted to its transported query tokens by
Procrustes alignment:
\[
(\hat{\mathbf{R}}_i,\hat{\mathbf{t}}_i)
=\mathop{\arg\min}_{\mathbf{R}\in\mathrm{SO}(3),\,\mathbf{t}}
\left\|\mathbf{X}_i\mathbf{R}^{\top}+\mathbf{t}
-\hat{\mathbf{x}}_{0,i}\right\|_F^2.
\]

\subsection{Evaluation Metrics and Alignment}
\label{sup:protocol}

\paragraph{Representation-independent scoring.}
The methods that we compare transport different representations. \method{} uses a
variable number of latent tokens per fragment, RPF and TORA transport
5,000 points per object, and CMNet registers about 5,000 points spread
over the collection (at least 256 per fragment).  To
prevent this sampling difference from influencing the metrics, we
first reduce each prediction to one rigid transform per fragment.
We then apply the predicted and ground-truth transforms to the same
seeded sample of up to 5,000 surface points per object, allocated across
fragments in proportion to surface area with a minimum of 20 per
fragment and at most the 1,024 to 2,560 points stored for it.

\paragraph{Gauge alignment.}
Metrics are computed separately per object after normalizing its
longest dimension to one. An anchor-free prediction has an arbitrary
global rigid pose, therefore we follow RPF's anchor-free evaluation and remove
this gauge by mapping the largest fragment (by surface area) onto
its ground-truth pose. All other fragments retain their predicted
relative poses. Baselines with one provided anchor per object have a
supplied reference pose and do not require this alignment. The
single-stage baselines hold only one anchor of the collection, so
each of their objects is aligned on its own anchor in the same way.
Since the alignment removes the global pose of each object, the
difference in target conventions has no effect on the scores.
Specifically, the baselines operate on objects in their canonical pose
(Supp. Sec.~\ref{sup:baselines}), whereas our model uses the
resting-pose convention of its training (Sec.~\ref{sec:flow}).

\paragraph{Copy-aware matching.}
A collection can contain several objects with the same base mesh, and
fragments of such copies can be interchangeable. All assembly metrics
therefore allow a placed fragment to fill the slot of any ground-truth
fragment of an object with the same base mesh, and never of a different
mesh. The assignment is the Hungarian matching that minimizes the
Chamfer distance within each group of copies. Every fragment is scored
in the normalized frame of the object whose slot it fills, and the
reference fragments keep their own slots. For an object whose base mesh
occurs once in the collection, the metrics are unchanged. The effect is
small: it changes no PA entry of Table~\ref{tab:multiobj} by more than
0.1 points (\method{}: 88.23\% without it, 88.24\% with it).

\paragraph{Additional details.}
PA, CD, and RE follow the definitions in Sec.~\ref{sec:evaluation_protocol}.
RE is computed using RPF's \texttt{compute\_transform\_errors} with symmetry-aware ICP~\cite{besl_method_1992}.
The supplement tables report the median CD over objects, because the error distribution is heavy-tailed.

\paragraph{Object recovery matching.}
JPA and ORQ (Sec.~\ref{sec:evaluation_protocol}) match a predicted group to a ground-truth object when the intersection over union of their fragment sets exceeds $0.5$, which makes the matching unique.
A predicted group matches an object only if it contains most of the object's fragments and few fragments of other objects.
A group that merges two objects of comparable fragment counts is therefore matched to neither, and both count as missed.
In a merge dominated by one object, the group is matched to that object only, and the absorbed object counts as missed.
Matched pairs are true positives, unmatched predicted groups are false positives, and unmatched objects are false negatives.
When a method outputs exactly $M$ groups, ORQ equals JPA.

\subsection{Baseline Protocols and Implementations}
\label{sup:baselines}
\label{sec:baseline_details}

\paragraph{Anchor-provided input protocol.}
\method{} (anchor-provided) receives the same fragments as
anchor-free \method{}, but also the object count and one fragment per object at a
known pose providing a comparison against anchor-free MOCA and against the two-stage baselines on ground truth grouping. Objects are shown in their dataset's canonical pose and
placed on the floor by Poisson-disc sampling with at least $0.2$\,m
between object centers. The anchor is the largest fragment whose
lowest point lies within 2\% of the complete object's height above
the floor, and is held at its true transform. All other fragments
are centered and randomly rotated.

\paragraph{Baseline inputs.}
All methods are evaluated in one pipeline on the same processed fragments, RPF and TORA with
their released checkpoints. Both receive 5,000 points per object, sampled on the fragment
meshes in proportion to surface area with a minimum of 20 points per fragment, as in their
released data loaders.

\paragraph{Single-stage RPF and TORA.}
The released anchor-provided checkpoints of RPF and TORA receive all
fragments of a collection in one call. The largest fragment of the
collection is the provided anchor, every other fragment is centered and
randomly rotated, and the collection is normalized as a single object,
as both models expect. After sampling, each object is aligned on its
own anchor for scoring (Supp. Sec.~\ref{sup:protocol}). Both models
accept at most 64 fragments, so these methods are evaluated on the 997 of the 1,000
six-object collections that fit this limit.

\paragraph{FPFH and downstream assembly.}
We compute 33-bin Fast Point Feature Histograms (FPFH)
\cite{rusu_fast_2009} on the surface samples and their mesh normals,
with a feature-search radius of $0.15$ in units of the collection's mean
object radius. Descriptors are
averaged per fragment, and each non-anchor fragment is assigned to
the anchor with the nearest mean descriptor in Euclidean distance.
TORA assembles each predicted group independently with its anchor
provided.

\paragraph{CMNet.}
CMNet~\cite{lee_combinative_2025} receives about 5,000 points spread
over the collection in proportion to surface area, with at least 256 points
per fragment. We register every ordered pair of fragments, retain the
most confident partner of each, and solve the resulting pose graph
with one provided anchor held fixed. Each predicted object is subsequently
aligned on its own anchor for evaluation, as for the other
single-stage methods. A collection of $P$ fragments requires $P(P-1)$
registration-network forward passes, so we evaluate it only on the
first ten collections of the main comparison
(Table~\ref{tab:multiobj_full}; 60 objects; the anchors alone score
33.0\% PA on these ten).

\paragraph{3DPGS training and grouping.}
3DPGS~\cite{cheng_3dpgs_2025} embeds each fragment from 1,000
points using PointNet. Three fully connected EdgeConv layers
exchange information across the collection. Unit-normalized
embeddings yield pairwise affinities via dot products, trained with
mean squared error against $\pm1$ same-object labels. We evaluate
the released model (trained on two- to three-object Breaking Bad
artifact collections) and a variant initialized from those weights
and retrained on Everyday collections of two to ten objects. Inputs
follow the authors' normalization by the collection's mean object
extent.

The original 3DPGS readout takes connected components of
thresholded affinities, without an object count. Our anchor-provided
comparison instead gives the baselines $M$ and an anchor per object.
We therefore use $M$-way spectral clustering on 3DPGS affinities.
Clusters with one anchor retain that assignment, and fragments in other
clusters are assigned to the anchor of highest affinity while the
anchors remain separated. On the collections of
Table~\ref{tab:multiobj}, the original readout alone reaches $0.30$ ARI
and $39.9\%$ PA, against $0.32$ and $50.4\%$ with this adaptation.

\paragraph{Two-stage methods without a provided anchor.}
The methods Ours $\rightarrow$ TORA, Ours $\rightarrow$ RPF-AF and GT
$\rightarrow$ RPF-AF receive a grouping, either that of our readout
(Supp. Sec.~\ref{sup:readout}) or the ground truth, and no fragment
pose. Each group is assembled on its own. Since both models expect an
anchor input, the largest fragment of the group is marked as the anchor,
but it is centered and randomly rotated like every other fragment and is
not held fixed during sampling. For RPF we use its anchor-free
checkpoint (RPF-AF). TORA has only an anchor-provided checkpoint, which
we run without holding the anchor. A group with a single fragment keeps
its input pose. The output is scored after the largest-fragment
alignment of Supp. Sec.~\ref{sup:protocol}. Ours $\rightarrow$ Ours and
GT $\rightarrow$ Ours run \method{} on each group separately, with no
fragment marked.

\paragraph{RPF's anchor-free evaluation protocol.}
RPF's anchor-free checkpoint (RPF-AF) is evaluated by its authors with the
anchor supplied centered but in its true orientation, and with the
predicted anchor aligned onto its ground-truth pose by ICP after
sampling. Under this protocol, RPF-AF places 88.6\% of fragments on the
1,000 single Everyday objects of Table~\ref{tab:singleobj} (mean CD
$2.84\times10^{-3}$, RE $18.9^\circ$). This is 2.7 points below its
anchor-provided checkpoint (91.3\%) and 1.8 points below \method{}
(90.4\%), which receives no anchor orientation. In the RPF-AF methods
of Table~\ref{tab:multiobj}, we instead rotate every fragment randomly
and apply the alignment of Supp. Sec.~\ref{sup:protocol}.

\paragraph{Other comparisons.}
SARe provides a checkpoint but no released inference code, and its
reported results use a different, non-volume-constrained Breaking Bad
variant with retrained baselines.

\section{Additional Analysis and Design Choices}
\label{sup:ablations}

\subsection{Fragment Encoder Token and Context Budget}
\label{sup:token_budget}

\paragraph{Question and protocol.}
The per-fragment token range is intended to preserve the geometric
information needed for assembly at a token count that does not depend on
the unknown collection grouping. We determine the necessary token count
by varying the number $K$ of ShapeVAE tokens needed to reconstruct a fragment. For each
fragment, we normalize to the VAE bounding-box convention and sample
20 context points per token, half of them uniform surface samples and half sharp-edge samples. After encoding through the query-injected
path, we decode with the frozen VAE, extract a mesh at marching-cubes
resolution 192, and compare with 50,000 independent ground-truth
surface samples. Every fragment is measured twice at every $K$, with
different random draws of the context points and of the token positions,
and we report the average of the two measurements.

We use 120 validation fragments from the \benchmark{} (48 from Everyday
and 24 each from GSO, Toys4K and OmniObject3D), spanning 75 base
objects, 48 categories, and extents of 2--621\,mm. We report
two-sided F-scores at 2\% and 1\% of fragment extent. Two-sided scoring penalizes both
missing and hallucinated reconstructed geometry.

\begin{table}[t]
\centering
\footnotesize
\setlength{\tabcolsep}{3pt}
\caption{\textbf{Reconstruction of fracture fragments from $K$ query-aligned latents of
the frozen ShapeVAE.} Two-sided F-scores at 2\% and 1\% of the fragment extent over
120 validation fragments. Bold marks the best result in each column.}
\vspace{-5pt}
\resizebox{\ifdim\width>\linewidth\linewidth\else\width\fi}{!}{%
\begin{tabular}{@{}rccccc@{}}
\toprule
 & \multicolumn{3}{c}{\textbf{F@2\% extent}$\,\uparrow$} & \textbf{F@1\%}$\,\uparrow$ & \textbf{Fragments with} \\[-1pt]
\textbf{$K$} & {\scriptsize (median)} & {\scriptsize (10th pct.)} & {\scriptsize (min)} & {\scriptsize (median)} & {\scriptsize (F@2\% $\ge 0.95$)} \\
\midrule
 64 & 0.58 & 0.45 & 0.35 & 0.45 & 3/120 \\
128 & 0.88 & 0.74 & 0.55 & 0.84 & 46/120 \\
192 & 0.99 & 0.89 & 0.78 & 0.98 & 98/120 \\
256 & \textbf{1.00} & 0.99 & 0.71 & 0.99 & 113/120 \\
384 & \textbf{1.00} & \textbf{1.00} & 0.77 & \textbf{1.00} & \textbf{119/120} \\
512 & \textbf{1.00} & \textbf{1.00} & \textbf{0.95} & \textbf{1.00} & \textbf{119/120} \\
\bottomrule
\end{tabular}}
\label{tab:supp_budget}
\end{table}

\paragraph{Reconstruction fidelity.}
At $K=64$, the median F-score at 2\% of extent is 0.58. It rises
to 0.99 at $K=192$ and saturates near 1.00 thereafter. Of the
120 fragments, 113 are at or above 0.95 at $K=256$ (Table~\ref{tab:supp_budget}),
and 117 reach 0.95 at some $K\leq256$: 3 at 64, 43 at 128, 58 at 192
and 13 at 256; the remaining 3 need 384. The two counts differ because
reconstruction quality is not monotonic in $K$ for every fragment: twelve
fragments pass at one $K$ and fall below 0.95 at the next. The median
budget at which the threshold is first reached is 192 for the smallest
and the middle size tercile and 128 for the largest, so small fragments
cannot simply be assigned proportionally fewer tokens.

\paragraph{Budget selection and context density.}
These measurements motivate clamping the per-fragment budget to
$[192,512]$ tokens. Within those bounds, the budget follows the
fragment's surface area at $10{,}000$ tokens/m$^2$, rounded to multiples
of eight. On Breaking Bad Everyday, 71\% of fragments receive the
minimum and 16\% the maximum. The token budget is paired with an area-dependent context budget of $60{,}000$ points/m$^2$ for each of the uniform and sharp-edge sampling pools, clamped to $[1{,}024,2{,}560]$ points per pool.

\subsection{Grouping Readout}
\label{sup:readout}

The same-object head produces a probability for each fragment pair,
but converting those probabilities into a grouping is a separate
design choice. Connected components after thresholding at 0.5 can
merge two objects through a single false-positive edge. This becomes
increasingly problematic as the number of cross-object pairs grows
quadratically with collection size.

\paragraph{Readout procedure.}
Average-linkage agglomerative clustering starts from singletons and
repeatedly merges the two groups with the highest mean inter-group
affinity until no pair of groups exceeds the cut $\tau$. The remaining
groups define the predicted grouping, and their number gives $\hat M$.
When the object count is available, the same affinities can instead be
clustered $M$-way by spectral clustering.

\paragraph{Comparison.}
Table~\ref{tab:readout} separates the two choices, the clustering
rule and its threshold, on the same grouping probabilities.
Raising the connected-components threshold from 0.5 to 0.7 improves
six-object ARI only from 0.842 to 0.861, whereas average linkage
reaches 0.918 at 0.5 and 0.919 at 0.7. Under average linkage, a pair of groups
merges only when their mean inter-group affinity exceeds the cut,
so a single false-positive edge cannot fuse two objects. The cut
matters only for the count error on large collections, where 0.7 halves
the miss of 0.5 at 30 and 80 objects. On six-object Everyday
collections, mean count error drops from 0.54 to 0.20 and at 30 objects,
ARI improves from 0.150 to 0.657.

\begin{figure*}[t]\centering
\begin{panelgrid}{@{}c@{\hskip 2\pgap}c@{\hskip\pgap}c@{}}
\ptitle{Same-object probabilities} & \ptitle{Ours (average linkage, cut 0.7)} & \ptitle{Ground truth} \\[1pt]
\raisebox{-0.5\height}{\includegraphics[width=0.270\textwidth]{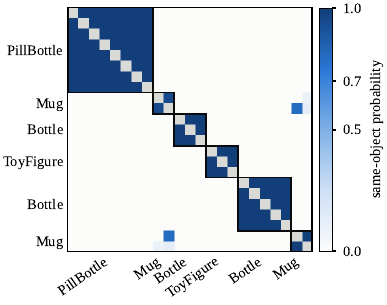}} & \raisebox{-0.5\height}{\includegraphics[width=0.249\textwidth]{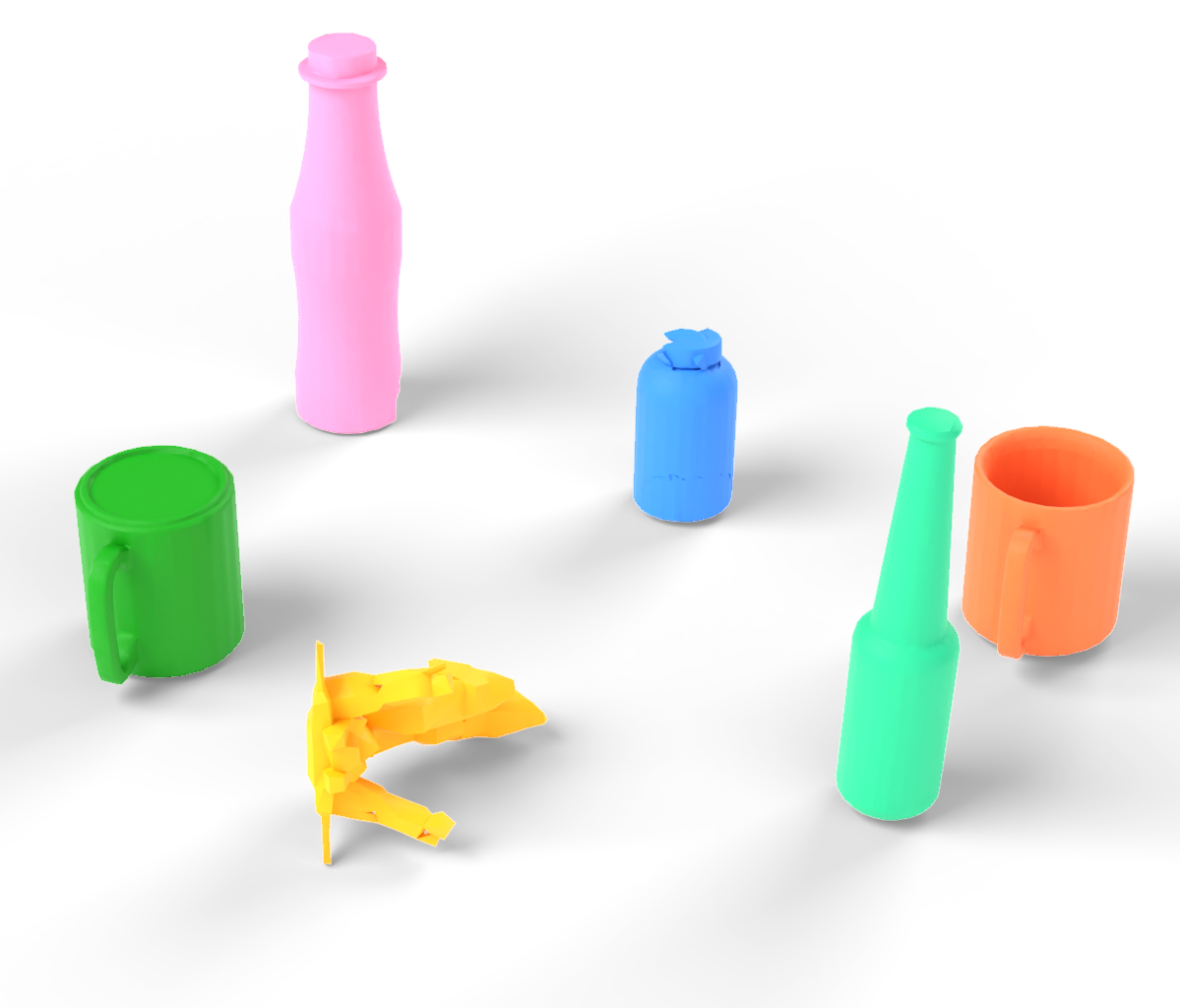}} & \raisebox{-0.5\height}{\includegraphics[width=0.249\textwidth]{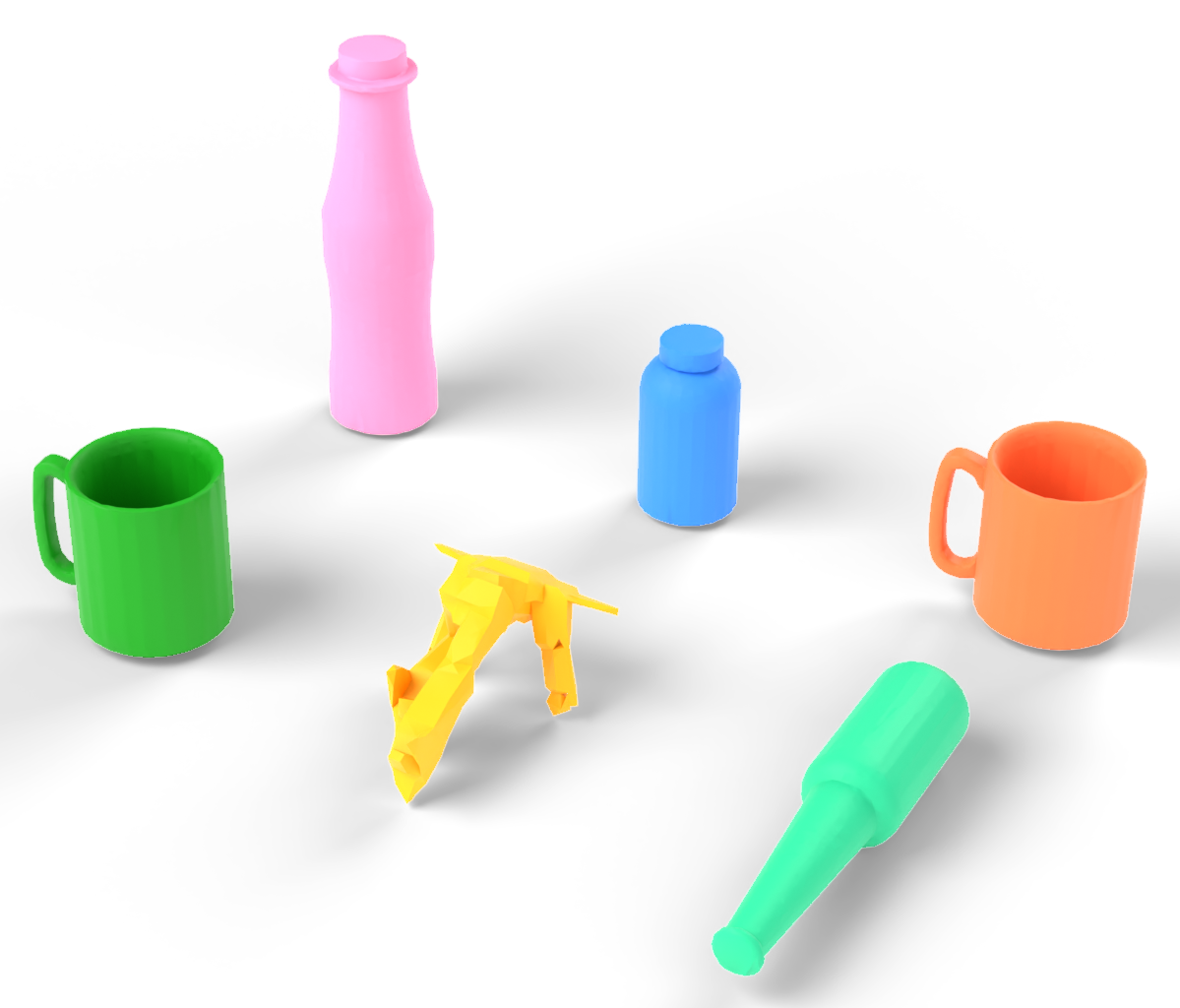}} \\
\end{panelgrid}
\caption{\textbf{Grouping readout on a six-object Everyday collection with 23 fragments.} \emph{Left:} symmetrized same-object probabilities with ground-truth blocks outlined. Within-object probabilities are at least $0.95$ (median $1.0$) and all cross-object probabilities are below $0.13$ except one edge of $0.80$ between fragments of the two mugs, two fractures of the same base mesh. Connected components at $0.5$ follow that edge and merge the mugs (five groups, ARI $0.95$) while average linkage cut at $0.7$ compares the mean affinity of the two blocks ($0.26$) and keeps them apart (six groups, ARI $1.00$). \emph{Middle and right:} our output and the ground truth, colored by group. The lying bottle rests on a face that ties with its target as most stable and is accepted. The toy figure rests on a less stable face (tipping angle $16^\circ$ against $29^\circ$), which is not among the accepted ones. The per-object alignment removes both differences, so the assembly metrics are unaffected.}
\label{fig:readout_example}
\end{figure*}

Figure~\ref{fig:readout_example} shows the mechanism on one collection:
a single false edge of $0.80$ between fragments of two mugs, which
are two fractures of the same base mesh, is enough for connected
components to merge them, whereas the mean affinity of the two blocks
is $0.26$ and average linkage keeps them apart.

We use average linkage at 0.7 for the count-free headline grouping
readout, as supported by Table~\ref{tab:readout}.

\begin{table*}[!t]
\centering
\footnotesize
\setlength{\tabcolsep}{5pt}
\caption{\textbf{Readout of the same grouping probabilities.} Connected
components of the thresholded affinity graph against average-linkage
agglomerative clustering, each at two cuts. \emph{Count err.}\ is the mean
absolute error of the predicted object count. With the object count
given, $M$-way spectral clustering scores 0.913 ARI on the six-object
set, below the count-free average-linkage readout. Bold marks the best ARI and the lowest count error per method.}
\vspace{-5pt}
\resizebox{\ifdim\width>\textwidth\textwidth\else\width\fi}{!}{%
\begin{tabular}{@{}lcccccccc@{}}
\toprule
& \multicolumn{4}{c}{\textbf{Connected components}} & \multicolumn{4}{c}{\textbf{Average linkage}} \\
\cmidrule(lr){2-5}\cmidrule(l){6-9}
& \multicolumn{2}{c}{\textbf{Cut 0.5}} & \multicolumn{2}{c}{\textbf{Cut 0.7}} & \multicolumn{2}{c}{\textbf{Cut 0.5}} & \multicolumn{2}{c}{\textbf{Cut 0.7}} \\
\textbf{Collections} & \textbf{ARI}$\,\uparrow$ & \textbf{Count err.}$\,\downarrow$ & \textbf{ARI}$\,\uparrow$ & \textbf{Count err.}$\,\downarrow$ & \textbf{ARI}$\,\uparrow$ & \textbf{Count err.}$\,\downarrow$ & \textbf{ARI}$\,\uparrow$ & \textbf{Count err.}$\,\downarrow$ \\
\midrule
Everyday, 6 objects, 1,000 & 0.842 & 0.54 & 0.861 & 0.45 & 0.918 & \textbf{0.15} & \textbf{0.919} & 0.20 \\
Everyday, 10 objects, 750  & 0.723 & 1.60 & 0.759 & 1.31 & 0.861 & \textbf{0.43} & \textbf{0.864} & 0.49 \\
Everyday, 30 objects, 100  & 0.150 & 19.2 & 0.211 & 16.8 & 0.627 & 4.38 & \textbf{0.657} & \textbf{1.84} \\
Everyday, 80 objects, 50    & 0.001 & 76.3 & 0.002 & 74.2 & 0.329 & 31.4 & \textbf{0.365} & \textbf{16.2} \\
Fractura, 10 objects, 12 ($\times$8 seeds) & 0.09  & 7.5  & 0.12  & 6.9  & \textbf{0.36} & 2.7 & 0.35 & \textbf{1.7} \\
\bottomrule
\end{tabular}}
\label{tab:readout}
\end{table*}

\subsection{Effect of Anchor Supervision}
\label{sup:anchored}

We ask whether the gap to anchor-provided assembly is caused by the reduced token
representation or by the missing reference pose. We train the same
architecture with the anchor-provided input of the baselines: one fragment
per object is held at its ground-truth pose, and the remaining fragments
are independently centered and rotated. The object count is then
implicit in the provided anchors. We report the checkpoint of this run
closest in optimizer steps to the anchor-free model (432k against 371k steps).

\paragraph{Results.}
On single Everyday objects, \method{} (anchor-provided) places 93.3\% of
fragments correctly, compared with 95.0\% for anchor-provided TORA and
90.4\% for anchor-free \method{}. On six-object collections, it
reaches 91.1\% PA, versus 94.7\% for TORA given ground-truth groups
and anchors and 88.2\% for \method{} given neither. Since \method{} (anchor-provided) transports the same approximately 1,130 tokens
per object, the result suggests that token compression is not the
primary source of the three-point accuracy difference. The
remaining gap reflects the harder task of predicting poses without
provided anchors and object membership.

\begin{table}[t]
\newcommand{\blocktitle}[1]{\multicolumn{6}{@{}c@{}}{{\textit{#1}}}}
\centering
\footnotesize
\setlength{\tabcolsep}{7pt}
\caption{\textbf{\method{} (anchor-provided).} The architecture of \method{} trained with provided anchors,
evaluated on the single-object and six-object sets of the main paper.
\emph{Provided anchor} as in Tables~\ref{tab:multiobj} and~\ref{tab:singleobj}.
CD is the median over objects. Bold marks the best result in each block without oracle clustering.}
\vspace{-5pt}
\resizebox{\ifdim\width>\linewidth\linewidth\else\width\fi}{!}{%
\begin{tabular}{@{}lccccc@{}}
\toprule
\textbf{Method} & \textbf{Provided} & \textbf{ARI}$\,\uparrow$ & \textbf{PA}$\,\uparrow$ & \textbf{CD}$\,\downarrow$ & \textbf{RE}$\,\downarrow$ \\[-1pt]
 & \textbf{anchor} & & {\scriptsize (\%)} & {\scriptsize ($\times10^{-3}$)} & {\scriptsize (deg.)} \\
\midrule
\rowcolor{gray!12}
\blocktitle{Everyday, 1,000 objects} \\
\midrule
TORA & Yes & -- & \textbf{95.0} & \textbf{0.002} & \textbf{9.3} \\
\rowcolor{oursrow}
\method{} (anchor-provided) & Yes & -- & 93.3 & 0.023 & 13.7 \\
\rowcolor{oursstrong}
\textbf{MOCA} (\textit{ours}) & -- & -- & 90.4 & 0.029 & 17.9 \\
\midrule
\rowcolor{gray!12}
\blocktitle{Everyday, six objects per collection, 1,000 collections} \\
\midrule
GT $\rightarrow$ TORA & Per obj. & 1.00 & 94.7 & $<$0.01 & 9.6 \\
\rowcolor{oursrow}
\method{} (anchor-provided) & Per obj. & \textbf{0.97} & \textbf{91.1} & \textbf{0.04} & \textbf{15.1} \\
\rowcolor{oursstrong}
\textbf{MOCA} (\textit{ours}) & -- & 0.92 & 88.2 & \textbf{0.04} & 19.3 \\
\bottomrule
\end{tabular}}
\label{tab:anchored_supp}
\end{table}

\subsection{Resting Pose of the Output}
\label{sup:poses}

\begin{figure*}[tp]\centering
\ptitle{(a) Dataset poses}\\[1pt]
\includegraphics[width=0.794\textwidth]{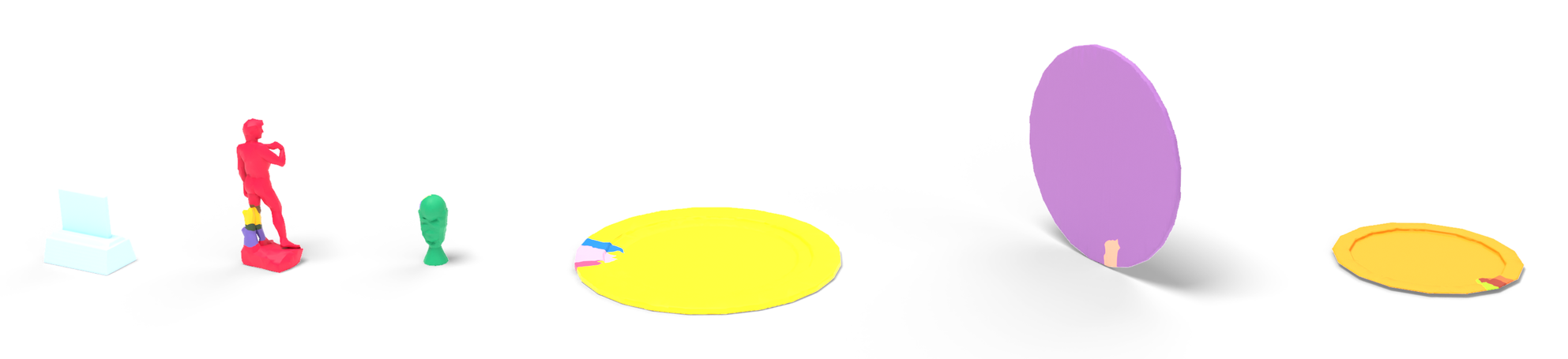}\\[2\pgap]
\ptitle{(b) Most stable resting poses, the targets of \method{}}\\[1pt]
\includegraphics[width=0.800\textwidth]{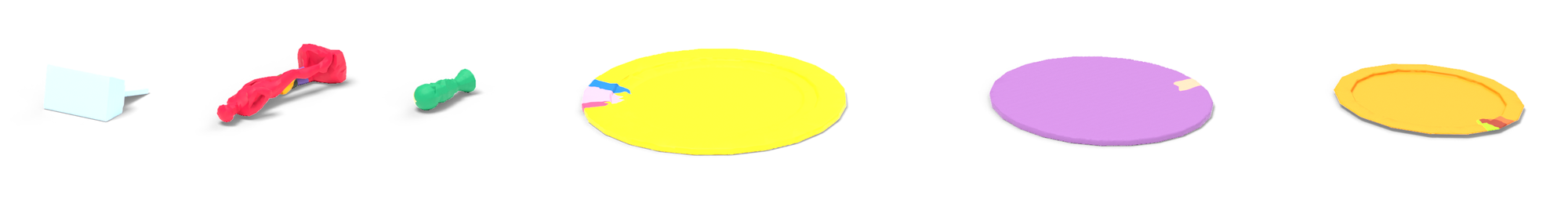}\\[2\pgap]
\begin{panelgrid}{@{}c@{\hskip 3\pgap}c@{}}
\ptitle{(c) Output of \method{}} & \ptitle{(d) The same output, moved apart for display} \\[1pt]
\raisebox{-0.5\height}{\includegraphics[width=0.146\textwidth]{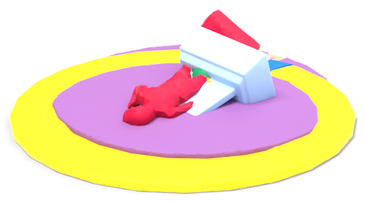}} & \raisebox{-0.5\height}{\includegraphics[width=0.799\textwidth]{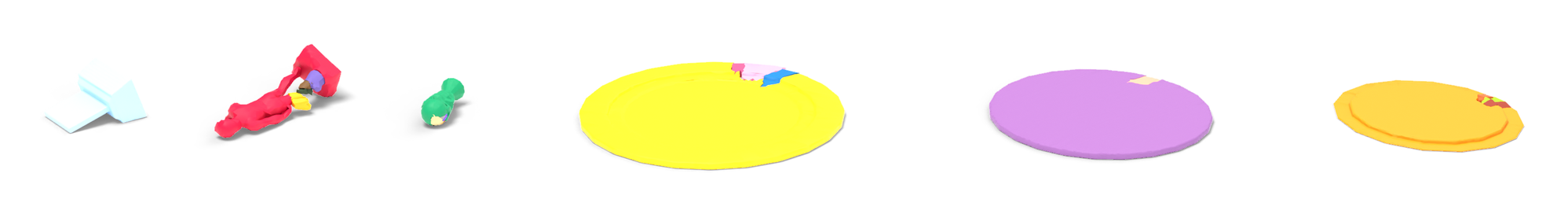}} \\
\end{panelgrid}
\caption{\textbf{Resting-pose targets and display layout on one six-object collection.} (a) The six objects in the poses stored in the source dataset, as the anchor-provided baselines receive them. (b) The same objects in their most stable resting poses (Sec.~\ref{sec:flow}), which are the targets of \method{}: the standing figures lie down and the upright mirror lies flat. (c) The output of \method{} as produced: every object is assembled on the same spot of the floor, so the objects overlap. (d) For display only, the fragments are moved apart using the grouping predicted by the same-object head (Sec.~\ref{sec:heads}): every predicted group is translated as a whole to its own place on the floor, and the poses within a group are unchanged. The statue comes to rest on another face than its target, a stable face (tipping angle $13^\circ$ against $20^\circ$) that is not among the accepted ones; the scoring alignment removes this difference. All four panels share one camera and one scale, and each fragment keeps its color.}
\label{fig:explain}
\end{figure*}

The scoring alignment (Supp. Sec.~\ref{sup:protocol}) makes the
assembly metrics independent of where an object is placed. We therefore
report the placement separately. On the six-object Everyday collections
of Table~\ref{tab:multiobj}, the model places every object on the
floor by itself: 83\% of the objects rest on an accepted stable face
(Sec.~\ref{sec:flow}), with a mean floor gap of 1.9\,cm.
Figure~\ref{fig:explain} illustrates the convention on one collection.

\section{Additional Experimental Results}
\label{sup:extended}

\subsection{Full Main Comparison}
\label{sup:full_table}

Table~\ref{tab:multiobj_full} is the full version of
Table~\ref{tab:multiobj}. It adds the object recovery quality (ORQ),
which is within one point of JPA per method, and two baselines that
the main paper omits: the released 3DPGS checkpoint, which the retrained
one supersedes, and CMNet as a single-stage baseline, which is
evaluated on the first ten collections only
(Supp. Sec.~\ref{sup:baselines}).

\paragraph{Seed variance.}
\label{sup:seeds}
Table~\ref{tab:multiobj} evaluates its 1,000 collections with a fixed seed.
To check that the ranking does not depend on this draw, we repeated the
evaluation of the same 1,000 collections with two further seeds, for every
row except CMNet and GT $\rightarrow$ RPF-AF. A seed redraws the random
orientation of every input fragment and the sampling noise. The objects of
each collection stay the same, so this measures the variance of the
evaluation and not of the choice of collections. Over the three seeds, the
sample standard deviation is at most 0.3 points for every PA and JPA entry
and at most 0.003 for every ARI entry, and the ordering of the methods by PA,
ARI, and JPA is identical on every seed. The only visible seed sensitivity
is in the median CD of the two-stage baselines whose groupings fail, which
moves by up to $1.2\times10^{-3}$ because it is dominated by misplaced
fragments.

\begin{table*}[tp]
\newcommand{\blocktitle}[1]{\multicolumn{9}{@{}c@{}}{{\textit{#1}}}}
\centering
\footnotesize
\setlength{\tabcolsep}{5pt}
\caption{\textbf{Full version of Table~\ref{tab:multiobj}.} Everyday, six
objects per collection, 1,000 collections, with ORQ and two further
baselines. Columns, shading and bold as in Table~\ref{tab:multiobj}. Over three seeds on the same
collections, the sample standard deviation is at most 0.3 points for PA and JPA and 0.003 for ARI. $^a$First ten collections.}
\vspace{-5pt}
\resizebox{\ifdim\width>\textwidth\textwidth\else\width\fi}{!}{%
\begin{tabular}{@{}lcccccccc@{}}
\toprule
\textbf{Method} & \textbf{Clustering} & \textbf{Provided} & \textbf{ARI}$\,\uparrow$ & \textbf{JPA}$\,\uparrow$ & \textbf{ORQ}$\,\uparrow$ & \textbf{PA}$\,\uparrow$ & \textbf{CD}$\,\downarrow$ & \textbf{RE}$\,\downarrow$ \\[-1pt]
 & \textbf{approach} & \textbf{anchor} & & {\scriptsize (\%)} & {\scriptsize (\%)} & {\scriptsize (\%)} & {\scriptsize ($\times10^{-3}$)} & {\scriptsize (deg.)} \\
\midrule
\rowcolor{gray!12}
\blocktitle{Single-stage} \\
\midrule
\rowcolor{oursstrong}
\textbf{MOCA} (\textit{ours}) & -- & -- & \textbf{0.92} & 85.4 & 84.6 & 88.2 & 0.04 & 19.3 \\
RPF & -- & Per coll. & -- & -- & -- & 36.8 & 14.06 & 60.2 \\
TORA & -- & Per coll. & -- & -- & -- & 49.5 & 9.65 & 51.4 \\
CMNet$^{a}$ & -- & Per coll. & -- & -- & -- & 39.7 & 2.47 & 60.6 \\
\midrule
\rowcolor{gray!12}
\blocktitle{Two-stage with predicted object clustering} \\
\midrule
FPFH $\rightarrow$ TORA & FPFH & Per obj. & 0.20 & 11.0 & 11.0 & 45.4 & 66.68 & 57.8 \\
3DPGS (released) $\rightarrow$ TORA & 3DPGS (released) & Per obj. & 0.16 & 6.9 & 6.9 & 43.4 & 80.05 & 59.8 \\
3DPGS (retrained) $\rightarrow$ TORA & 3DPGS (retrained) & Per obj. & 0.32 & 19.0 & 19.0 & 50.4 & 36.39 & 52.7 \\
\rowcolor{oursrow}
Ours $\rightarrow$ TORA & Ours & -- & \textbf{0.92} & 36.1 & 35.8 & 37.7 & 6.67 & 56.2 \\
\rowcolor{oursrow}
Ours $\rightarrow$ RPF-AF & Ours & -- & \textbf{0.92} & 85.2 & 84.4 & 87.1 & \textbf{0.02} & 20.0 \\
\rowcolor{oursrow}
Ours $\rightarrow$ Ours & Ours & -- & \textbf{0.92} & \textbf{85.9} & \textbf{85.1} & \textbf{88.3} & 0.04 & \textbf{19.2} \\
\midrule
\rowcolor{gray!12}
\blocktitle{Two-stage with oracle object clustering} \\
\midrule
GT $\rightarrow$ TORA & Oracle & Per obj. & 1.00 & 94.7 & 94.7 & 94.7 & $<$0.01 & 9.6 \\
GT $\rightarrow$ RPF & Oracle & Per obj. & 1.00 & 90.7 & 90.7 & 90.7 & 0.02 & 17.8 \\
GT $\rightarrow$ RPF-AF & Oracle & -- & 1.00 & 89.7 & 89.7 & 89.7 & 0.02 & 18.1 \\
\rowcolor{oursrow}
GT $\rightarrow$ Ours & Oracle & -- & 1.00 & 90.4 & 90.4 & 90.4 & 0.03 & 17.6 \\
\bottomrule
\end{tabular}}
\label{tab:multiobj_full}
\end{table*}

\subsection{Results Across Datasets}
\label{sup:datasets}

The main comparison uses Everyday collections only.
Table~\ref{tab:per_dataset} reports \method{} on collections of each of
the four sources of \benchmark{} separately (Breaking Bad Everyday, GSO,
Toys4K, and OmniObject3D), to test whether its performance depends on
the source. GSO scans are the easiest source and Toys4K the
hardest at every collection size, with a spread of about five PA
points.

\begin{table*}[tp]
\centering
\footnotesize
\setlength{\tabcolsep}{5pt}
\caption{\textbf{\method{} per source dataset and collection size.} Every collection holds objects of one source.
For single objects, \emph{Tokens} is the mean number of tokens the flow transports per object, and \emph{Reference-only PA} is the part accuracy that the reference fragment alone yields once it is aligned for scoring, the floor of the PA column.
ARI is that of the count-free average-linkage readout, and ORQ is the object recovery quality.
The Everyday ten-object set has 750 collections because its validation objects are exhausted.
The last method is computed over all objects of the four sources. Bold marks the best source dataset in each accuracy column.}
\vspace{-5pt}
\resizebox{\ifdim\width>\textwidth\textwidth\else\width\fi}{!}{%
\begin{tabular}{@{}lccccccccccccc@{}}
\toprule
& \multicolumn{5}{c}{\textbf{Single objects}} & \multicolumn{4}{c}{\textbf{5 objects}} & \multicolumn{4}{c}{\textbf{10 objects}} \\
\cmidrule(lr){2-6}\cmidrule(lr){7-10}\cmidrule(l){11-14}
\textbf{Dataset} & \textbf{Objects} & \textbf{Tokens} & \textbf{Reference-} & \textbf{PA}$\,\uparrow$ & \textbf{RE}$\,\downarrow$ & \textbf{Collections} & \textbf{PA}$\,\uparrow$ & \textbf{ARI}$\,\uparrow$ & \textbf{ORQ}$\,\uparrow$ & \textbf{Collections} & \textbf{PA}$\,\uparrow$ & \textbf{ARI}$\,\uparrow$ & \textbf{ORQ}$\,\uparrow$ \\[-1pt]
 & & {\scriptsize (per obj.)} & \textbf{only PA} {\scriptsize (\%)} & {\scriptsize (\%)} & {\scriptsize (deg.)} & & {\scriptsize (\%)} & & {\scriptsize (\%)} & & {\scriptsize (\%)} & & {\scriptsize (\%)} \\
\midrule
Everyday     & 1,000 & 1,130 & 34.9 & 90.4 & 17.9 & 1,000 & 88.8 & 0.93 & 85.8 & 750 & 86.7 & 0.86 & 79.8 \\
GSO          & 1,000 & 1,018 & 37.1 & \textbf{92.5} & \textbf{12.3} & 1,000 & \textbf{91.9} & 0.94 & \textbf{89.3} & 1,000 & \textbf{90.1} & 0.87 & \textbf{83.6} \\
Toys4K       & 1,000 & 1,191 & 33.0 & 87.7 & 20.1 & 1,000 & 86.5 & \textbf{0.95} & 84.2 & 1,000 & 84.1 & \textbf{0.89} & 78.4 \\
OmniObject3D & 1,000 & 892 & 35.8 & 88.8 & 16.2 & 1,000 & 88.2 & \textbf{0.95} & 86.2 & 1,000 & 86.8 & \textbf{0.89} & 82.0 \\
\midrule
\rowcolor{oursrow}
\textbf{All sources} & 4,000 & 1,058 & 35.2 & 89.8 & 16.6 & 4,000 & 88.9 & 0.94 & 86.4 & 3,750 & 86.9 & 0.88 & 81.1 \\
\bottomrule
\end{tabular}}
\label{tab:per_dataset}
\end{table*}

\subsection{Results by Number of Objects}
\label{sup:counts}

Table~\ref{tab:multiobj} uses six objects per collection.
Table~\ref{tab:counts} repeats the comparison for two, four, eight and ten
objects per collection, with every method and protocol of
Table~\ref{tab:multiobj_full}. Each of these counts uses 250 Everyday
collections composed as in Sec.~\ref{sec:evaluation_protocol}.

\begin{table*}[tp]
\newcommand{\blocktitle}[1]{\multicolumn{16}{@{}c@{}}{{\textit{#1}}}}
\centering
\footnotesize
\setlength{\tabcolsep}{4.5pt}
\caption{\textbf{Multi-object assembly by number of objects per collection.} Everyday
collections of two to ten objects; the column heads give the number of objects per collection.
Rows, inputs and protocol as in Table~\ref{tab:multiobj_full}. The six-object columns are those of
Table~\ref{tab:multiobj} (1,000 collections), and every other count uses 250 collections.
The single-stage RPF and TORA rows cover the collections within their 64-fragment input limit,
248 of 250 at eight objects and 234 of 250 at ten.
Shading and bold as in Table~\ref{tab:multiobj}. $^a$First ten collections of each count.}
\vspace{-5pt}
\resizebox{\ifdim\width>\textwidth\textwidth\else\width\fi}{!}{%
\begin{tabular}{@{}lccccccccccccccc@{}}
\toprule
 & \multicolumn{5}{c}{\textbf{PA}$\,\uparrow$ {\scriptsize (\%)}} & \multicolumn{5}{c}{\textbf{JPA}$\,\uparrow$ {\scriptsize (\%)}} & \multicolumn{5}{c}{\textbf{ARI}$\,\uparrow$} \\
\cmidrule(lr){2-6}\cmidrule(lr){7-11}\cmidrule(l){12-16}
\textbf{Method} & 2 & 4 & 6 & 8 & 10 & 2 & 4 & 6 & 8 & 10 & 2 & 4 & 6 & 8 & 10 \\
\midrule
\rowcolor{gray!12}
\blocktitle{Single-stage} \\
\midrule
\rowcolor{oursstrong}
\textbf{MOCA} (\textit{ours}) & \textbf{89.7} & \textbf{89.3} & 88.2 & \textbf{87.4} & 86.4 & \textbf{89.0} & 87.5 & 85.4 & 82.3 & 80.4 & \textbf{0.97} & \textbf{0.93} & \textbf{0.92} & \textbf{0.88} & \textbf{0.86} \\
RPF & 47.0 & 38.3 & 36.8 & 36.6 & 36.7 & -- & -- & -- & -- & -- & -- & -- & -- & -- & -- \\
TORA & 62.0 & 55.6 & 49.5 & 45.3 & 43.9 & -- & -- & -- & -- & -- & -- & -- & -- & -- & -- \\
CMNet$^{a}$ & 61.5 & 50.6 & 39.7 & 38.4 & 39.6 & -- & -- & -- & -- & -- & -- & -- & -- & -- & -- \\
\midrule
\rowcolor{gray!12}
\blocktitle{Two-stage with predicted object clustering} \\
\midrule
FPFH $\rightarrow$ TORA & 65.5 & 50.7 & 45.4 & 42.6 & 41.4 & 45.4 & 17.6 & 11.0 & 7.5 & 6.0 & 0.36 & 0.24 & 0.20 & 0.19 & 0.18 \\
3DPGS (released) $\rightarrow$ TORA & 70.9 & 50.0 & 43.4 & 40.1 & 38.6 & 55.2 & 15.9 & 6.9 & 2.8 & 2.3 & 0.46 & 0.21 & 0.16 & 0.13 & 0.12 \\
3DPGS (retrained) $\rightarrow$ TORA & 72.6 & 55.8 & 50.4 & 46.2 & 44.3 & 56.9 & 26.5 & 19.0 & 13.8 & 12.3 & 0.47 & 0.34 & 0.32 & 0.29 & 0.29 \\
\rowcolor{oursrow}
Ours $\rightarrow$ TORA & 37.4 & 37.2 & 37.7 & 37.3 & 37.7 & 37.0 & 36.2 & 36.1 & 34.6 & 34.2 & \textbf{0.97} & \textbf{0.93} & \textbf{0.92} & \textbf{0.88} & \textbf{0.86} \\
\rowcolor{oursrow}
Ours $\rightarrow$ RPF-AF & 88.6 & 88.8 & 87.1 & 85.3 & 84.5 & 88.0 & 87.4 & 85.2 & 81.7 & 79.9 & \textbf{0.97} & \textbf{0.93} & \textbf{0.92} & \textbf{0.88} & \textbf{0.86} \\
\rowcolor{oursrow}
Ours $\rightarrow$ Ours & 89.5 & 89.1 & \textbf{88.3} & 87.0 & \textbf{86.7} & 88.9 & \textbf{87.6} & \textbf{85.9} & \textbf{82.8} & \textbf{81.3} & \textbf{0.97} & \textbf{0.93} & \textbf{0.92} & \textbf{0.88} & \textbf{0.86} \\
\midrule
\rowcolor{gray!12}
\blocktitle{Two-stage with oracle object clustering} \\
\midrule
GT $\rightarrow$ TORA & 94.7 & 95.3 & 94.7 & 95.1 & 95.0 & 94.7 & 95.3 & 94.7 & 95.1 & 95.0 & 1.00 & 1.00 & 1.00 & 1.00 & 1.00 \\
GT $\rightarrow$ RPF & 90.3 & 90.9 & 90.7 & 91.2 & 90.7 & 90.3 & 90.9 & 90.7 & 91.2 & 90.7 & 1.00 & 1.00 & 1.00 & 1.00 & 1.00 \\
GT $\rightarrow$ RPF-AF & 89.1 & 90.3 & 89.7 & 90.3 & 90.2 & 89.1 & 90.3 & 89.7 & 90.3 & 90.2 & 1.00 & 1.00 & 1.00 & 1.00 & 1.00 \\
\rowcolor{oursrow}
GT $\rightarrow$ Ours & 89.8 & 91.1 & 90.4 & 90.8 & 90.9 & 89.8 & 91.1 & 90.4 & 90.8 & 90.9 & 1.00 & 1.00 & 1.00 & 1.00 & 1.00 \\
\bottomrule
\end{tabular}}
\label{tab:counts}
\vspace{-10pt}
\end{table*}

\subsection{Multi-Object Transfer to Fractura}
\label{sup:fractura_piles}

We evaluate transfer to Fractura, a fracture data
set that includes physically fractured scans. Of its 139 validation
objects, 46 are scans of physically fractured objects (16 human bones,
19 pig bones, 8 ceramics and 3 eggshells) and 93 are simulated fractures
of bone models (hip, leg, pig, rib and vertebra). On these subsets \method{} achieves 49.4\% and 60.2\% part
accuracy. The mixed-collection protocol
composes twelve ten-object collections from 120 of the 139 validation
objects, with 40--97 fragments each. Because this set is small, we evaluate
every collection with eight seeds, each a new draw of the input fragment
orientations and the sampling noise, and average over the resulting 96
evaluations. The single-stage TORA method covers the nine collections within its
64-fragment input limit.
Fractura meshes are stored in scanner coordinates, so here and in
Table~\ref{tab:singleobj} every method is evaluated with the objects
on their most stable resting pose.

On these collections (Table~\ref{tab:fractura_piles}), \method{} achieves
$42.5\%$ part accuracy and $0.35$ ARI, with a mean absolute
object-count error of $1.7$. Across the eight seeds the part accuracy
ranges from $41.1\%$ to $44.6\%$. Single-stage TORA with one provided
anchor per collection reaches $34.7\%$ PA, and descriptor-based grouping reaches
$38.0\%$ PA. With ground-truth groups, our assembler reaches $54.5\%$
compared with $77.4\%$ for TORA.

\begin{table}[t]
\newcommand{\blocktitle}[1]{\multicolumn{5}{@{}c@{}}{{\textit{#1}}}}
\centering
\footnotesize
\setlength{\tabcolsep}{5pt}
\caption{\textbf{Ten-object Fractura collections, zero-shot.} Twelve collections, each
evaluated with eight seeds (96 evaluations). Columns, shading and bold as in
Table~\ref{tab:multiobj}. The single-stage TORA row covers the nine
collections within its 64-fragment input limit.}
\vspace{-5pt}
\resizebox{\ifdim\width>\linewidth\linewidth\else\width\fi}{!}{%
\begin{tabular}{@{}lcccc@{}}
\toprule
\textbf{Method} & \textbf{Clustering} & \textbf{Provided} & \textbf{ARI}$\,\uparrow$ & \textbf{PA}$\,\uparrow$ \\[-1pt]
 & \textbf{approach} & \textbf{anchor} & & {\scriptsize (\%)} \\
\midrule
\rowcolor{gray!12}
\blocktitle{Single-stage} \\
\midrule
\rowcolor{oursstrong}
\textbf{MOCA} (\textit{ours}) & -- & -- & \textbf{0.35} & 42.5 \\
TORA & -- & Per coll. & -- & 34.7 \\
\midrule
\rowcolor{gray!12}
\blocktitle{Two-stage with predicted object clustering} \\
\midrule
FPFH $\rightarrow$ TORA & FPFH & Per obj. & 0.15 & 38.0 \\
\rowcolor{oursrow}
Ours $\rightarrow$ TORA & Ours & -- & \textbf{0.35} & 34.3 \\
\rowcolor{oursrow}
Ours $\rightarrow$ RPF-AF & Ours & -- & \textbf{0.35} & 40.2 \\
\rowcolor{oursrow}
Ours $\rightarrow$ Ours & Ours & -- & \textbf{0.35} & \textbf{44.2} \\
\midrule
\rowcolor{gray!12}
\blocktitle{Two-stage with oracle object clustering} \\
\midrule
GT $\rightarrow$ TORA & Oracle & Per obj. & 1.00 & 77.4 \\
GT $\rightarrow$ RPF & Oracle & Per obj. & 1.00 & 66.0 \\
\rowcolor{oursrow}
GT $\rightarrow$ Ours & Oracle & -- & 1.00 & 54.5 \\
\bottomrule
\end{tabular}}
\label{tab:fractura_piles}
\end{table}

\subsection{Inference Cost}
\label{sup:cost}

\begin{table}[t]
\newcommand{\blocktitle}[1]{\multicolumn{4}{@{}c@{}}{{\textit{#1}}}}
\centering
\footnotesize
\setlength{\tabcolsep}{7pt}
\caption{\textbf{Inference cost per object.} \emph{Tokens} is the mean number
of transported tokens (\method{}) or points (RPF, TORA) per object, and \emph{Time} is the
sampling time per object. \emph{Memory} is the peak allocated GPU memory of the assembly
pass (RPF, TORA) or of the whole process (\method{}), measured over 100 collections. Bold marks the best result in each block.}
\vspace{-5pt}
\resizebox{\ifdim\width>\textwidth\textwidth\else\width\fi}{!}{%
\begin{tabular}{@{}lccc@{}}
\toprule
\textbf{Method} & \textbf{Tokens}$\,\downarrow$ & \textbf{Time}$\,\downarrow$ & \textbf{Memory}$\,\downarrow$ \\[-1pt]
 & {\scriptsize (per obj.)} & {\scriptsize (s / obj.)} & {\scriptsize (peak GB)} \\
\midrule
\rowcolor{gray!12}
\blocktitle{Everyday, single objects} \\
\midrule
RPF, TORA (anchor-provided) & 5,000 & 0.67 & \textbf{0.9} \\
\rowcolor{oursstrong}
\textbf{MOCA} (\textit{ours}) & \textbf{1,130} & \textbf{0.15} & 5.3 \\
\midrule
\rowcolor{gray!12}
\blocktitle{Everyday, six objects per collection} \\
\midrule
GT $\rightarrow$ TORA & 5,000 & 0.65 & \textbf{0.9} \\
TORA, single-stage & 5,000 & 1.11 & 2.0 \\
\rowcolor{oursrow}
Ours $\rightarrow$ Ours & \textbf{1,130} & 0.34 & 1.8 \\
\rowcolor{oursstrong}
\textbf{MOCA} (\textit{ours}) & \textbf{1,130} & \textbf{0.19} & 5.1 \\
\bottomrule
\end{tabular}}
\label{tab:cost_supp}
\end{table}

Table~\ref{tab:cost_supp} compares sampling time per object and peak
GPU memory in a single evaluation pipeline on an NVIDIA RTX 4090,
with 50 Euler steps for every flow-based method. Batching differs
between architectures, so the timings describe end-to-end pipelines,
not isolated kernels. \method{} transports an average of 1,130 tokens
per object (approximately 6,800 per six-object collection), compared
with 5,000 transported points per object in RPF and TORA. It assembles
all fragments in one pass, whereas a two-stage method runs assembly
separately on each group. The reported six-object sampling times are
$0.19$\,s per object for the joint pass and $0.34$\,s for our
per-group variant.

\subsection{Comparison with a General-Purpose Agent (GPT Astra)}
\label{sup:agent}

\begin{figure*}[t]
\centering
\includegraphics[width=\textwidth]{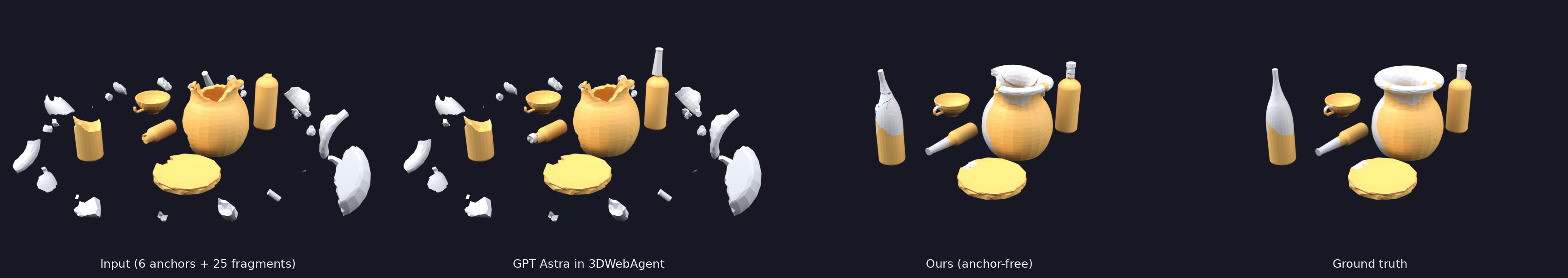}
\caption{\textbf{Collection of the agent comparison, rendered from the environment's
meshes.} The input as the agent saw it (anchors orange, free fragments
gray in a ring), the agent's final state after 15 minutes and 192 tool
calls (it fitted the two bottle necks and left 23 fragments in the ring).
\method{} without anchors, and the ground truth next to it.}
\label{fig:agent_supp}
\end{figure*}

\paragraph{Setup.}
AssemblyWorld~\cite{zhang_assemblyworld_2026} asks whether general-purpose
agents can assemble 3D fragments by acting in a simulated collection, and reports
up to 80.9\% part accuracy on single objects with the fragments scattered in
front of the agent. We ran the same kind of agent on our multi-object
task. Twenty held-out six-object Everyday collections (120 objects, 595
fragments, 30 per collection on average) were loaded into 3DWebAgent, the
browser physics environment of AssemblyWorld, with the six anchors fixed
at their true poses and colored orange and every other fragment centered
at a random orientation and spread in a ring around them
(Fig.~\ref{fig:agent_supp}, left). The agent, GPT Astra, is provided the environment's WebMCP tools for listing, inspecting
objects, translating, rotating, grouping, moving the
camera and capturing views. The agent is \texttt{gpt-6-astra} at medium
reasoning effort, run through the Codex CLI (version 0.159.3) with its
default system prompt and no instructions beyond the task prompt.
Its instruction was to assemble every
fragment onto the object it belongs to, to infer grouping and placement
from geometry alone, to inspect connections from several camera views,
and to account for every fragment before finishing. No manual or reference
image was given. Each collection was one episode with a one-hour limit. The
episodes took 25 minutes and 250 tool calls on average (4.8M input
tokens, mostly cached, and 27k output tokens). Five of the twenty episodes
did not complete. In four of those the agent stopped with a partial result, and in
one the session ended without a final report. Scoring reads the final pose of every fragment and the agent's
group assignment and applies the metrics of the main paper. Fragments
that the agent never moved are scored at the place that they were left in the environment. The
anchor-provided baselines and \method{} (anchor-provided) receive the same anchors and
the object count. \method{} receives the mixed fragments only and is
scored in the frame of each object's largest fragment.

\begin{table}[t]
\centering
\footnotesize
\setlength{\tabcolsep}{7pt}
\caption{\textbf{GPT Astra as a grouping-and-assembly baseline.} Twenty six-object
Everyday collections (120 objects). Methods with a provided anchor per object
also receive the object count. The anchors alone score 31.7\% PA on these collections.
CD is the median over objects. Bold marks the best result without oracle clustering.}
\vspace{-5pt}
\resizebox{\ifdim\width>\linewidth\linewidth\else\width\fi}{!}{%
\begin{tabular}{@{}lccccc@{}}
\toprule
\textbf{Method} & \textbf{Provided} & \textbf{ARI}$\,\uparrow$ & \textbf{PA}$\,\uparrow$ & \textbf{CD}$\,\downarrow$ & \textbf{RE}$\,\downarrow$ \\[-1pt]
 & \textbf{anchor} & & {\scriptsize (\%)} & {\scriptsize ($\times10^{-3}$)} & {\scriptsize (deg.)} \\
\midrule
FPFH $\rightarrow$ TORA        & Per obj. & 0.21 & 43.2 & 78.4 & 60.9 \\
3DPGS $\rightarrow$ TORA       & Per obj. & 0.28 & 41.3 & 60.0 & 60.2 \\
GPT Astra (Agent)         & Per obj. & 0.22 & 47.8 & 378.6 & 60.3 \\
GT $\rightarrow$ TORA          & Per obj. & 1.00 & 94.0 & 0.006 & 10.9 \\
\rowcolor{oursrow}
\method{} (anchor-provided)    & Per obj. & \textbf{0.95} & \textbf{90.4} & \textbf{0.066} & \textbf{18.7} \\
\rowcolor{oursstrong}
\textbf{MOCA} (\textit{ours})  & --       & 0.90 & 86.7 & 0.093 & 23.7 \\
\bottomrule
\end{tabular}}
\label{tab:agent_supp}
\end{table}

\paragraph{Results.}
The agent places 47.8\% of fragments, 16 points above the anchors alone
and slightly above the descriptor and affinity pipelines. On the four collections with at most 18 fragments it reaches 82.4\%
PA and recovers the grouping of one collection exactly, whereas on the
sixteen larger collections it places 39.2\% and, in thirteen of them, groups
at chance (ARI below 0.05). It assembles
28 of the 120 objects completely. On the same collections \method{} places
86.7\% of fragments and assembles 78 objects completely without the
count or the anchors, groups at 0.90 ARI with the exact object count in
75\% of collections. It does so in 2.4 seconds per collection against 25 minutes.
Sorting and assembling 30 fragments of six objects requires dense
geometric reasoning over all fragment pairs at once, which current agents that
inspect and move one fragment at a time cannot afford.

\subsection{Additional Qualitative Results}
\label{sup:qualitative}

\begin{figure*}[t]\centering
\begin{panelgrid}{@{}c@{\hskip\pgap}c@{\hskip\pgap}c@{\hskip\pgap}c@{}}
\ptitle{Input} & \ptitle{3DPGS $\rightarrow$ TORA} & \ptitle{Ours} & \ptitle{Ground truth} \\[1pt]
\raisebox{-0.5\height}{\includegraphics[width=0.115\textwidth,height=0.145\textwidth,keepaspectratio]{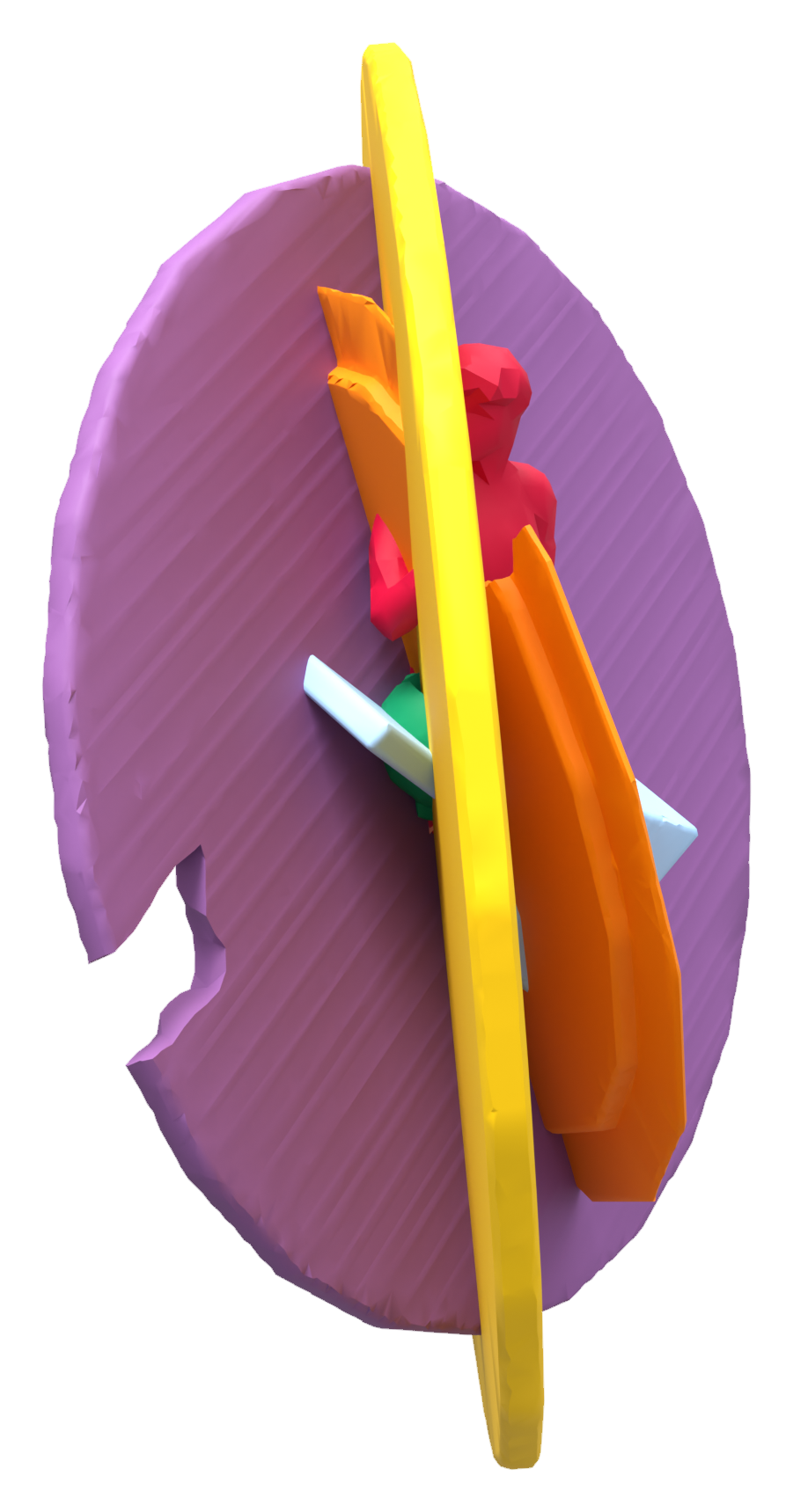}} & \raisebox{-0.5\height}{\includegraphics[width=0.283\textwidth]{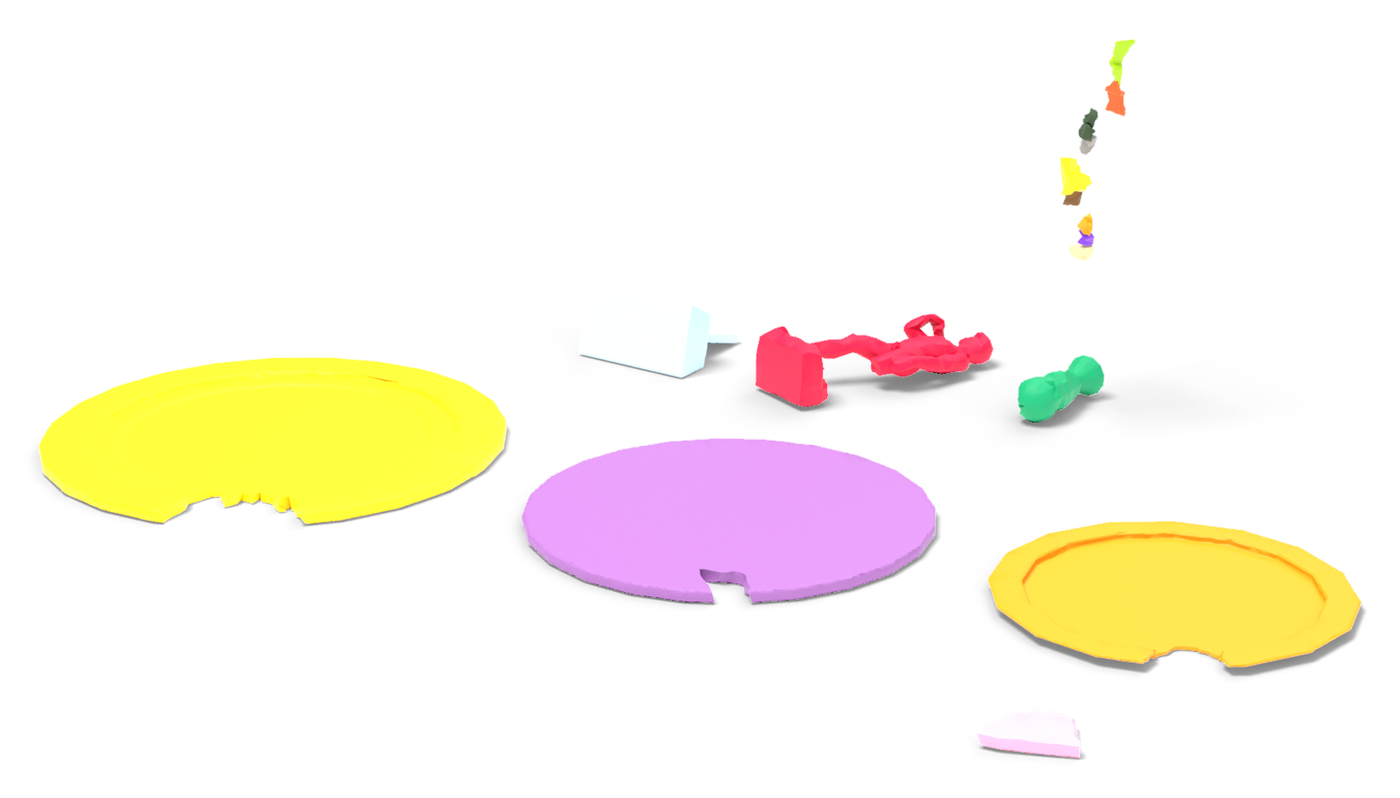}} & \raisebox{-0.5\height}{\includegraphics[width=0.283\textwidth]{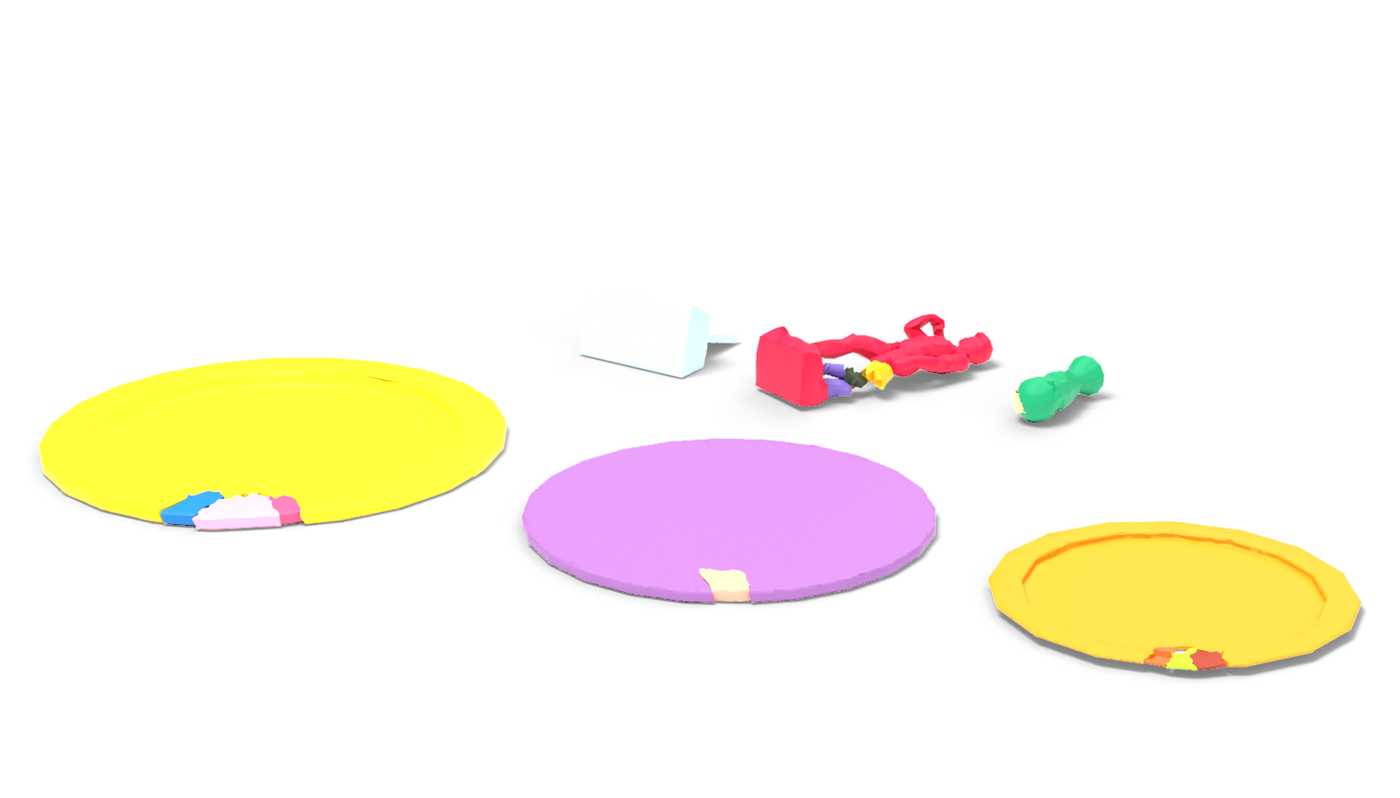}} & \raisebox{-0.5\height}{\includegraphics[width=0.283\textwidth]{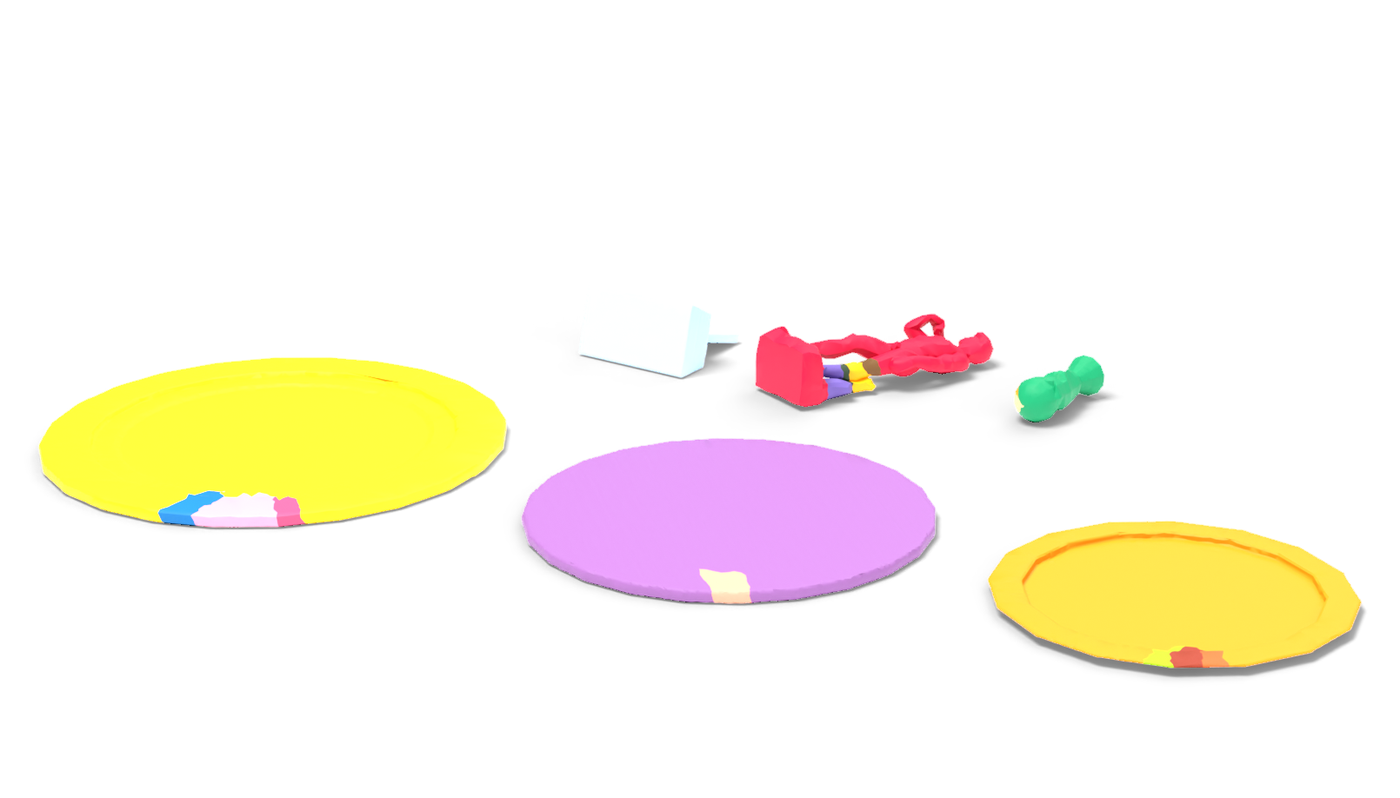}} \\[\pgap]
\raisebox{-0.5\height}{\includegraphics[width=0.115\textwidth,height=0.158\textwidth,keepaspectratio]{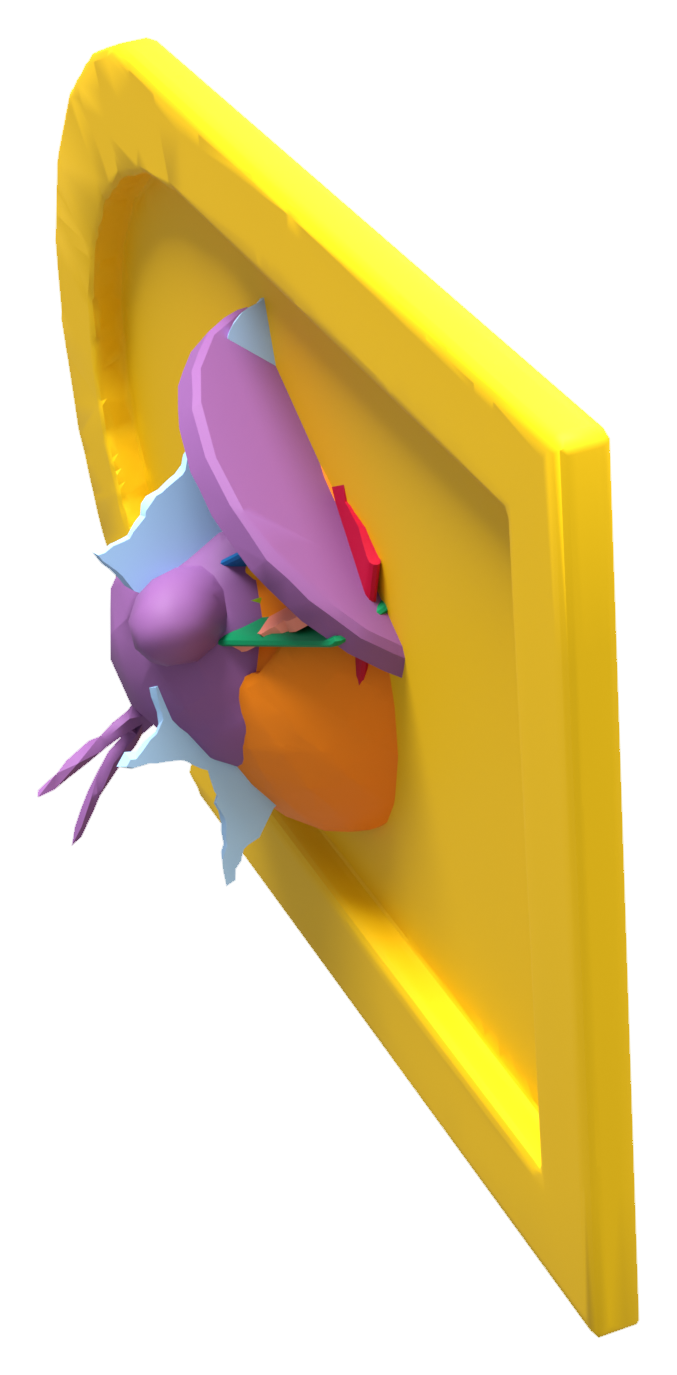}} & \raisebox{-0.5\height}{\includegraphics[width=0.283\textwidth]{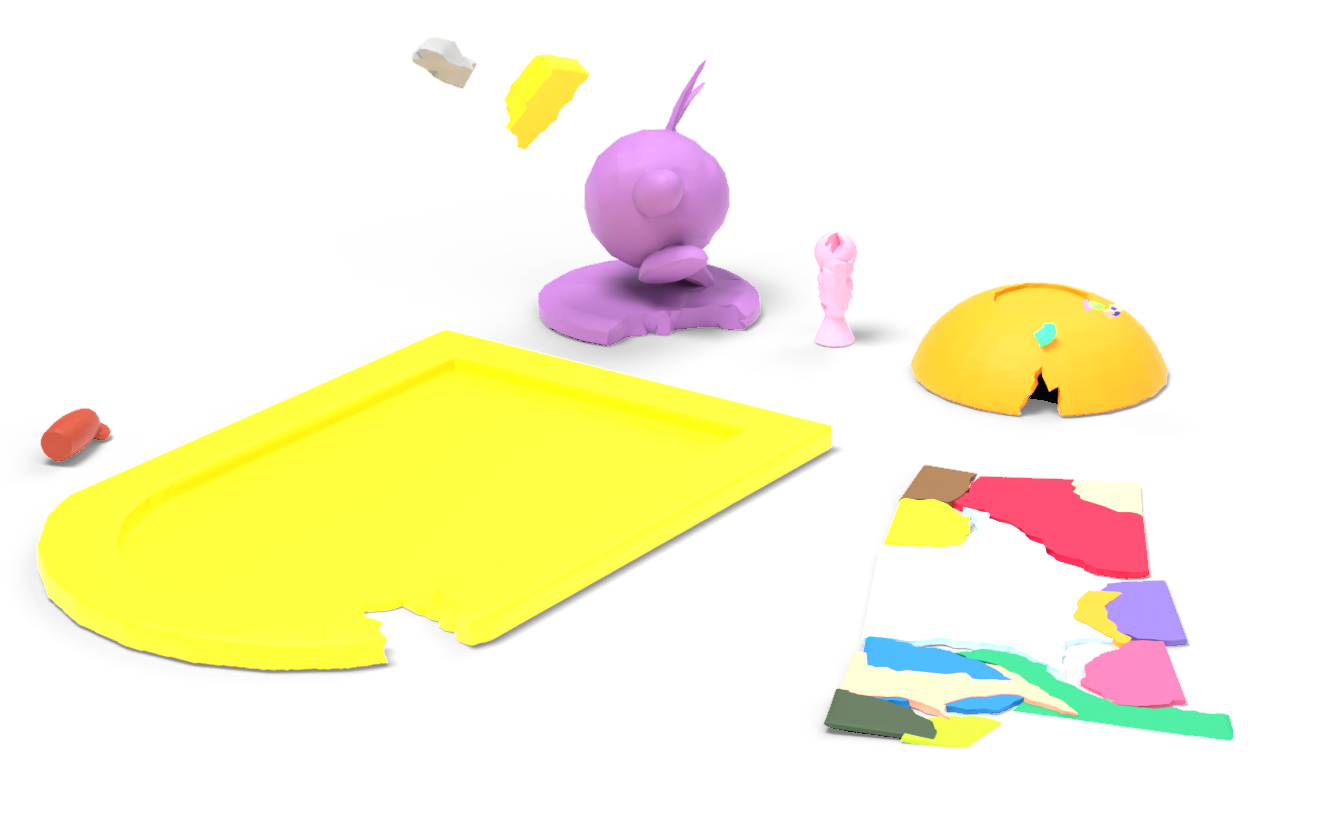}} & \raisebox{-0.5\height}{\includegraphics[width=0.283\textwidth]{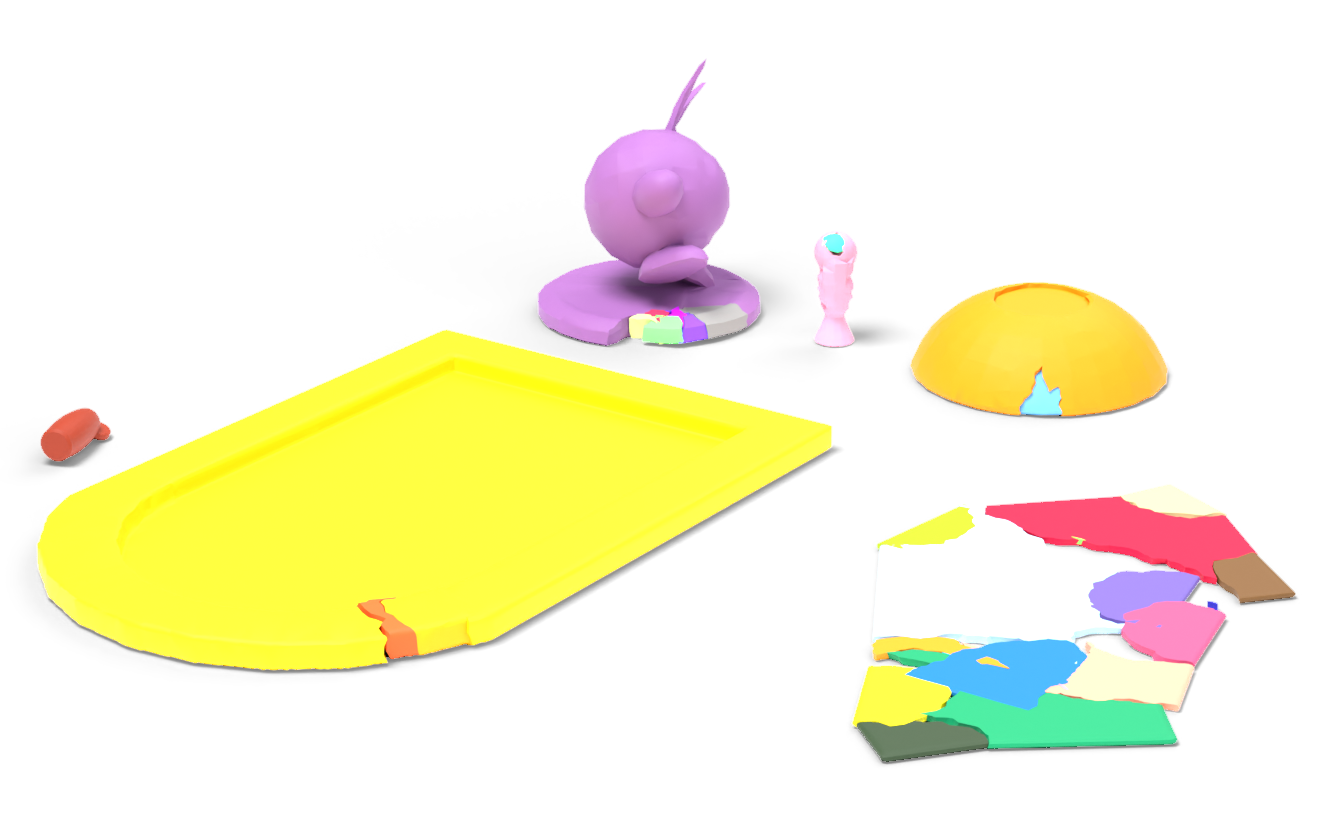}} & \raisebox{-0.5\height}{\includegraphics[width=0.283\textwidth]{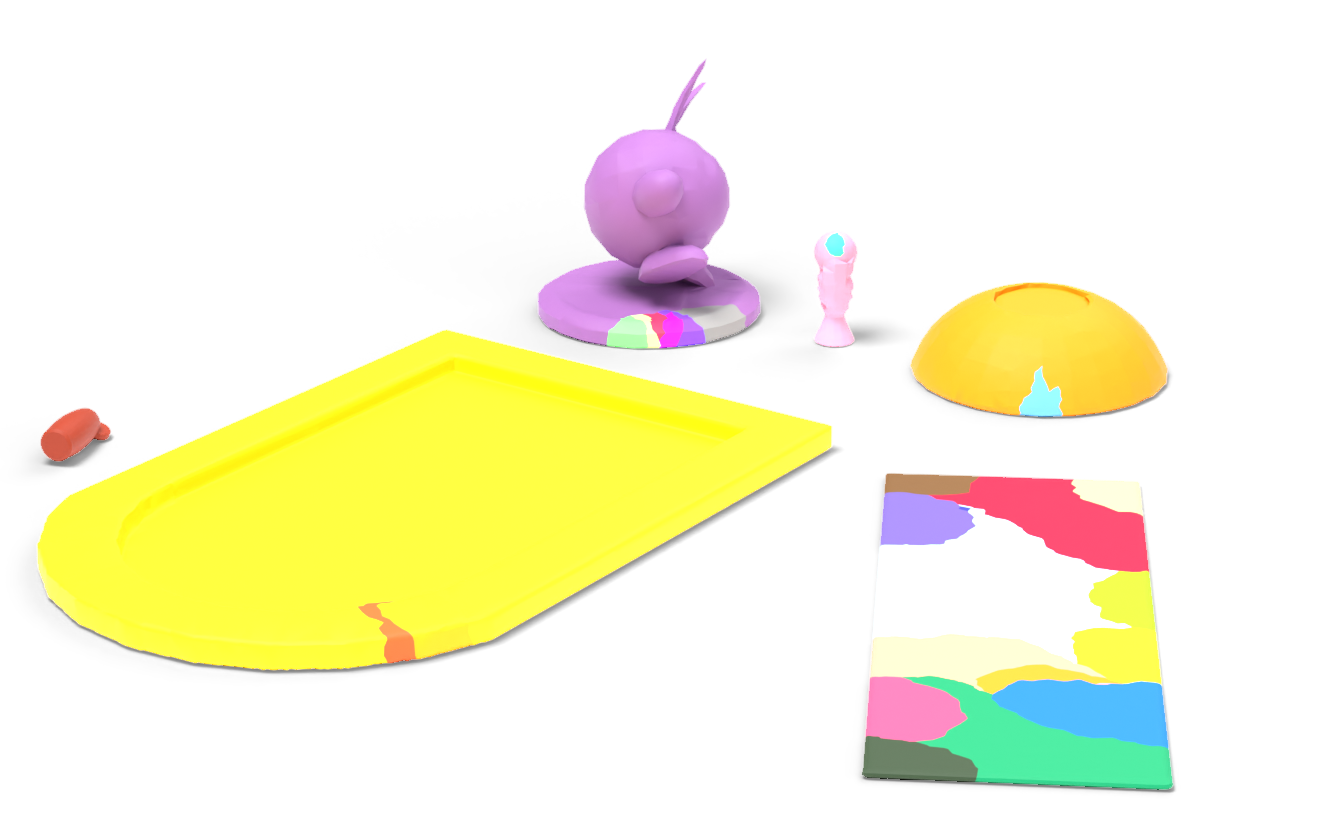}} \\[\pgap]
\raisebox{-0.5\height}{\includegraphics[width=0.115\textwidth,height=0.203\textwidth,keepaspectratio]{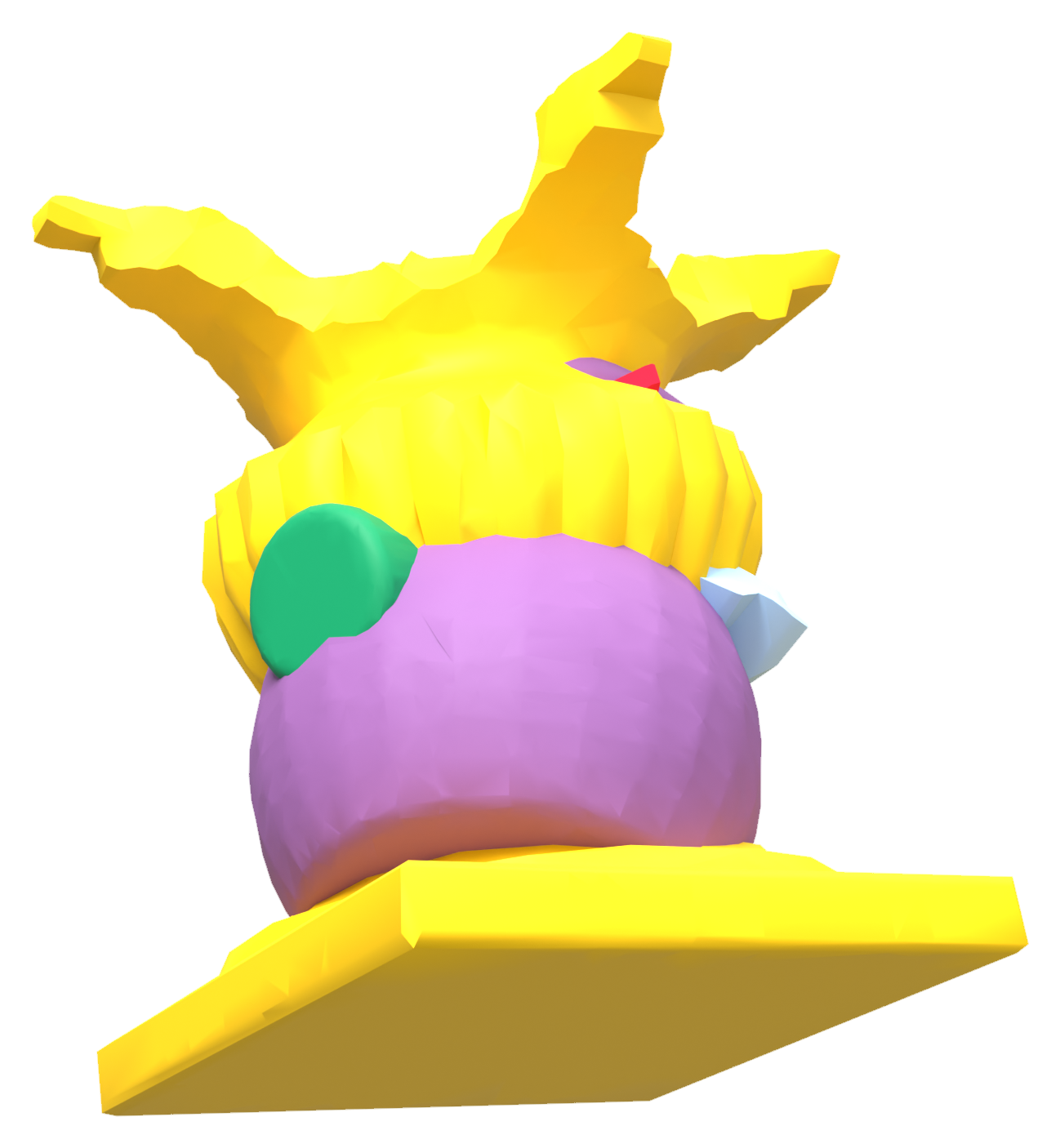}} & \raisebox{-0.5\height}{\includegraphics[width=0.283\textwidth]{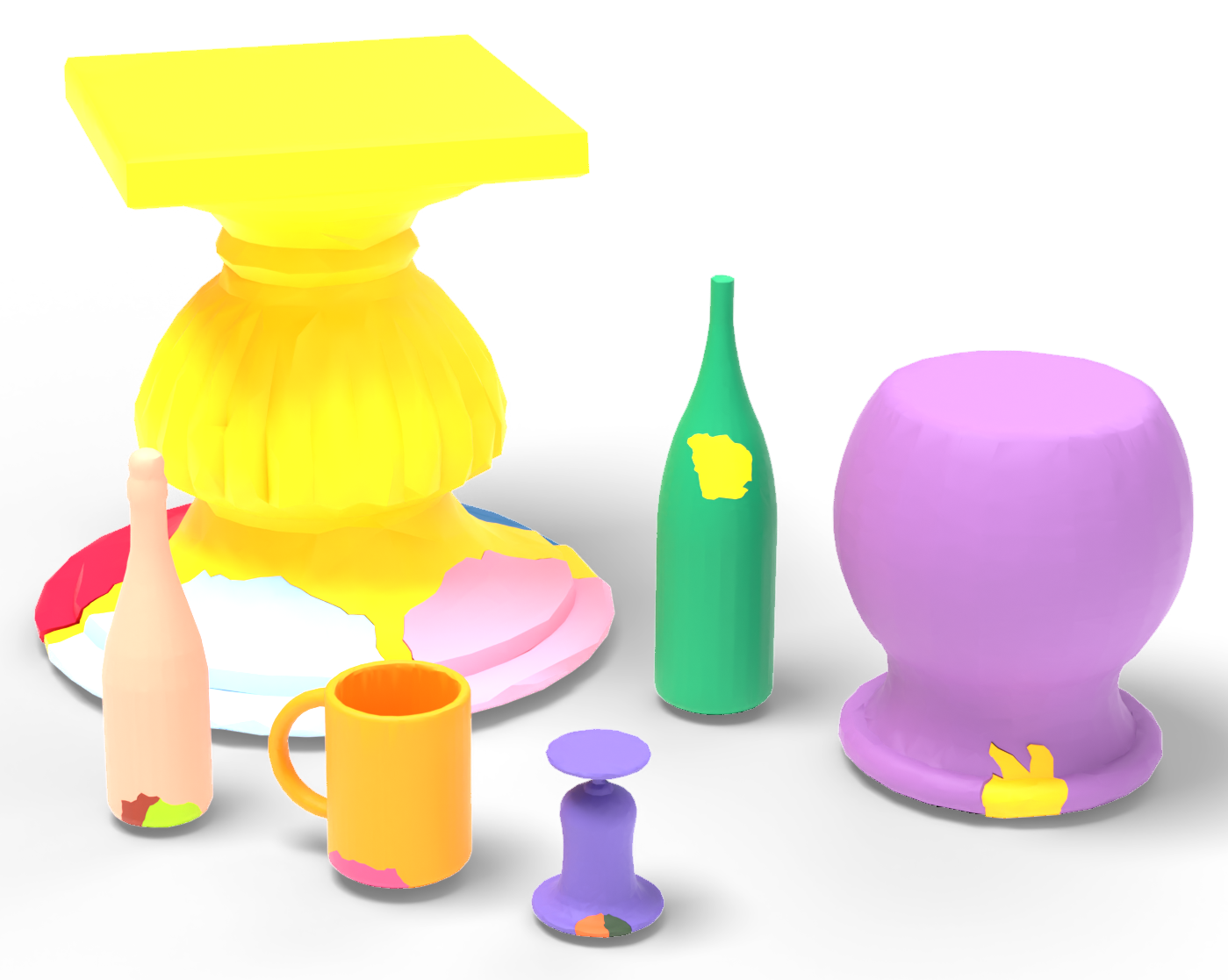}} & \raisebox{-0.5\height}{\includegraphics[width=0.283\textwidth]{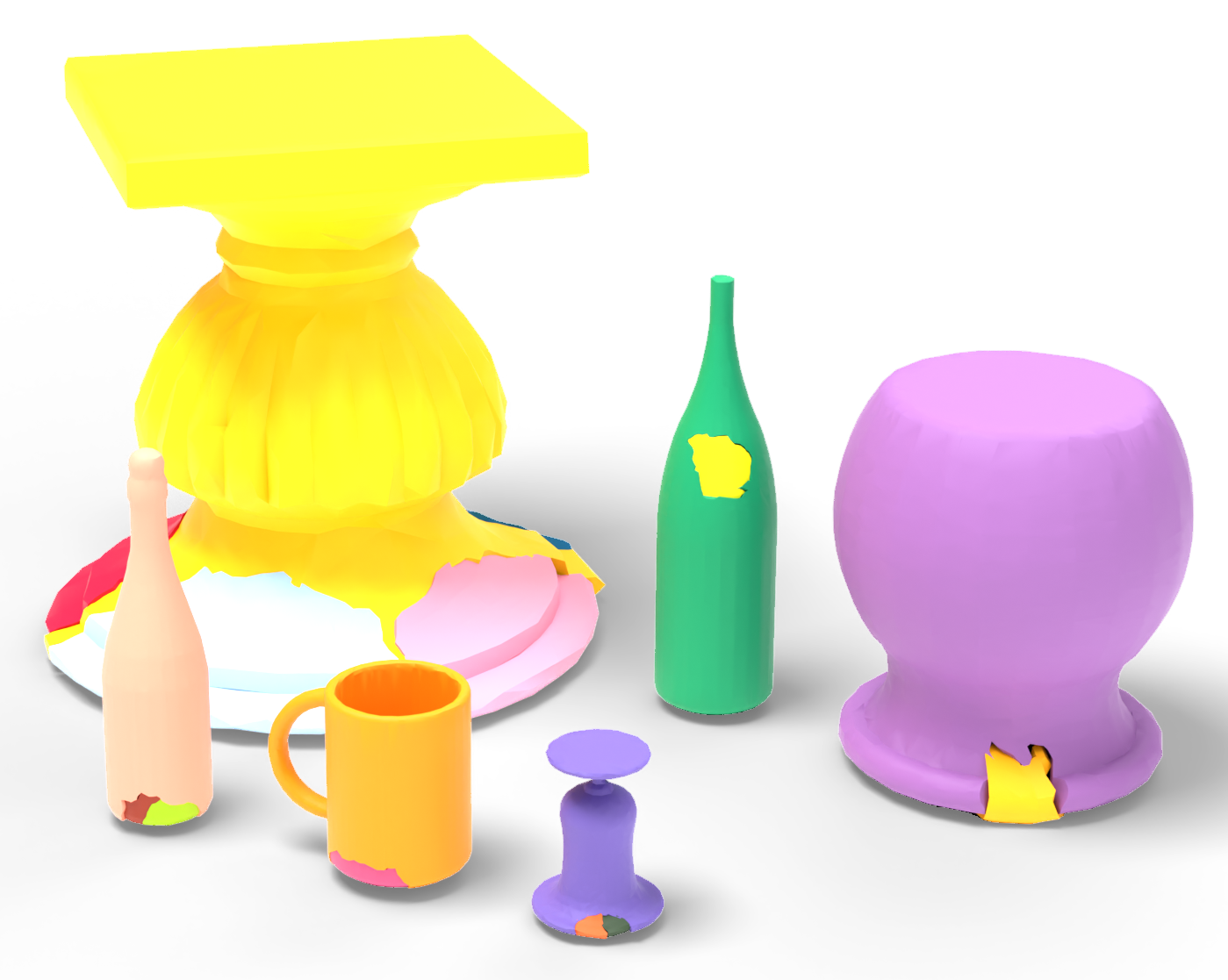}} & \raisebox{-0.5\height}{\includegraphics[width=0.283\textwidth]{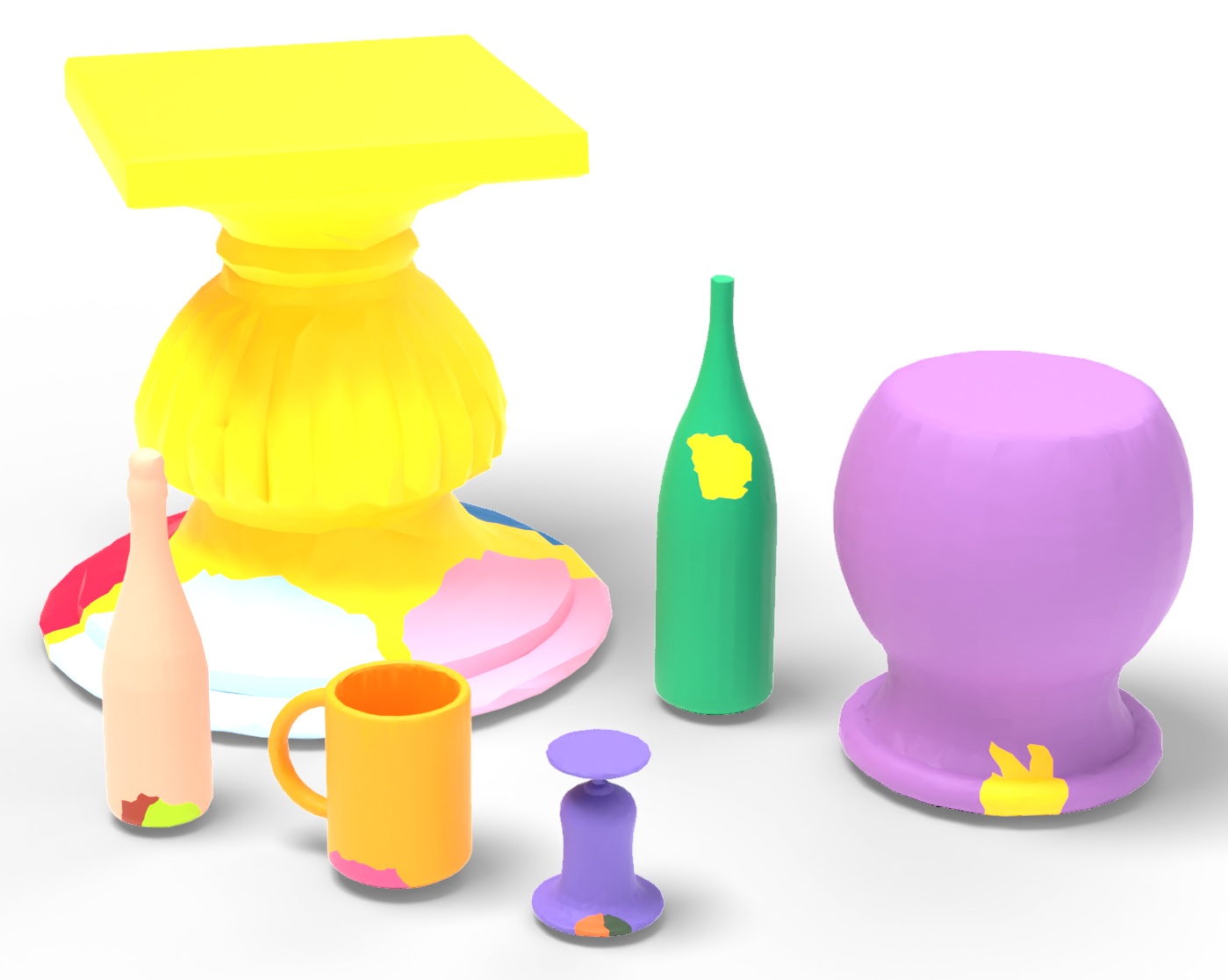}} \\[\pgap]
\raisebox{-0.5\height}{\includegraphics[width=0.115\textwidth,height=0.203\textwidth,keepaspectratio]{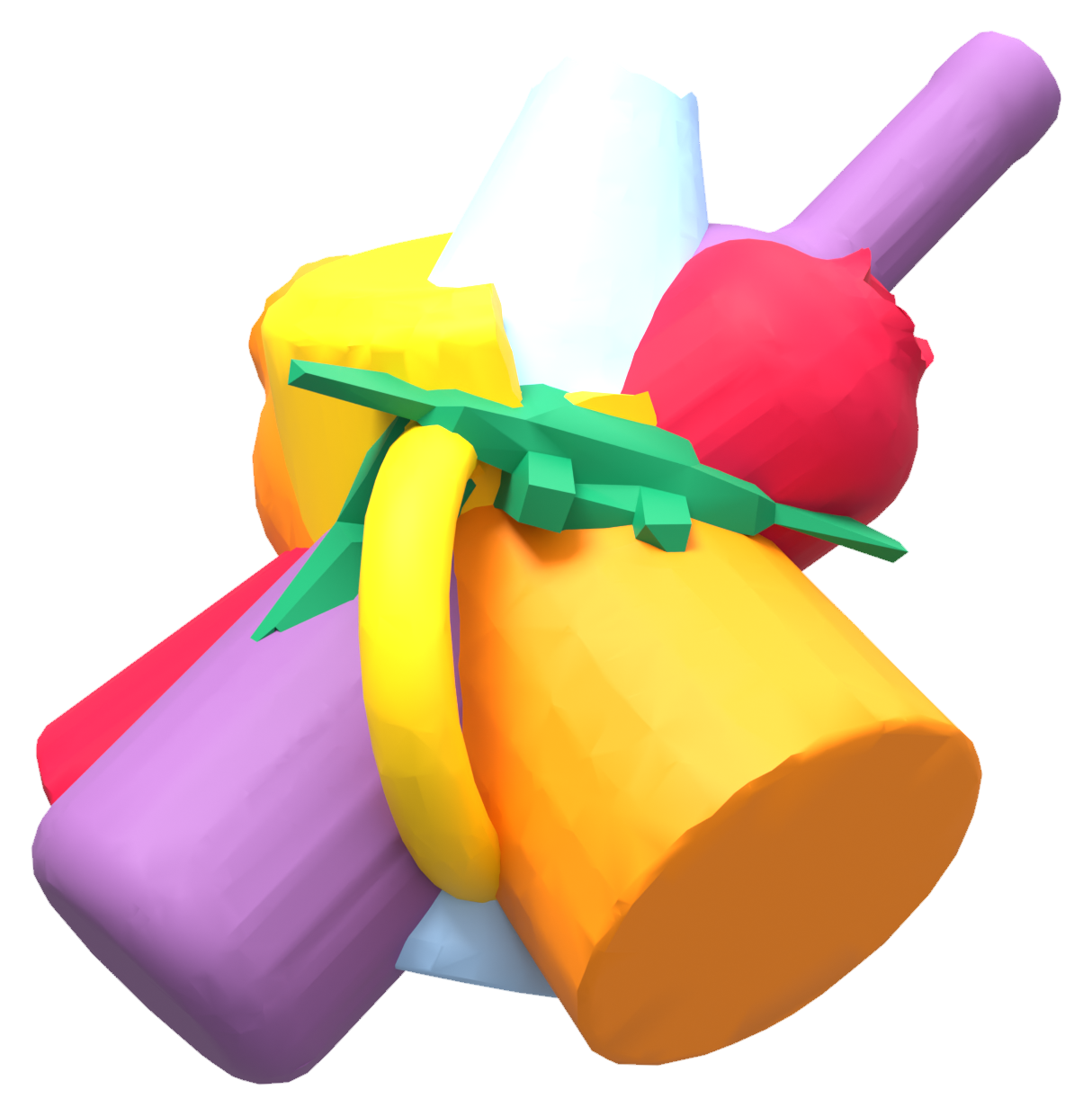}} & \raisebox{-0.5\height}{\includegraphics[width=0.283\textwidth]{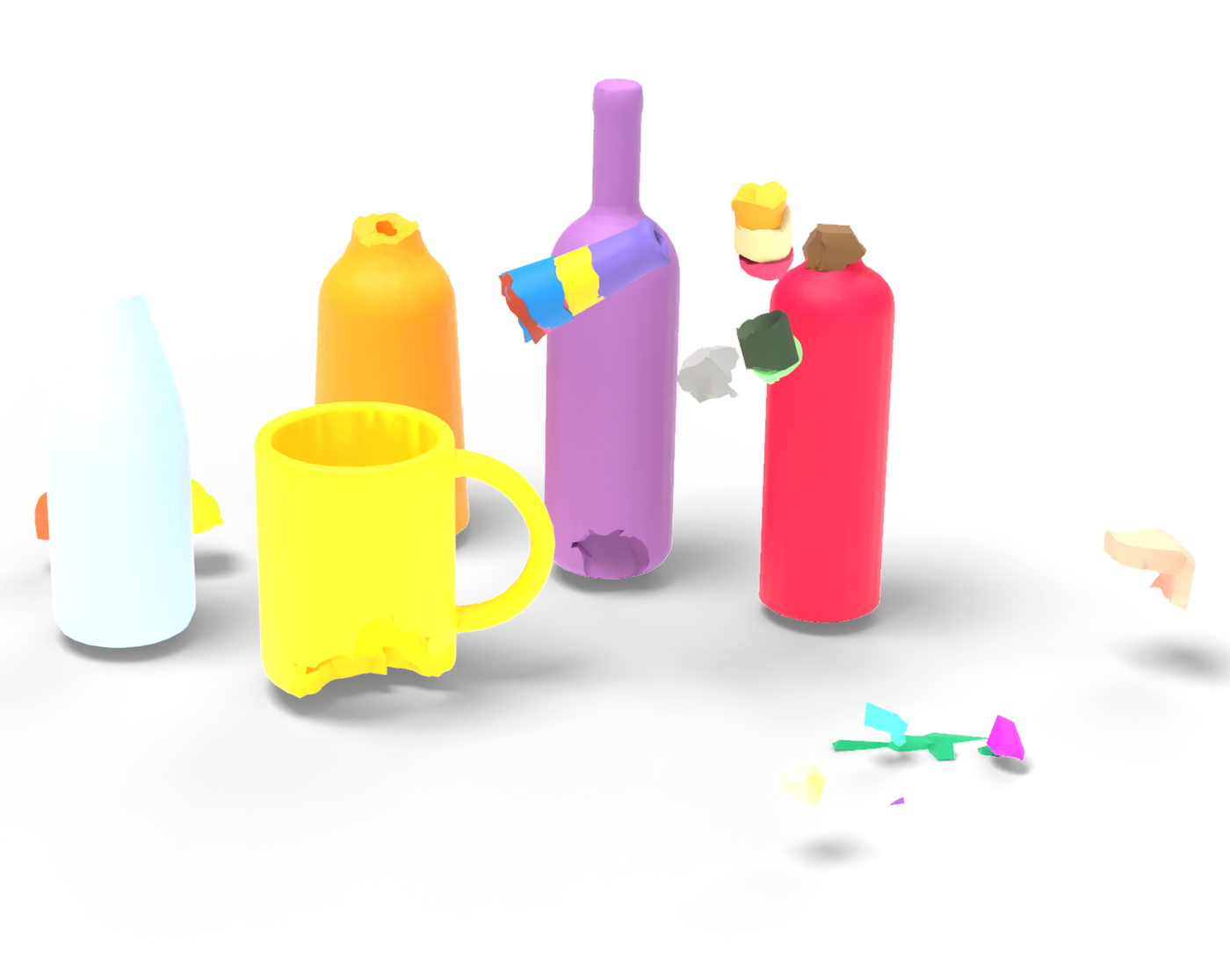}} & \raisebox{-0.5\height}{\includegraphics[width=0.283\textwidth]{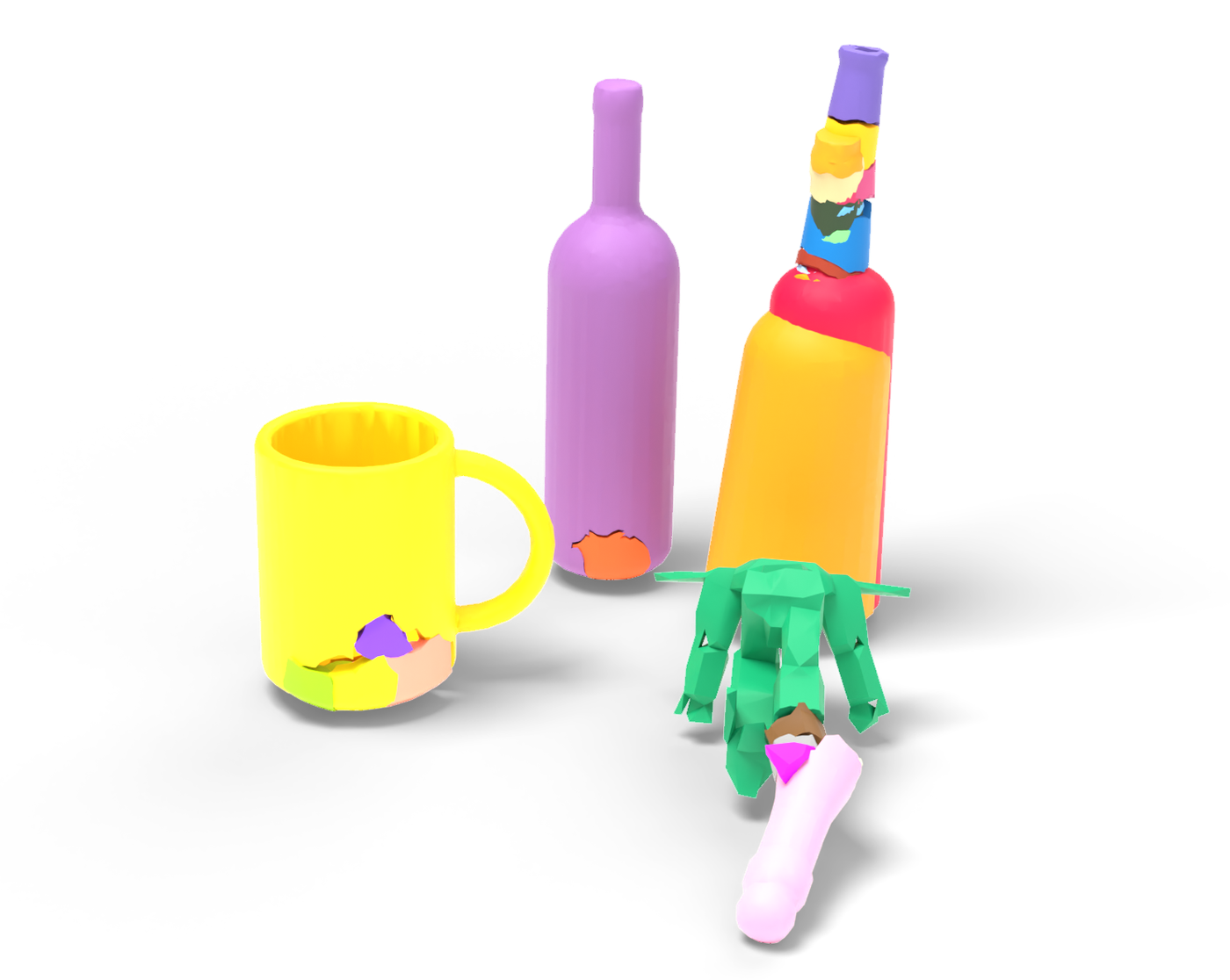}} & \raisebox{-0.5\height}{\includegraphics[width=0.283\textwidth]{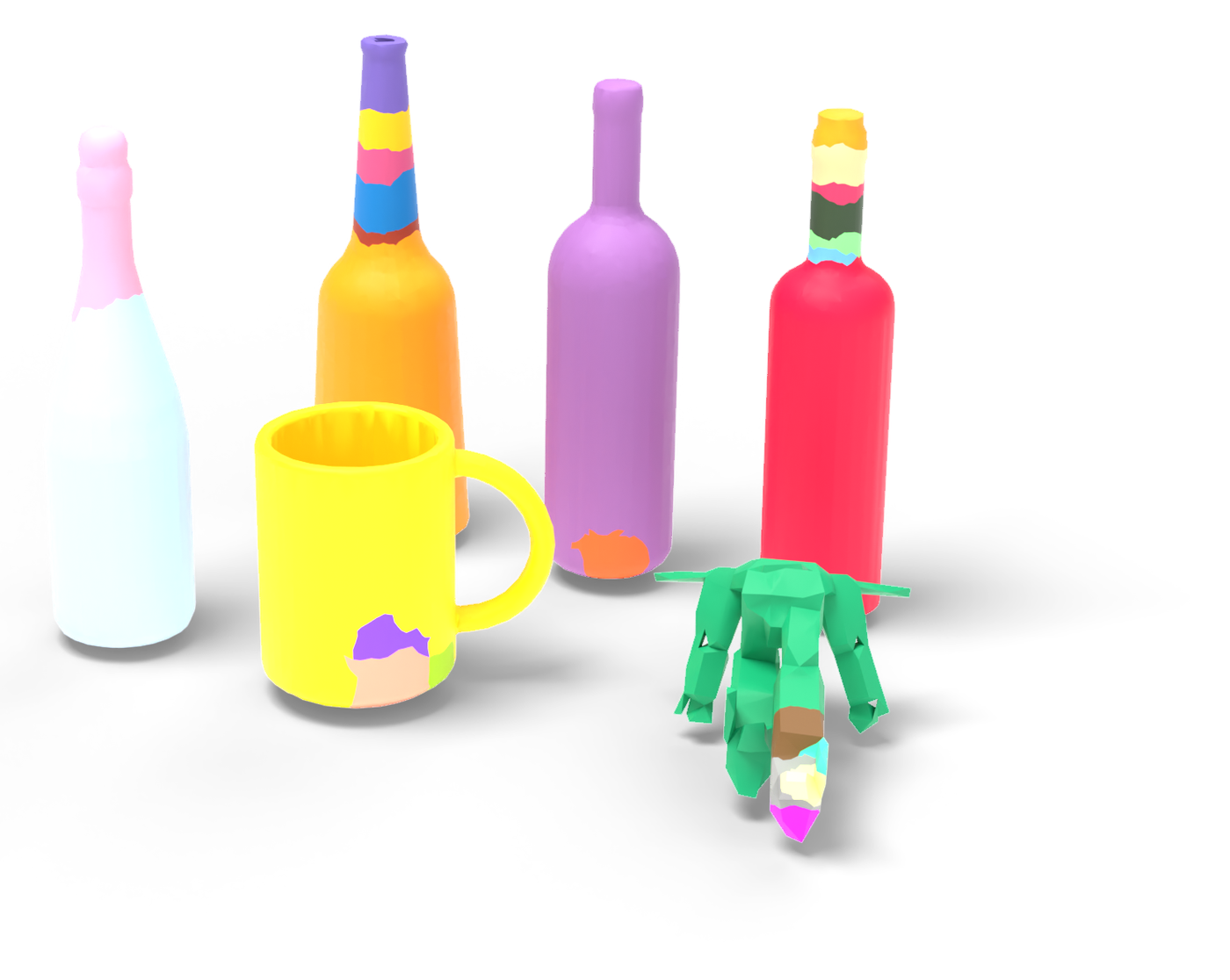}} \\[\pgap]
\end{panelgrid}
\caption{\textbf{Additional qualitative results on six-object Everyday collections.} Columns as in Fig.~\ref{fig:qualitative}. \emph{Row 1:} the collection of Fig.~\ref{fig:explain} (22 fragments). \method{} recovers it exactly, while 3DPGS $\rightarrow$ TORA groups at 0.14 ARI and places 31.7\% of the fragments. \emph{Row 2:} a collection of 33 fragments with a 17-fragment mirror. \emph{Row 3:} an easy collection of 17 fragments, which both methods solve exactly. \emph{Row 4:} a failure of \method{}. It merges the two bottles of seven and six fragments into one group and splits the two fragments of the white bottle between that group and the toy figure's (five groups, 0.55 ARI), although 88.9\% of the fragments are placed correctly relative to their own object. A merged group is drawn in one place, so its objects overlap. Groups are aligned and arranged for display as in Fig.~\ref{fig:qualitative}, preserving relative fragment poses within each predicted group.}
\label{fig:qualitative_supp}
\end{figure*}

Figure~\ref{fig:qualitative_supp} shows four further collections in the
layout of Fig.~\ref{fig:qualitative}: the collection of
Fig.~\ref{fig:explain}, a large collection that \method{} solves, an
easy collection that the strongest two-stage baseline also solves, and a
grouping failure of \method{}.

\section{Robustness and Failure Analysis}
\label{sup:robustness}

\subsection{Eroded Fracture Surfaces}
\label{sup:erosion}

\begin{figure*}[t]\centering
\begin{minipage}{\columnwidth}\centering\begin{panelgrid}{@{}c@{\hskip\pgap}c@{\hskip\pgap}c@{\hskip\pgap}c@{}}
\ptitle{Original} & \ptitle{$\delta = 0.25$\,mm} & \ptitle{$\delta = 0.5$\,mm} & \ptitle{$\delta = 1$\,mm} \\[1pt]
\includegraphics[width=0.235\linewidth]{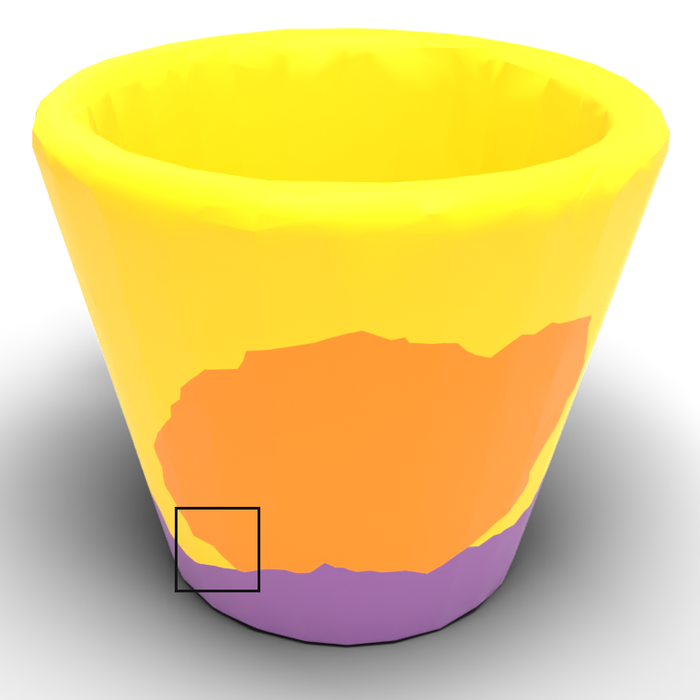} & \includegraphics[width=0.235\linewidth]{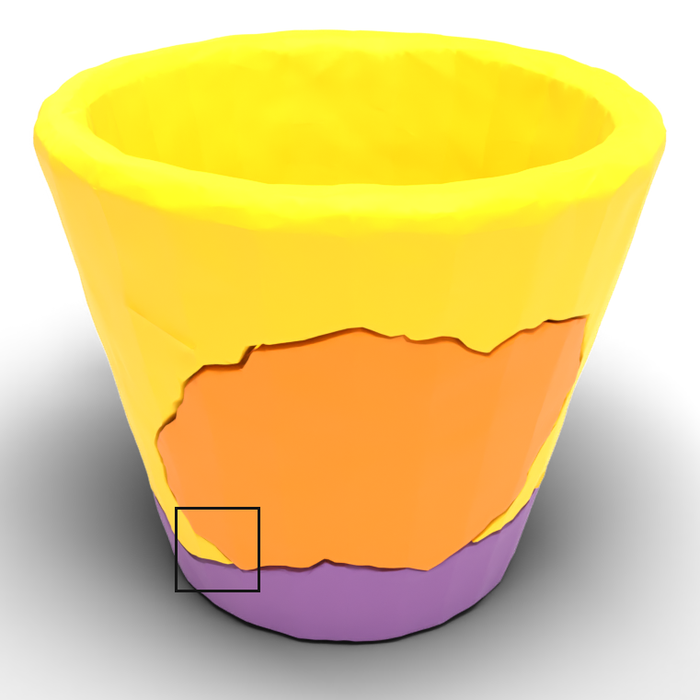} & \includegraphics[width=0.235\linewidth]{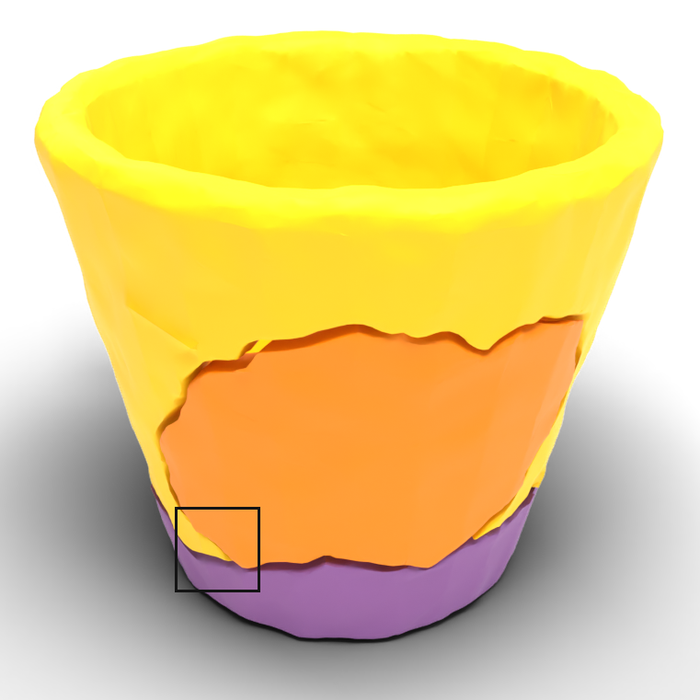} & \includegraphics[width=0.235\linewidth]{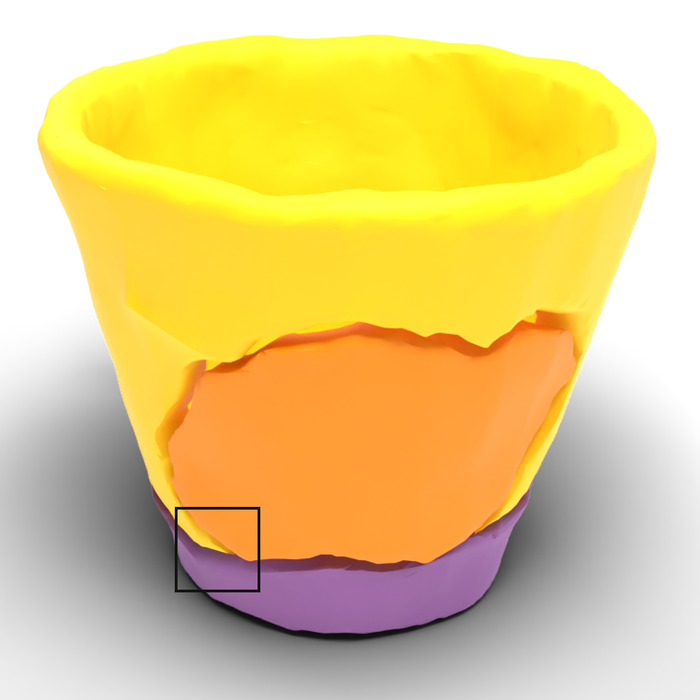} \\[\pgap]
\includegraphics[width=0.235\linewidth]{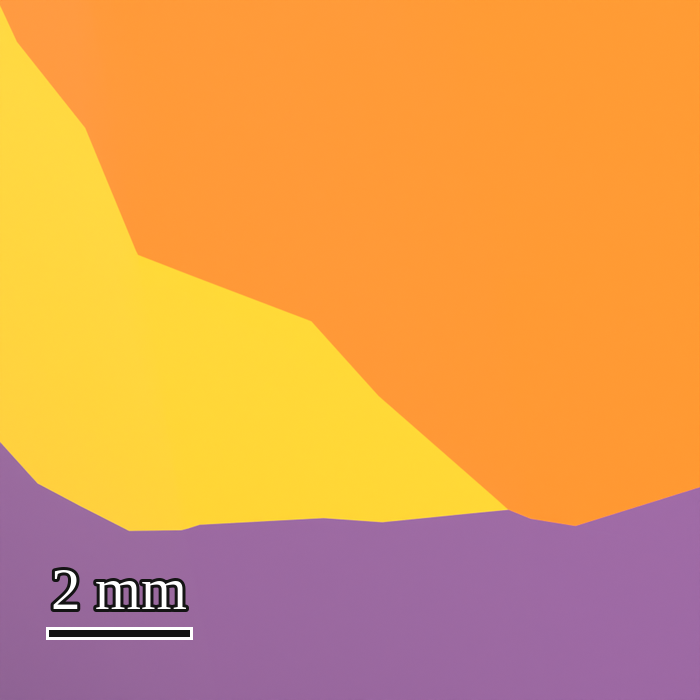} & \includegraphics[width=0.235\linewidth]{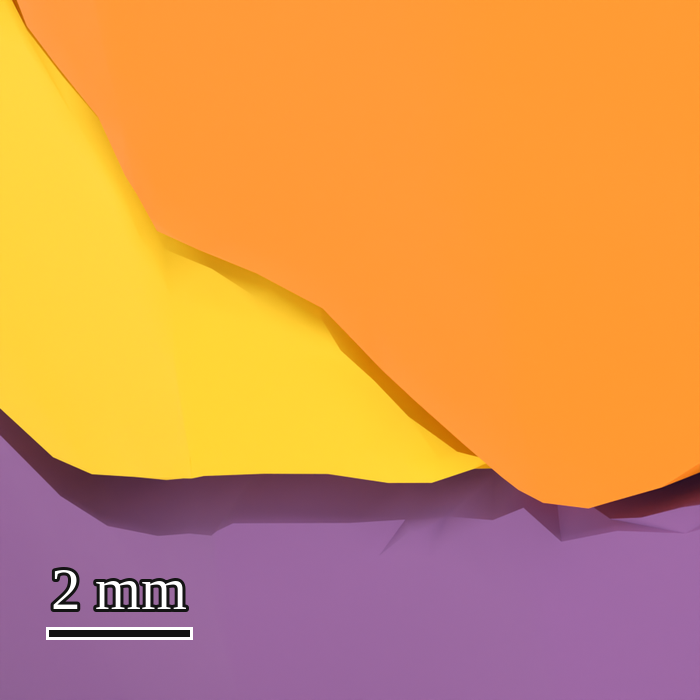} & \includegraphics[width=0.235\linewidth]{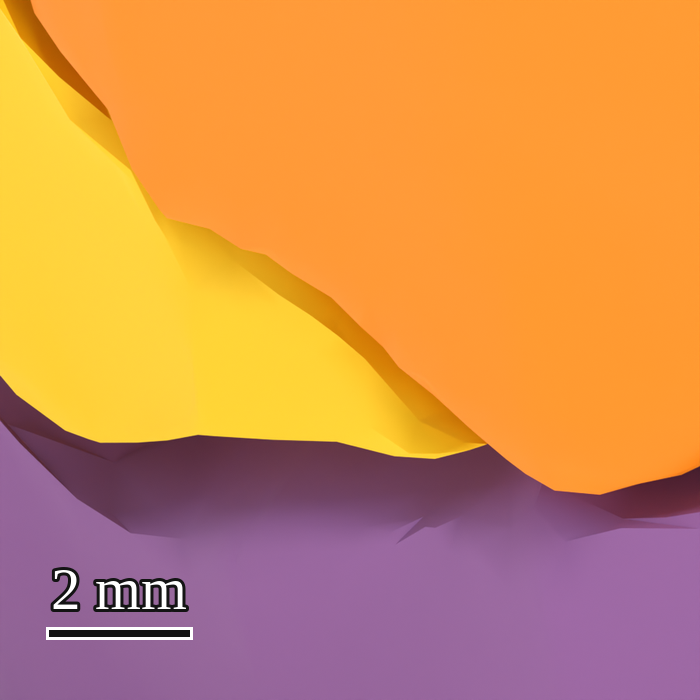} & \includegraphics[width=0.235\linewidth]{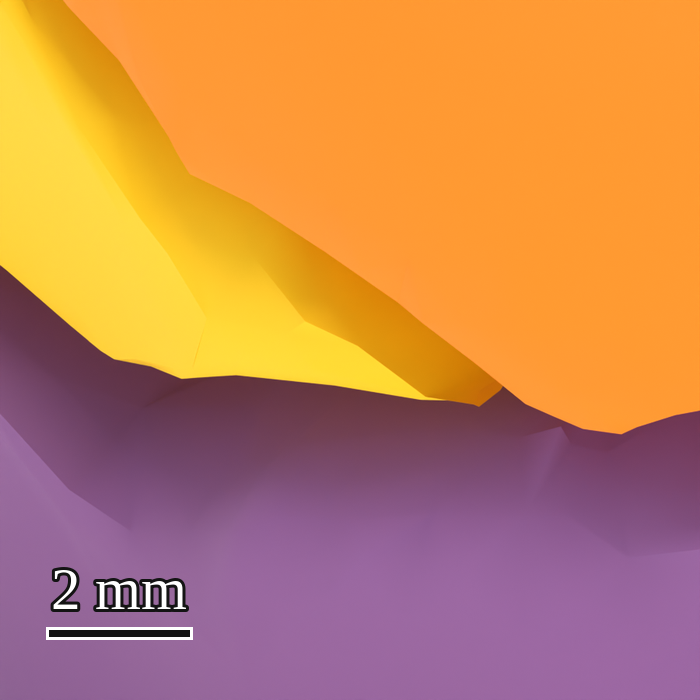} \\
\end{panelgrid}
\caption{\textbf{Uniform erosion of fracture fragments.} An Everyday validation object (a mug, 88\,mm, 5 fragments) with every fragment eroded by $\delta$ along its surface normal, at the depths of Table~\ref{tab:erosion_supp}. \emph{Top:} the assembled object, with one color per fragment. \emph{Bottom:} a 10\,mm close-up of the marked junction, where three fragments meet. Erosion by $\delta$ opens a gap of about $2\delta$ between mating fragments and rounds the fracture rims, while the shape of the object is almost unchanged.}
\label{fig:erosion}
\end{minipage}
\end{figure*}

\paragraph{Motivation and protocol.}
Real fractures often lose material near a break and no longer have
exactly matching boundaries. In the Fractura scans, the median gap
between mating surfaces is 0.0\,mm for simulated fractures and
0.45\,mm for physically broken objects. To isolate the effect of
this material loss, we erode the surface of every fragment of the
1,000 Everyday objects of Table~\ref{tab:singleobj} by
$\delta\in\{0.25,0.5,1\}$\,mm along the surface normal
(Fig.~\ref{fig:erosion}), retaining
the original complete-object ground truth. \method{} receives the
eroded fragments without an anchor and is scored in the gauge of its
largest fragment. The
fine-tuned method continues training \method{} from the main checkpoint
for one epoch (13.8k steps on one A100) on Everyday, GSO and
OmniObject3D fragments eroded by 0.1 to 1.5\,mm, with a learning
rate of $5\times10^{-5}$ and batches of $3\times10^{4}$ tokens (against
$2.5\times10^{-4}$ and $10^{5}$ for the main model) and every other
setting unchanged.

\begin{table}[t]
\centering
\footnotesize
\setlength{\tabcolsep}{5pt}
\caption{\textbf{Part accuracy under surface erosion.} Every fragment of the 1,000
single Everyday objects is eroded by $\delta$ along its normal. The standard error over
objects is 0.4 to 0.9 points, and that of the paired change from $\delta=0$ is
0.2 to 0.8. Bold marks the best result in each column.}
\vspace{-5pt}
\resizebox{\ifdim\width>\linewidth\linewidth\else\width\fi}{!}{%
\begin{tabular}{@{}lccccc@{}}
\toprule
\textbf{Method} & \textbf{Provided} & \multicolumn{4}{c}{\textbf{PA}$\,\uparrow$ {\scriptsize (\%)} at erosion $\delta$} \\[-1pt]
 & \textbf{anchor} & {\scriptsize 0\,mm} & {\scriptsize 0.25\,mm} & {\scriptsize 0.5\,mm} & {\scriptsize 1\,mm} \\
\midrule
RPF  & Yes & 91.3 & 90.7 & 90.1 & 88.2 \\
TORA & Yes & \textbf{95.0} & \textbf{94.5} & \textbf{93.9} & \textbf{92.8} \\
\rowcolor{oursrow}
\method{} (anchor-provided) & Yes & 93.3 & 89.3 & 86.0 & 83.6 \\
\rowcolor{oursstrong}
\textbf{MOCA} (\textit{ours}) & -- & 90.4 & 83.7 & 77.3 & 77.0 \\
\rowcolor{oursrow}
\textbf{MOCA} (\textit{ours}), fine-tuned & -- & 91.1 & 90.7 & 88.9 & 88.0 \\
\bottomrule
\end{tabular}}
\label{tab:erosion_supp}
\end{table}

\paragraph{Results and interpretation.}
Erosion of 0.25 and 0.5\,mm costs \method{} 6.7 and 13.1 PA points,
and 1\,mm costs 13.4, whereas RPF loses at most 3.1 points and TORA
at most 2.2 at any tested depth.
The sensitivity is
consistent with the frozen ShapeVAE encoding the surface-normal field
at the fracture rim, which erosion changes while leaving the gross
shape intact. Continuing training on eroded fragments recovers most
of it. The fine-tuned model gains 7.0, 11.6 and 11.0 points on the
three eroded arms, and stays within 4 to 5 points of
anchor-provided TORA at every depth, the same margin as on clean
fragments.
The same checkpoint also helps on Fractura, by a small and uniform
margin. Over three seeds on the 139 single objects of
Table~\ref{tab:singleobj} it places $57.8\pm1.0\%$ of fragments
against $55.5\pm0.9\%$ for the main model.

\subsection{Missing and Extraneous Fragments}
\label{sup:missing}

\paragraph{Motivation and protocol.}
Following GARF, we evaluate incomplete and contaminated inputs.
Removing three fragments requires objects with enough fragments, so the
test uses the 1,000 Everyday validation objects with 5 to 17 fragments
(9.2 on average, against 4.3 for the objects of
Table~\ref{tab:singleobj}). This harder subset is why the complete
inputs score below Table~\ref{tab:singleobj}. Every object is assembled
on its own in three versions. The \emph{complete} version contains all
its fragments. The \emph{missing} version removes three fragments,
largest volume first, while keeping the contact graph of the retained
fragments connected, and the retained fragments are scored against
their original ground truth. \emph{Kept-only} is the score of these
same retained fragments in the complete version, the reference for the
loss caused by the removal. The \emph{extraneous} version adds three
stray fragments, one from each of three other objects of the same
category. A pose is predicted for every fragment, and the strays are
excluded from PA, as in the source protocol. \method{} is scored in the
gauge of its largest retained fragment.

\begin{table}[t]
\centering
\footnotesize
\setlength{\tabcolsep}{5pt}
\caption{\textbf{Part accuracy with missing or extraneous fragments.} Three fragments
are removed or three stray fragments are added, on 1,000 Everyday objects.
The fine-tuned method is the erosion fine-tune of Table~\ref{tab:erosion_supp}. Bold marks the best result in each column
and results within one standard error of it (paired over objects).}
\vspace{-5pt}
\resizebox{\ifdim\width>\linewidth\linewidth\else\width\fi}{!}{%
\begin{tabular}{@{}lccccc@{}}
\toprule
\textbf{Method} & \textbf{Provided} & \multicolumn{4}{c}{\textbf{PA}$\,\uparrow$ {\scriptsize (\%)}} \\[-1pt]
 & \textbf{anchor} & {\scriptsize Complete} & {\scriptsize Kept-only} & {\scriptsize Missing 3} & {\scriptsize Stray 3} \\
\midrule
RPF  & Yes & 67.3 & 60.5 & 63.4 & 36.1 \\
TORA & Yes & \textbf{83.2} & \textbf{79.4} & \textbf{72.9} & \textbf{66.8} \\
\rowcolor{oursrow}
\method{} (anchor-provided) & Yes & 76.8 & 71.9 & 62.6 & \textbf{66.2} \\
\rowcolor{oursstrong}
\textbf{MOCA} (\textit{ours}) & -- & 71.9 & 64.8 & 56.6 & 65.5 \\
\rowcolor{oursrow}
\textbf{MOCA} (\textit{ours}), fine-tuned & -- & 74.0 & 67.1 & 57.1 & \textbf{66.2} \\
\bottomrule
\end{tabular}}
\label{tab:missing_supp}
\end{table}

\paragraph{Results and interpretation.}
Losing three pieces reduces the anchor-free model by 8.1 PA points
on the retained fragments, compared
with 6.5 for TORA. Adding three
strays reduces the anchor-free model by 6.4 points, versus 16.4 for TORA and 31.2 for RPF. Thus the architecture
tolerates contamination better than missing geometry. The erosion fine-tuned checkpoint adds 1 to 2 points on
every column without changing these gaps.

Under the default grouping readout (average linkage, cut 0.7), the
same-object head, trained with cross-object negatives, leaves 50\% of
strays outside the object's group while keeping 97\% of true fragments
in it.

\subsection{Failure Modes}
\label{sup:failures}

\begin{figure*}[t]\centering
\begin{panelgrid}{@{}c@{\hskip\pgap}c@{\hskip 3\pgap}c@{\hskip\pgap}c@{}}
\ptitle{Ours} & \ptitle{Ground truth} & \ptitle{Ours} & \ptitle{Ground truth} \\[1pt]
\multicolumn{2}{c}{\plabel{a}} & \multicolumn{2}{c}{\plabel{b}} \\[1pt]
\raisebox{-0.5\height}{\includegraphics[width=0.235\textwidth]{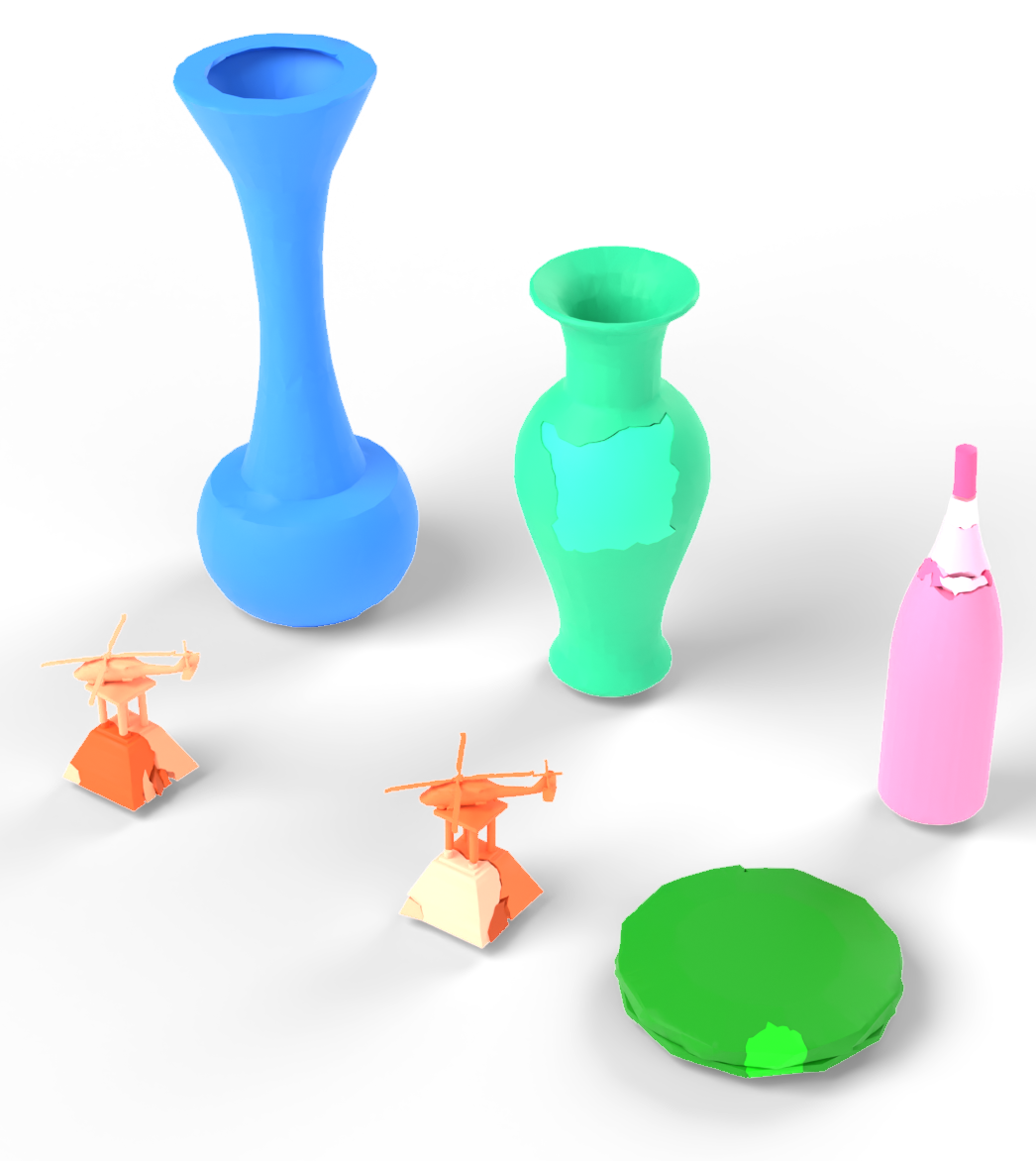}} & \raisebox{-0.5\height}{\includegraphics[width=0.235\textwidth]{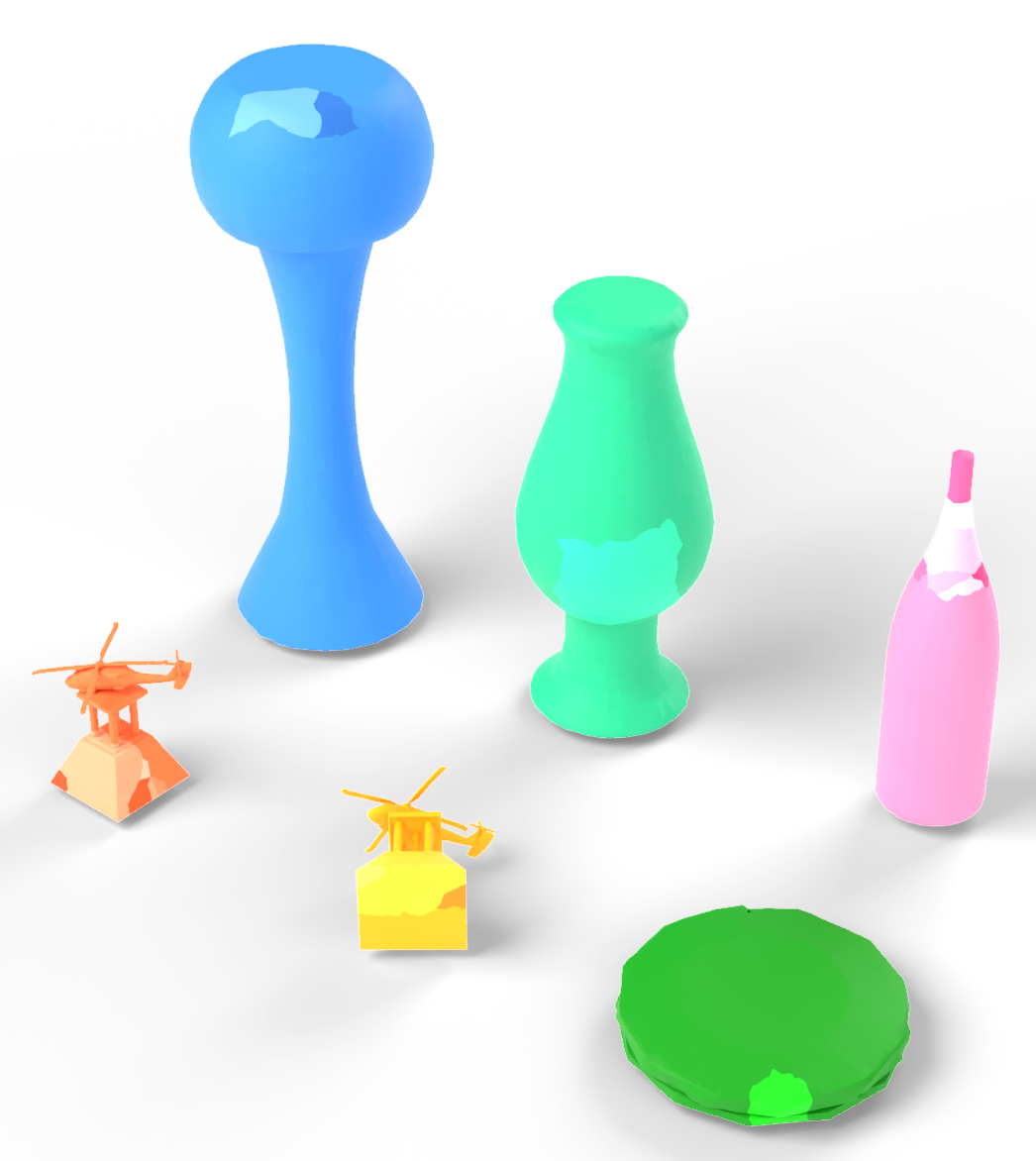}} & \raisebox{-0.5\height}{\includegraphics[width=0.235\textwidth]{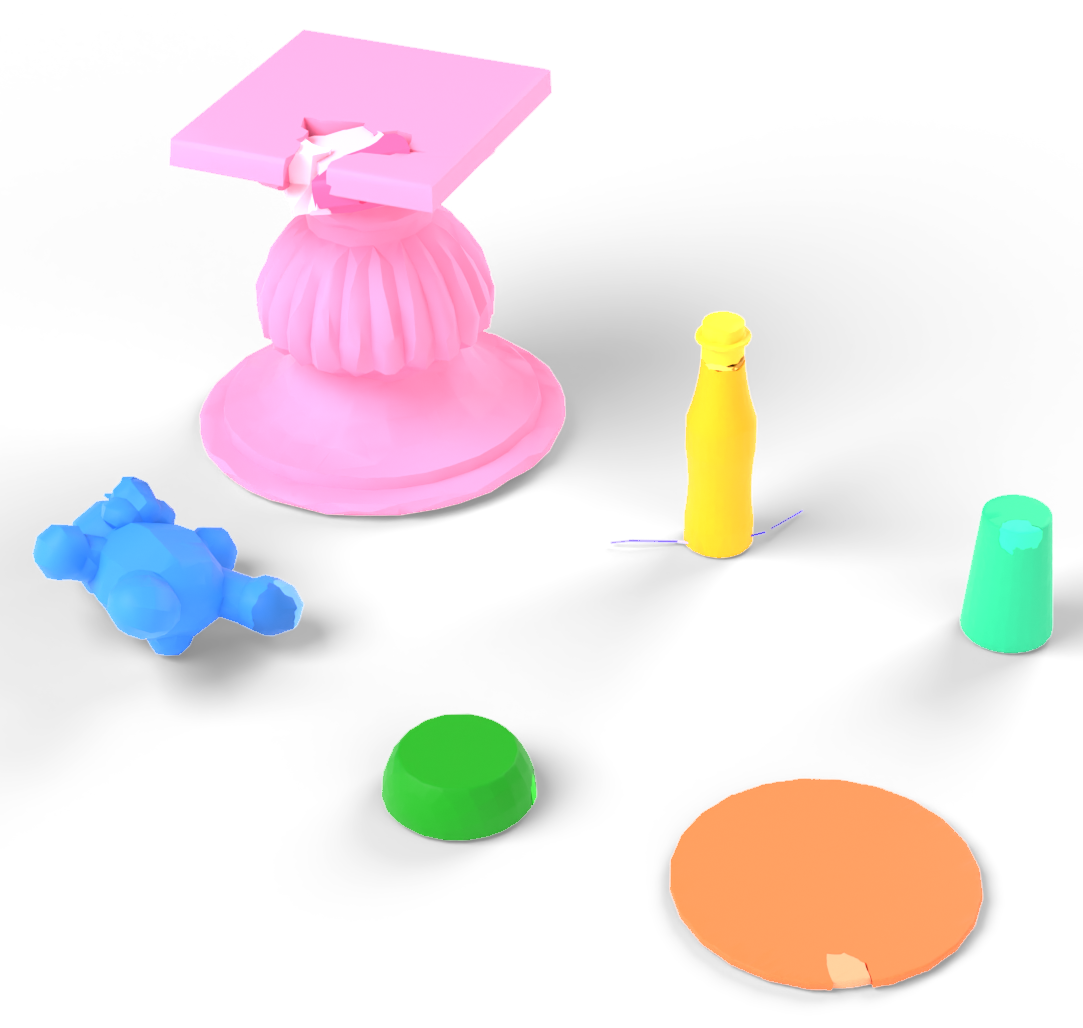}} & \raisebox{-0.5\height}{\includegraphics[width=0.235\textwidth]{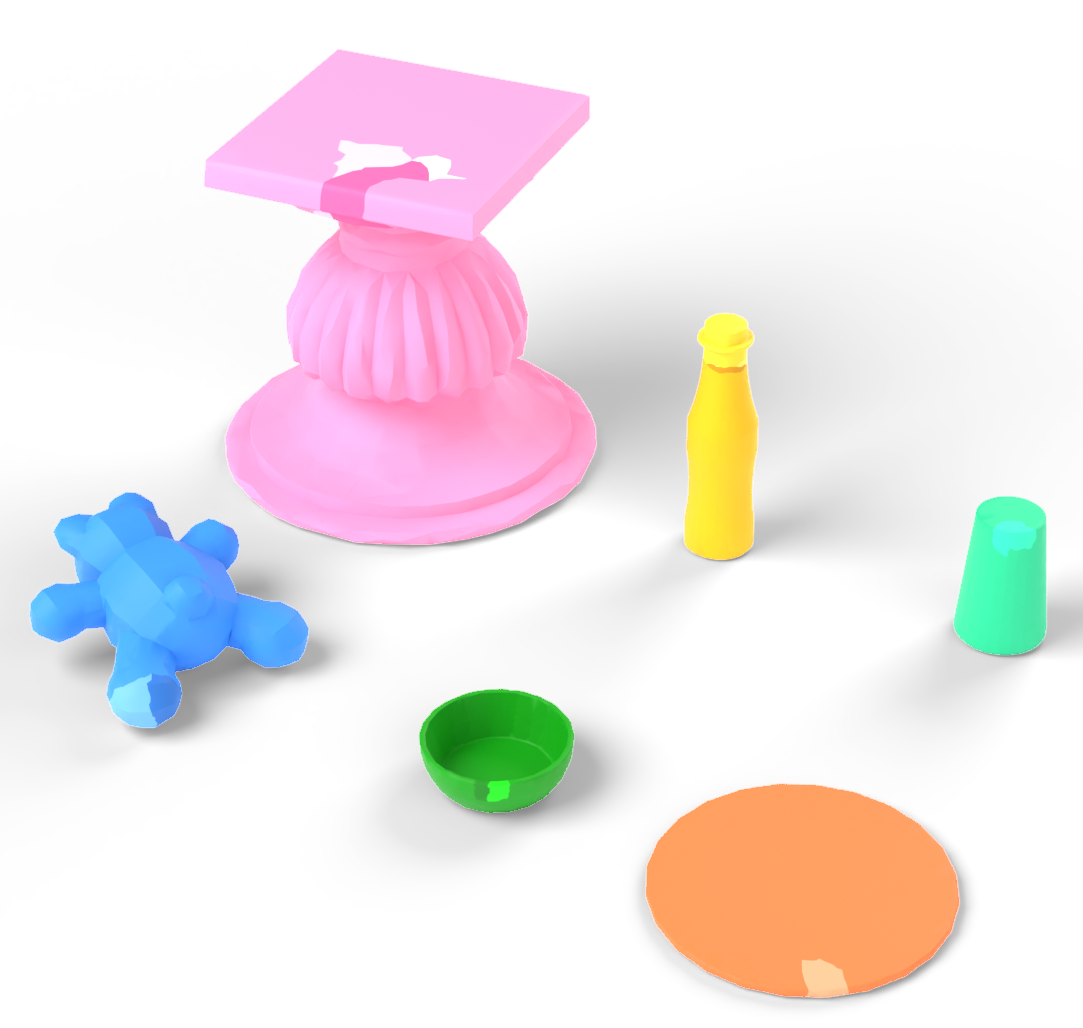}} \\[\pgap]
\multicolumn{2}{c}{\plabel{c}} & \multicolumn{2}{c}{\plabel{d}} \\[1pt]
\raisebox{-0.5\height}{\includegraphics[width=0.235\textwidth]{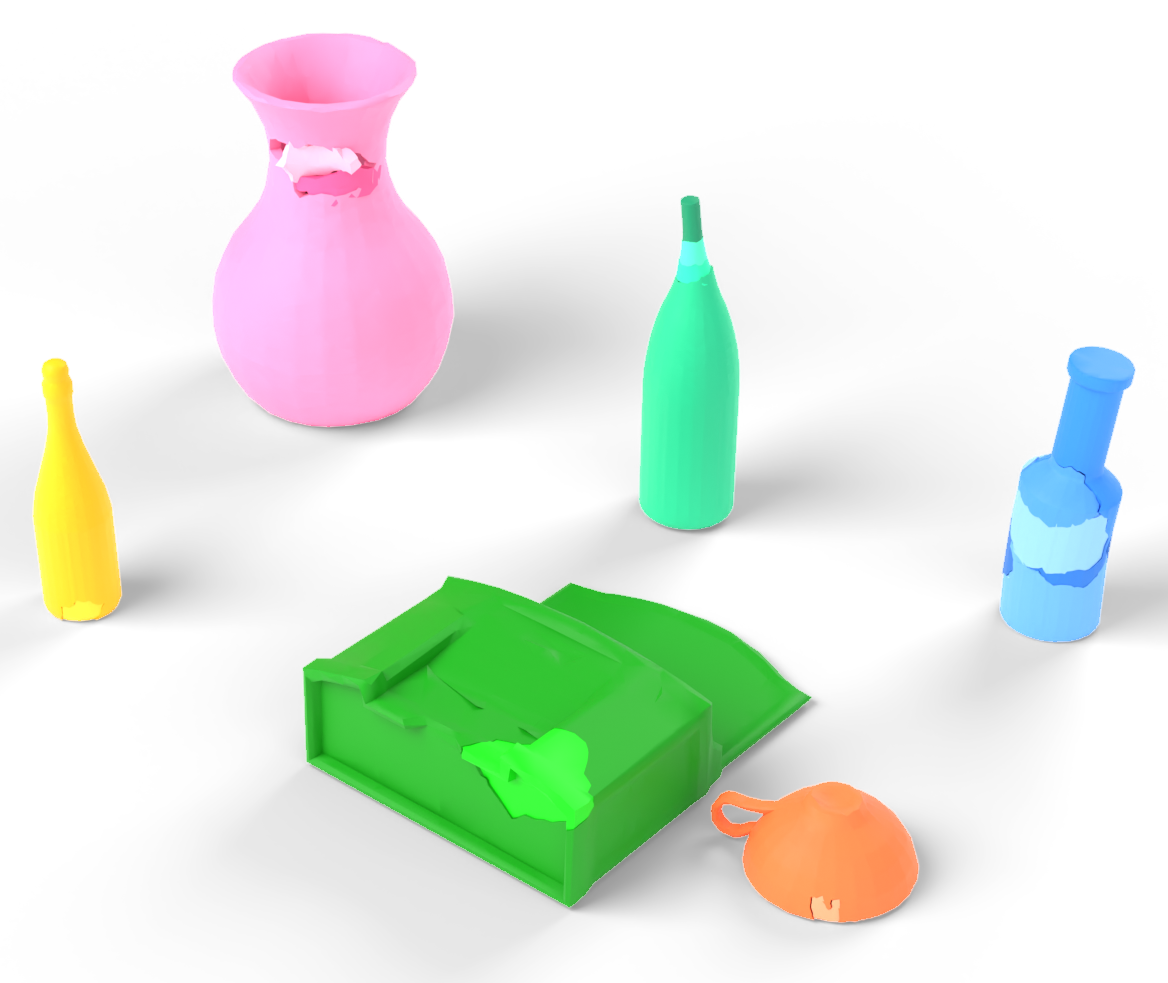}} & \raisebox{-0.5\height}{\includegraphics[width=0.235\textwidth]{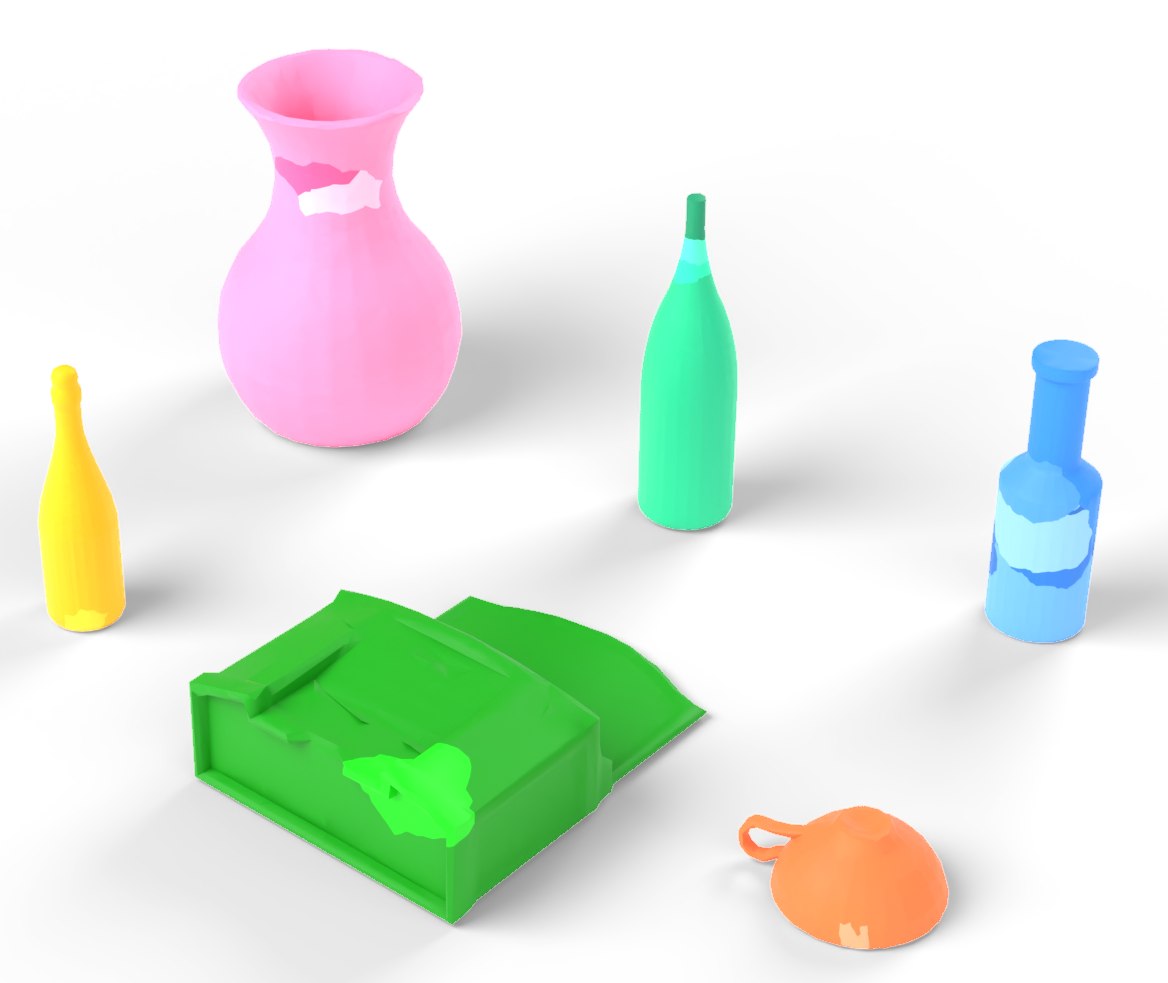}} & \raisebox{-0.5\height}{\includegraphics[width=0.235\textwidth]{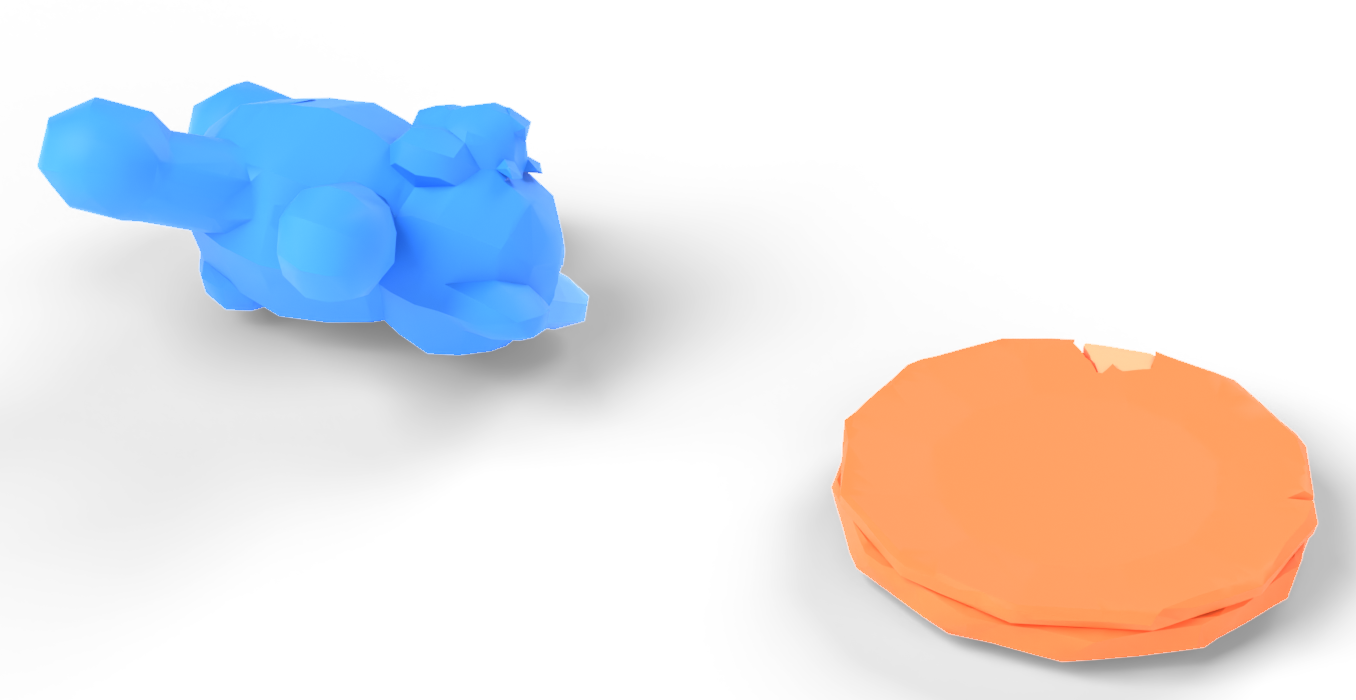}} & \raisebox{-0.5\height}{\includegraphics[width=0.235\textwidth]{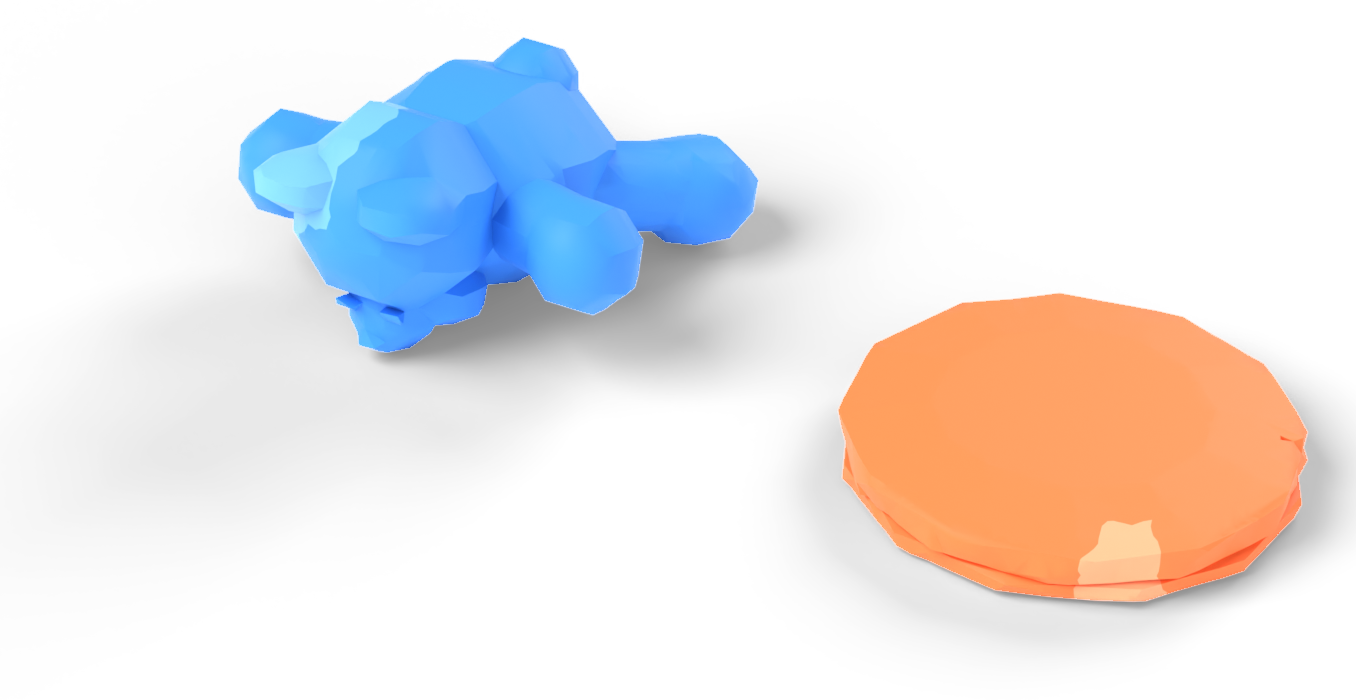}} \\[\pgap]
\end{panelgrid}
\caption{\textbf{Failure modes of \method{}.} Our output is on the left and the ground truth on the right of each panel, colored by predicted group and by object, respectively. The fragments of a group are drawn in lighter and darker shades of its color, and each object is turned so that the fragments involved in the error face the camera. (a) Merge: two fractures of the same toy-figure mesh are grouped as one object although all 25 fragments are posed correctly. (b) Split: the eight small chips of a 14-fragment bottle form a group of their own, apart from the six fragments that make up 98\% of its surface, while the other five objects are exact. (c) Chip: a fragment covering 0.4\% of a 20-fragment beer bottle's surface is attached to the wine bottle's group while the remaining 32 fragments are grouped correctly. (d) Flip, from an 80-object collection: a plate and a toy figure are assembled correctly but stand on their top, at tilts of 180 and 155 degrees.}
\label{fig:failures}
\end{figure*}

Figure~\ref{fig:failures} shows the four ways in which \method{}
fails on the six-object Everyday benchmark and on larger collections. A \emph{merge} joins two
objects into one group while every fragment is posed correctly, so
PA is unaffected and only ARI, the object count and JPA drop. Over
the 1,000 collections, 144 object pairs are merged in 124 collections. A third of the merged pairs are two
fractures of the same base mesh, although such pairs make up 1.1\% of
all object pairs. The same-object head has no evidence to tell two copies of a
shape apart other than their fracture surfaces. The false edge in
Figure~\ref{fig:readout_example} illustrates this problem. A \emph{split}
divides a many-fragment object into two groups. Counting an object as
split when two groups each hold at least a quarter of its fragments,
it affects 219 of the 3,139 objects with three or more fragments
(7\%). A \emph{chip} is a single small fragment that is
attached to another object's group while the rest of its object is
exact. The fourth mode concerns the resting pose and appears beyond
the training range. In large collections the model occasionally assembles
an object correctly but rests it on a face that is not among its accepted stable faces.

\end{document}